\RequirePackage{fix-cm}
\documentclass{article}

\newcommand{\dirRoot}{.}
\newcommand{\dirKit}{kits/neurips2026}

\newcommand{\dirFigures}{figures}

\PassOptionsToPackage{numbers,compress,sort}{natbib}

\usepackage[main, final]{\dirKit/neurips_2026}

\usepackage[T1]{fontenc}    %
\usepackage{hyperref}       %

\newif\ifCMmath \CMmathtrue

\usepackage{booktabs}       %
\usepackage{multirow}
\usepackage{subcaption}
\usepackage{mathtools}
\ifCMmath\usepackage{amssymb}\fi
\usepackage{graphicx}
\usepackage[export]{adjustbox}
\usepackage{siunitx}
\usepackage{xspace}
\xspaceaddexceptions{\,}  %
\usepackage{pdflscape}

\usepackage{pgf}
\usepackage{tikz}
\usetikzlibrary{arrows.meta}
\DeclareMathAlphabet{\mathttimes}{T1}{ntxtlf}{m}{n}

\usepackage{xcolor}     %
\usepackage{transparent} %

\usepackage{comment}
\usepackage{placeins}

\usepackage{wrapfig2}
\usepackage{etoolbox}
\makeatletter
\patchcmd{\WF@startwrapping}
  {round(\WF@size/\baselineskip,0)}{ceil(\WF@size/\baselineskip)}
  {}{\PackageWarningNoLine{packages}{wrapfig2 rounding patch did not apply;
     wrapped floats may overhang the text below them}}
\makeatother

\usepackage{cancel}
\usepackage{tabularray}
\UseTblrLibrary{booktabs}
\usepackage{caption}
\usepackage{tablefootnote}

\usepackage[hang,flushmargin]{footmisc}

\usepackage{newtxtext}
\ifCMmath\else\usepackage[vvarbb,subscriptcorrection]{newtxmath}\fi
\usepackage{microtype}   %

\usepackage[numbers]{natbib}

\usepackage[moderate,mathspacing=normal,mathdisplays=normal,lists=normal]{savetrees}

\setcitestyle{square}
\setcitestyle{citesep={,}}

\makeatletter
\DeclareRobustCommand\onedot{\futurelet\@let@token\@onedot}
\def\@onedot{\ifx\@let@token.\else.\null\fi\xspace}

\def\eg{\emph{e.g}\onedot}

\def\etal{\emph{et al}\onedot}
\makeatother

\long\def\ignore#1{}

\usepackage{titlesec}
\providecommand{\sectScale}{0.7}
\titlespacing*{\section}      {0pt}{\fpeval{2.0*\sectScale}ex plus 0.5ex minus 0.2ex}{\fpeval{1.5*\sectScale}ex plus 0.3ex minus 0.2ex}
\titlespacing*{\subsection}   {0pt}{\fpeval{1.8*\sectScale}ex plus 0.5ex minus 0.2ex}{\fpeval{0.8*\sectScale}ex plus 0.2ex}
\titlespacing*{\subsubsection}{0pt}{\fpeval{1.5*\sectScale}ex plus 0.5ex minus 0.2ex}{\fpeval{0.5*\sectScale}ex plus 0.2ex}
\titlespacing*{\paragraph}    {0pt}{\fpeval{1.5*\sectScale}ex plus 0.5ex minus 0.2ex}{1em}

\AtBeginDocument{\thispagestyle{empty}}

\newcommand{\upperRomannumeral}[1]{\uppercase\expandafter{\romannumeral#1}}

\newcommand{\configtext}[1]{{\mdseries\textsc{Config~\scalebox{0.9}{\uppercase{#1}}}}}
\newcommand{\configlink}[2]{{\hypersetup{linkcolor=black}\hyperlink{config:#2}{\configtext{#1}}}}
\AddToHook{env/pgfpicture/begin}{\renewcommand{\configlink}[2]{\configtext{#1}}}
\NewDocumentCommand{\config}{s m}{\IfBooleanTF{#1}%
  {\configlink{$\text{#2}^*$}{#2star}}{\configlink{#2}{#2}}}
\newcommand{\configtarget}[2]{\hypertarget{config:#1}{}\hypertarget{config:#2}{}}

\newcommand{\configs}[2]{{\hypersetup{linkcolor=black}\hyperref[sec:roadmap]{%
  {\mdseries\textsc{Configs~\small\uppercase{#1}--\uppercase{#2}}}}}}
\newcommand{\bfconfig}[1]{\textbf{C{\footnotesize{}O\hspace*{0.025em}N\hspace*{0.025em}F\hspace*{0.025em}I\hspace*{0.025em}G}~\small\uppercase{#1}}}

\AtEndPreamble{
    \usepackage[capitalize]{cleveref}
    \crefname{section}{Sec.}{Secs.}
    \Crefname{section}{Section}{Sections}
    \crefname{subsection}{Sec.}{Secs.}
    \Crefname{subsection}{Section}{Sections}
    \crefname{appendix}{App.}{Apps.}
    \Crefname{appendix}{Appendix}{Appendices}
    \Crefname{table}{Table}{Tables}
    \crefname{table}{Tab.}{Tabs.}

    \crefname{equation}{Eq.}{Eqs.}
    \Crefname{equation}{Eq.}{Eqs.}
    \creflabelformat{equation}{#2#1#3}
}

\newcommand{\ImgAblationTrainLen}{1000\xspace}
\newcommand{\CIFARAblationTrainLen}{100\xspace}

\newcommand{\CfgAFidImg}{28.67\xspace}
\newcommand{\CfgBFidImg}{19.20\xspace}
\newcommand{\CfgBStarFidImg}{37.43\xspace}
\newcommand{\CfgCFidImg}{5.37\xspace}
\newcommand{\CfgDFidImg}{2.56\xspace}

\newcommand{\FidOursSFull}{2.118796}
\newcommand{\FidOursMFull}{1.599888}
\newcommand{\FidOursLFull}{1.516120}
\newcommand{\FidOursS}{\num[round-mode=places,round-precision=2]{\FidOursSFull}\xspace}
\newcommand{\FidOursM}{\num[round-mode=places,round-precision=2]{\FidOursMFull}\xspace}
\newcommand{\FidOursL}{\num[round-mode=places,round-precision=2]{\FidOursLFull}\xspace}
\newcommand{\FidOursSTaefFull}{2.7629}
\newcommand{\FidOursSTaef}{\num[round-mode=places,round-precision=2]{\FidOursSTaefFull}\xspace}
\newcommand{\FdDinoOursSFull}{163.9484}
\newcommand{\FdDinoOursMFull}{125.7333}
\newcommand{\FdDinoOursLFull}{115.0724}
\newcommand{\FdDinoOursS}{\num[round-mode=places,round-precision=1]{\FdDinoOursSFull}\xspace}
\newcommand{\FdDinoOursM}{\num[round-mode=places,round-precision=1]{\FdDinoOursMFull}\xspace}
\newcommand{\FdDinoOursL}{\num[round-mode=places,round-precision=1]{\FdDinoOursLFull}\xspace}
\newcommand{\PrecOursSFull}{0.810100}
\newcommand{\PrecOursMFull}{0.820348}
\newcommand{\PrecOursLFull}{0.818316}
\newcommand{\RecOursSFull}{0.556520}
\newcommand{\RecOursMFull}{0.590180}
\newcommand{\RecOursLFull}{0.595860}
\newcommand{\PrecOursS}{\num[round-mode=places,round-precision=3]{\PrecOursSFull}\xspace}

\newcommand{\RecOursS}{\num[round-mode=places,round-precision=3]{\RecOursSFull}\xspace}

\newcommand{\RecOursL}{\num[round-mode=places,round-precision=3]{\RecOursLFull}\xspace}

\newcommand{\FidOursFFHQFull}{2.190123}
\newcommand{\FidOursCIFARFull}{1.653107}
\newcommand{\FidOursFFHQ}{\num[round-mode=places,round-precision=2]{\FidOursFFHQFull}\xspace}
\newcommand{\FidOursCIFAR}{\num[round-mode=places,round-precision=2]{\FidOursCIFARFull}\xspace}
\newcommand{\FdDinoOursFFHQFull}{393.0647}

\newcommand{\EmaOursS}{8.5}
\newcommand{\EmaOursM}{7}
\newcommand{\EmaOursL}{9.5}
\newcommand{\EmaOursCIFAR}{4.5}
\newcommand{\EmaOursFFHQ}{3}

\newcommand{\GParamsOursCIFAR}{17.34}
\newcommand{\DParamsOursCIFAR}{17.72}
\newcommand{\GParamsOursS}{17.41}
\newcommand{\DParamsOursS}{18.24}
\newcommand{\GParamsOursM}{60.98}
\newcommand{\DParamsOursM}{63.75}
\newcommand{\GParamsOursL}{130.76}
\newcommand{\DParamsOursL}{136.52}
\newcommand{\GParamsOursFFHQ}{26.65}
\newcommand{\DParamsOursFFHQ}{26.54}

\newcommand{\ParamsOursS}{17}       %
\newcommand{\ParamsOursM}{61}       %
\newcommand{\ParamsOursL}{131}      %
\newcommand{\ParamsOursFFHQ}{27}    %
\newcommand{\ParamsOursCIFAR}{17}   %

\newcommand{\ParamsStyleGANXL}{166}
\newcommand{\TflopsStyleGANXL}{3.14\xspace}
\newcommand{\PrecBigGANFull}{0.87197}
\newcommand{\RecBigGANFull}{0.27772}
\newcommand{\PrecStyleGANXLFull}{0.80883}
\newcommand{\RecStyleGANXLFull}{0.49582}
\newcommand{\ParamsGAT}{602}
\newcommand{\FidGATFull}{2.10755}
\newcommand{\FdDinoGATFull}{130.580}
\newcommand{\PrecGATFull}{0.79285}
\newcommand{\RecGATFull}{0.56988}
\newcommand{\FidGigaGAN}{3.45\xspace}
\newcommand{\ParamsGigaGAN}{569}
\newcommand{\FidDiT}{2.27\xspace}
\newcommand{\ParamsDiT}{675}
\newcommand{\TflopsDiT}{119.12\xspace}
\newcommand{\FidSimpleDiffusion}{2.44\xspace}
\newcommand{\ParamsSimpleDiffusion}{2{,}000}

\newcommand{\ParamsVAR}{2{,}000}
\newcommand{\TflopsVAR}{5.54\xspace}
\newcommand{\FidLlamaGen}{2.18\xspace}
\newcommand{\ParamsLlamaGen}{3{,}100}
\newcommand{\TflopsLlamaGen}{7.25\xspace}
\newcommand{\TflopsLDM}{104.89\xspace}
\newcommand{\TflopsADMG}{559.92\xspace}
\newcommand{\FidADMG}{4.59\xspace}   %

\newcommand{\TflopsOursS}{0.64\xspace}
\newcommand{\TflopsOursM}{0.67\xspace}
\newcommand{\TflopsOursL}{0.73\xspace}

\definecolor{ourblue}{rgb}{0.368,0.507,0.71}
\definecolor{ourgreen}{rgb}{0.56,0.692,0.195}
\definecolor{ourred}{rgb}{0.923,0.386,0.209}
\definecolor{url}{HTML}{d95225}
\hypersetup{
	final,
	colorlinks,
	linkcolor=ourred,
	citecolor=ourblue,
	urlcolor=url,
}

\title{Magnitude-preserving Discriminators\\Enable Efficient GANs}

\author{%
  Nick Yiwen Huang \hspace{0.15cm} Jackson Woodleigh$^*$ \hspace{0.15cm} Aaron Gokaslan$^{*\dagger}$ \hspace{0.15cm} Xinjie Yi$^\ddagger$ \hspace{0.15cm} James Tompkin \\
  Brown University \hspace{1.5cm} $^\dagger$Modal \hspace{1.5cm} $^\ddagger$Independent\vspace{0.4cm}\\
  \href{https://github.com/brownvc/R3GAN2}{\texttt{github.com/brownvc/R3GAN2}}\\
  \vspace{-0.9cm}
}

\makeatletter
\g@addto@macro\@noticestring{\hfill$^*$Equal contribution.}
\makeatother

\begin{document}
\InputIfFileExists{stylecheck.tex}{}{}  %

\maketitle
\thispagestyle{plain}  %

\begin{abstract}
GANs are appealing because they generate sharp images with a single forward execution. Recent works have stabilized GAN training, but FID may still plateau on diverse datasets like ImageNet-256 even as training remains stable. We identify severe growth of discriminator activation magnitudes as a hidden pathology accompanying this plateau. Our analysis shows that adversarial training permits the discriminator to increase empirical real--fake separation by amplifying already-discriminative responses, without necessarily improving the underlying representation. Motivated by this observation, we redesign R3GAN’s network components to preserve activation magnitudes statistically. %
Across a roadmap of configurations, we perform diagnostic ablations showing that the gains depend primarily on the discriminator redesign. We train all generators and discriminators from scratch, without pretrained discriminator features. The resulting R3GAN2 models reach FIDs of \FidOursS with \ParamsOursS\,M parameters, \FidOursM with \ParamsOursM\,M, and \FidOursL with \ParamsOursL\,M on class-conditional ImageNet-256. At 1 NFE, this is substantially more efficient than competing diffusion and autoregressive methods, and than prior GAN baselines too (e.g., 10$\times$ fewer parameters than StyleGAN-XL for similar FID). We also train directly in pixel space, achieving FIDs of \FidOursCIFAR on CIFAR-10 and \FidOursFFHQ on FFHQ $256\times256$, where our generator achieves comparable FID to StyleGAN-XL with fewer than half as many parameters. In sum, identifying and removing this discriminator magnitude pathology yields a new SOTA in FID/parameter efficiency for GANs.
\end{abstract}

\section{Introduction}
\label{sec:intro}
\begin{wrapfigure}{r}{0.45\textwidth}
    \vspace{-0.77cm}  %
    \centering
    \input{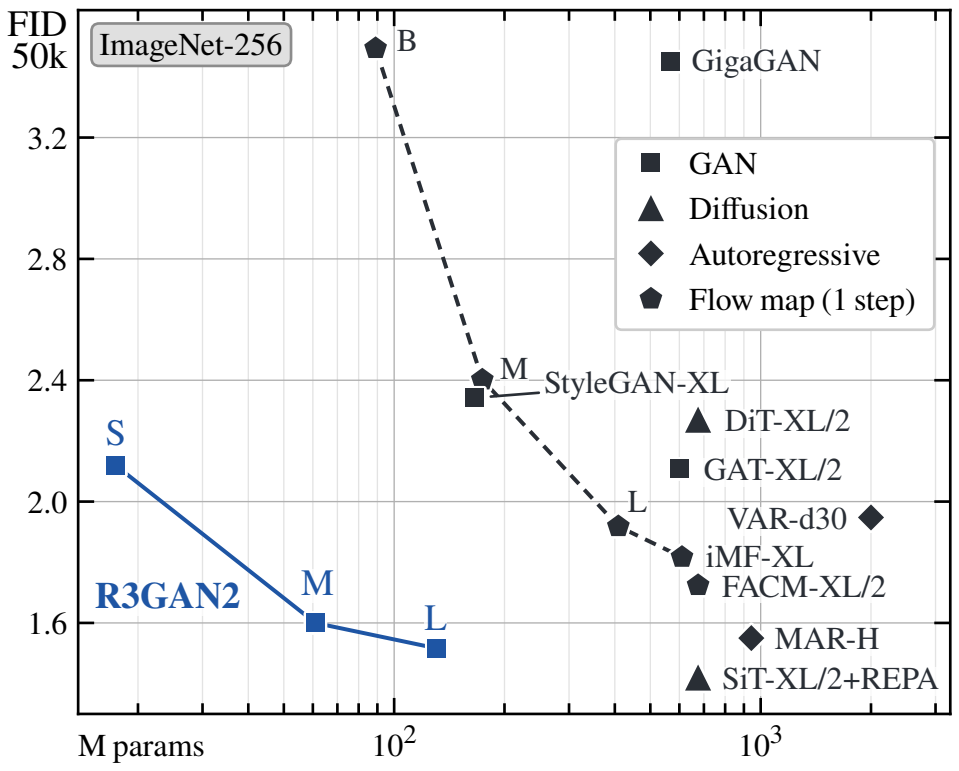}
    \caption{Magnitude-preserving layers create efficient GANs with low FID without guidance.}
    \label{fig:scaling-fid-plot}
\end{wrapfigure}

A focus of generative modeling is transforming one distribution into another, typically from a tractable distribution such as an isotropic Gaussian into an unknown target distribution that we seek to reconstruct from a set of sample points. Variational autoencoders (VAE)~\cite{vae}, normalizing flow (NF)~\cite{flow}, and generative adversarial networks (GAN)~\cite{gan,dcgan} perform such a transformation in one step. Other processes decompose the transformation iteratively, such as autoregression (AR)~\cite{parti,mar,vqgan}, diffusion~\cite{ddpm,edm,edm2}, or flow matching~\cite{flowmatch} models, and can achieve high sample quality. However, iteration is computationally expensive, and so there is interest to revive one-step generative models~\cite{meanflow,drift} (\cref{fig:scaling-fid-plot}).

We consider GANs; specifically, our modern R3GAN baseline~\cite{r3gan}, which showed that GAN training can be stable with a relativistic loss~\cite{rgan,rpgan} and improved regularizers~\cite{r1}. However, R3GAN was evaluated on low-resolution datasets like CIFAR~\cite{krizhevsky2009learning} and homogeneous datasets like faces, and the question of whether this approach can deliver competitive results on diverse datasets at higher resolution remains unanswered. Indeed, our experiments on ImageNet $256\times256$~\cite{imgnet} expose additional training-dynamics pathologies and, despite stable training, R3GAN fails to achieve satisfactory sample quality as FID plateaus early in training. Inspecting the discriminator reveals a striking internal pathology accompanying this saturation: its activation magnitudes grow persistently by many orders through training, particularly in the late layers, while generator magnitudes remain comparatively small.

Karras~\etal noted a related magnitude pathology in the training 
of diffusion models~\cite{edm2}. In a GAN discriminator, activation scale has an additional connection to the learning objective: the discriminator is trained directly to separate real and generated samples by their scalar scores. 
Once some useful discriminative responses have been learned, the real--fake separation can in principle be increased by amplifying the existing responses without necessarily learning new discriminative structure.
This creates a simple scale degree of freedom that motivates our investigation of the observed magnitude growth. In \cref{sec:background}, we examine this possibility more carefully and show that such amplification is not ruled out by the regularized empirical discriminator objective. Then, we ask whether removing uncontrolled activation-scale growth improves discriminator learning in practice.

To test whether controlling this scale degree of freedom resolves the pathology, we take an architecture-wide magnitude-preserving approach that is inspired by recent work in manifold-constrained optimization~\cite{edm2,muon,mhc,stiefel}. First, we explain how each architecture component helps to preserve magnitude statistically. Then, we use an ablation roadmap to show that our redesigned R3GAN2 model removes the observed magnitude growth and improves FID on ImageNet $256\times256$ from \CfgAFidImg to \CfgDFidImg. Ablations show that the gains from magnitude preservation depend primarily upon the discriminator redesign.

We train all generators and discriminators from scratch, without pretrained discriminator features~\cite{sauer2021projected,sgxl}. Our smallest final model achieves an FID of \FidOursS with \ParamsOursS\,M parameters at 1 NFE, compared with DiT-XL/2~\cite{dit}, which achieves \FidDiT FID with $250{\times}2$ NFE (classifier-free guidance) using 675\,M parameters---an estimated 190$\times$ more inference FLOPs (including autoencoder decoding for both models). Increasing the generator to \ParamsOursL\,M parameters further improves ImageNet FID to \FidOursL. We also train directly in pixel space, achieving FIDs of \FidOursCIFAR on CIFAR-10 and \FidOursFFHQ on FFHQ $256\times256$, where our \ParamsOursFFHQ\,M-parameter generator achieves comparable FID to StyleGAN-XL~\cite{sgxl} with fewer than half as many parameters. As the latent decoder dominates our inference cost, faster decoders can significantly reduce overall compute cost: when using a distilled decoder~\cite{taef2,taesd} (not a distilled generator), R3GAN2-S uses 0.05 TFLOPs per image, roughly 2{,}400$\times$ fewer than DiT-XL/2 and 5$\times$ fewer than \ParamsGAT\,M-parameter GAN GAT-XL/2~\cite{hyun2026gat}, letting it create 30+ images a second on a laptop iGPU at FP32. Overall, R3GAN2 shows a significant improvement in the FID/parameter count trade-off (\cref{fig:scaling-fid-plot}), further uncovering the potential of GANs.

\section{Magnitude Growth in Adversarial Training}
\label{sec:background}

\paragraph{R3GAN.}
We begin by reviewing the adversarial objective and regularization used by R3GAN. R3GAN adopts an alternative adversarial objective named RpGAN~\cite{rgan,rpgan}. Given training samples $x\sim p_{\mathcal{D}}$ and a random variable $z$ sampled from a prior distribution $p_z$, the generator $G_\theta$ parameterized by $\theta$ and the discriminator $D_\psi$ parameterized by $\psi$ seek to optimize the following objective:
\begin{equation}
\label{eq:rpgan}
\mathcal{L}(\theta,\psi)=\mathbb{E}_{\substack{z\sim p_z\\x\sim p_{\mathcal{D}}}}\left[f\big(D_\psi(x)-D_\psi(G_\theta(z))\big)\right]
\end{equation}
$G$ is optimized to minimize $\mathcal{L}$ while $D$ tries to maximize it. A common choice of $f$ is $f(t) = -\log(1+e^{-t})$ which recovers the relativistic version~\cite{rgan} of the classic GAN~\cite{gan}.

Sun~\etal~\cite{rpgan} prove that while the classic GAN loss is well-behaved in probability space, the empirical loss contains exponentially many mode-collapse local minima. They show that the RpGAN loss landscape is not plagued by the same pathology and every basin is a global minimum. This is an important step to understand the empirical training dynamics of GANs, but mode collapse is not our only challenge. On ImageNet, we observe a distinct pathology in the internal magnitudes of the discriminator despite otherwise stable adversarial training.

For convergent training, R3GAN~\cite{r3gan} extends the work of Mescheder~\etal~\cite{r1} to \cref{eq:rpgan}, which leads to two additional regularization terms $R_1$ and $R_2$ applied when optimizing $D$:
\begin{equation}
\label{eq:r1r2}
R_1(\psi)=\frac{\gamma}{2}\mathbb{E}_{x\sim p_{\mathcal{D}}}\left[\left\| \nabla_x D_\psi \right \|^2\right] \hspace{1cm}
R_2(\theta,\psi)=\frac{\gamma}{2}\mathbb{E}_{x\sim p_\theta}\hspace{0.06cm}\left[\left\| \nabla_x D_\psi \right \|^2\right]
\end{equation}
$R_1$ penalizes the gradient norm of $D$ on real samples, and $R_2$ similarly on fake samples. Importantly, these penalties constrain the input--output Jacobian of the discriminator at sampled real and generated points; they do not directly constrain the scale of its internal representations. Therefore, whether they also control internal activation magnitude depends on how a particular discriminator realizes its input--output function.

\paragraph{Magnitude pathology.}
Despite stable adversarial optimization, we observe that discriminator activation magnitudes grow continuously through ImageNet training, with the strongest growth concentrated in late layers; in contrast, generator magnitudes remain comparatively small.

To reason about how such growth can arise, let us write the discriminator locally as $D(x)=g(z(x))$ to separate changes in what is represented for each input from changes in how strongly already-represented differences affect the discriminator score: $z(x)$ is the input-specific score representation, while $g$ is the shared downstream mapping from that representation to the scalar score. Once $z(x)$ contains directions that distinguish real and generated samples, their score separation can increase either through changes to the represented discriminative structure or through increased sensitivity of $g$ along directions that are already discriminative. The latter provides a scale degree of freedom: existing discriminative responses can be amplified without requiring a corresponding change in the structure represented by $z(x)$. 

We examine this decomposition in two complementary ways. 1) Mathematically, in \cref{app:scale_degeneracy}, we construct an exactly analyzable limiting case in which $z(x)$ is a one-dimensional separating score. Then, increasing the gain of $g$ amplifies both internal magnitude and empirical real--fake separation without changing the underlying separator; notably, empirical $R_1$ and $R_2$ do not prevent this behavior.
2) Empirically, we show that our trained discriminators exhibit consistent behavior with the same broader picture: persistent real--fake response directions can remain useful across training while their amplitudes increase substantially as discriminator magnitudes grow (\cref{app:persistent_amplify}). Together, these observations indicate that pathological magnitude growth is accompanied by repeated amplification of already-discriminative structure. This motivates treating magnitude preservation as an architecture-wide design objective, which we develop next.

\begin{figure}[t]
    \centering
    \ifdefined\archdiagram\else\newsavebox{\archdiagram}\fi
    \sbox{\archdiagram}{\def\nnCrop{0}\input{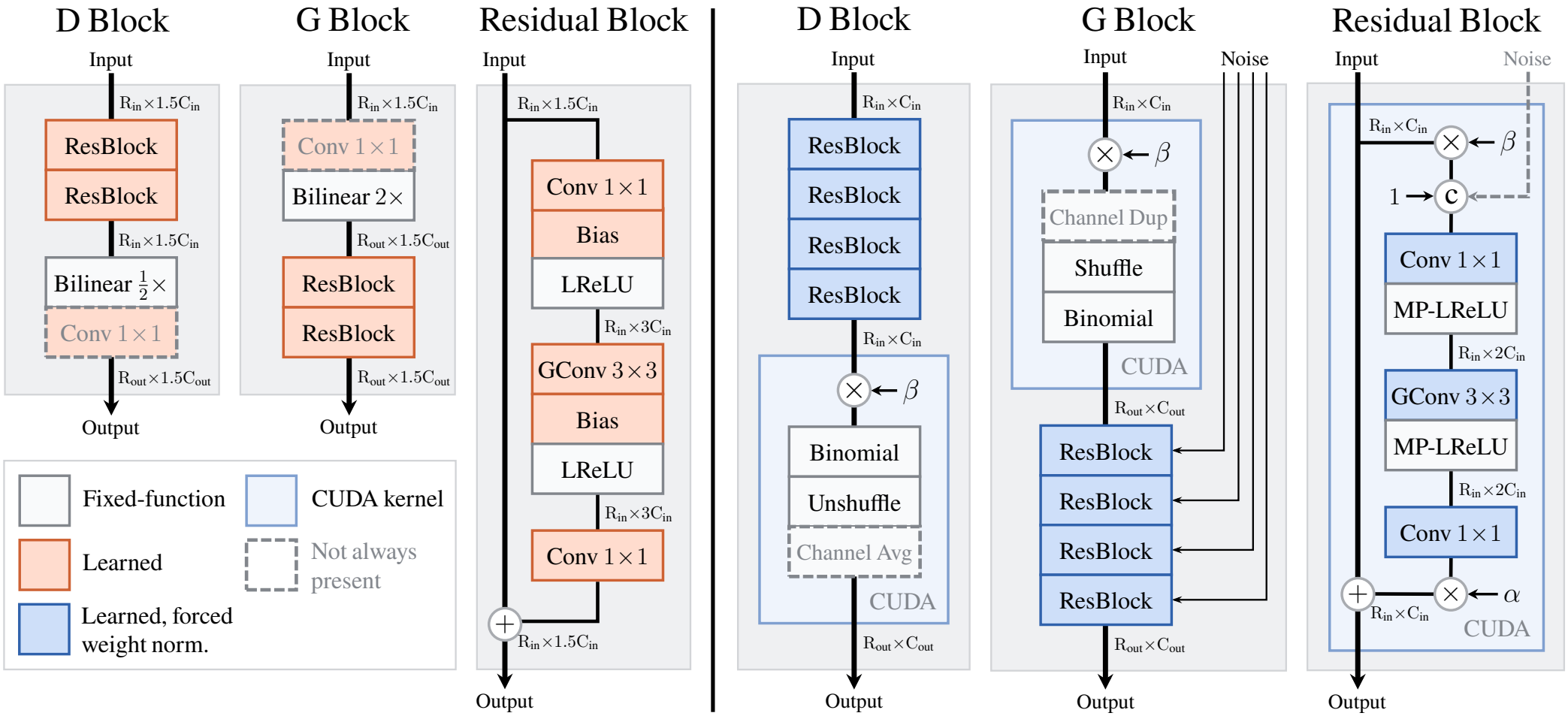}}%
    \begin{subfigure}[t]{0.46\linewidth}
        \centering
        \adjustbox{trim=10pt 102bp 530pt 26bp, clip, width=\linewidth}{\usebox{\archdiagram}}
        \caption{R3GAN architecture blocks (\config{a})}
        \label{fig:r3gan-diagram-original}
    \end{subfigure}%
    \begin{subfigure}[t]{0.54\linewidth}
        \centering
        \adjustbox{trim=432pt 102bp 35pt 26bp, clip, width=\linewidth}{\usebox{\archdiagram}}
        \caption{R3GAN2 architecture blocks (\config{d})}
        \label{fig:r3gan-diagram-mp}
    \end{subfigure}
    \caption{\small \textbf{Architecture comparison. }
    Both R3GAN and R3GAN2 use approximately symmetric convolutional architectures for $G$ and $D$, organized into stages of residual blocks separated by resolution transitions. (a) R3GAN removed StyleGAN2’s style mapping and modulation machinery, while modernizing the architecture with a cleaner ConvNet design. (b) R3GAN2 retains this clean convolutional design while updating the architecture to statistically preserve signal magnitude. We replace learned projection-based resolution changes with non-parametric shuffle-based resampling and reparameterize the residual blocks to control variance drift. Stabilizing discriminator magnitudes enables a deeper-and-narrower design with four residual blocks per stage instead of two.
}

    \label{fig:r3gan-diagram}
    \vspace{-10pt}
\end{figure}

\vspace{-0.5ex}
\section{Treating the Magnitude Pathology}
\label{sec:mag_preserv_components}

\vspace{-1.5ex}
The most direct way to prevent magnitude growth is to explicitly normalize intermediate activations~\cite{groupnorm,ln}. However, in our experiments, this severely degrades sample quality, consistent with prior generative models where direct feature normalization has also proven undesirable~\cite{edm2,sg2,r3gan,litevae}. Therefore, we take a less restrictive approach~\cite{edm2,sg2}: rather than fixing the magnitude of each activation explicitly, we design individual network components to preserve magnitude statistically while retaining input-dependent variation. These form an architecture (\cref{fig:r3gan-diagram}).

\vspace{-1ex}
\paragraph{Weight normalization.} 
First, we consider linear layers, which make up most of the learned transformations in the network and provide a direct route for changing activation scale. For a linear map, magnitude preservation can be expressed as a constraint on its weights, but the appropriate constraint depends on what we assume about the input statistics. For an i.i.d.~input, amplification of each output is governed by the row-wise $\ell_2$ norm; under worst-case channel correlation, the corresponding quantity is the row-wise $\ell_1$ norm; and if we instead constrain the worst-case $\ell_2$ amplification of the entire linear map, the relevant quantity is its spectral norm. We adopt the standard i.i.d. mean-field assumption~\cite{meanfield,edm2,nfnet,nfnetv1}, under which row-wise $\ell_2$ normalization preserves activation variance~\cite{edm2}. Concretely, let $\textbf{x}$ be a random vector where each component $x_i$ is i.i.d.~and has a variance of $\sigma_x^2$. Let $\textbf{w}$ be a unit vector and $y=\textbf{w}\cdot\textbf{x}$, the standard deviation $\sigma_y$ is given by
\begin{equation}
\label{eq:mpl}
\sigma_y=\sqrt{\text{Var}[\textbf{w}\cdot\textbf{x}]}
=\sqrt{\sum_{i}^{}w_{i}^2\text{Var}[x_i]}
=\sqrt{\sum_{i}^{}w_{i}^2\sigma_x^2}=\left\| \textbf{w}\right\|_2\sigma_x=\sigma_x
\end{equation}
As \cref{eq:mpl} relies on an i.i.d.~input assumption, it is not a hard constraint on activation magnitude. Amplification remains possible when the inputs become correlated. In particular, row-wise $\ell_2$ normalization fixes the squared Frobenius norm of the weight matrix—the sum of its squared singular values—but does not fix the individual singular values. Thus, a few singular values can grow while others shrink, concentrating the weight energy into a smaller number of dominant directions; we refer to this behavior as \emph{spectral sharpening}. Inputs aligned with these directions can then be amplified despite the fixed row-wise $\ell_2$ norms. In practice, we find this residual degree of freedom benign in typical runs; substantial spectral sharpening appears mainly in the degenerate settings examined in \cref{sec:diagnostics}, where we also examine the stronger $\ell_1$ and spectral constraints (details in \cref{app:weight_constraints}).

\paragraph{Activation function.} 
Controlling linear layers alone is insufficient since nonlinearities also change activation statistics. Following Brock~\etal~\cite{nfnet,nfnetv1}, we use the same mean-field principle as above: assume approximately i.i.d.~inputs and scale the nonlinearity so that its output variance matches its input variance. Consider the leaky ReLU (LReLU) used in R3GAN. Under the usual Gaussian assumption, $x\sim\mathcal{N}(0,\sigma_x^2)$, the variance after LReLU with leak $\alpha$ has a closed form~\cite{lrelu}:
\begin{equation}
\label{eq:lrelu_var}
    \text{Var}[\text{LReLU}_\alpha(x)]=\frac{\sigma_x^2}{2}\left( (1+\alpha^2)-\frac{(1-\alpha)^2}{\pi} \right)
\end{equation}
Applying this result layer-by-layer requires controlling the pre-activation mean. The output variance of LReLU depends on both the input variance and mean, while LReLU itself induces a positive mean shift. Therefore, activations can drift away from zero mean with depth, making variance propagation difficult to predict from variance alone.

A cleaner approach is to enforce zero-mean pre-activations before LReLU. We achieve this by \emph{weight centering}: constraining each row of the preceding linear layer to have zero sum~\cite{nfnetv1,nfnet}. Suppose the pre-activation is $y=\textbf{w}\cdot\textbf{x}$, where the input vector $\textbf{x}$ has i.i.d.~components with mean $\mu_x$. If $\textbf{w}$ is zero-centered in the sense that $\sum_i w_i=0$, then the pre-activation is zero-mean regardless of $\mu_x$:
\begin{equation}
\label{eq:weight_center}
\mu_y=\mathbb{E}[\textbf{w}\cdot\textbf{x}]
=\sum_i w_i \mathbb{E}[x_i]
= \mu_x\sum_i w_i = 0
\end{equation}
This guarantees a zero-mean pre-activation independent of the input mean. Under the same mean-field assumption~\cite{meanfield} that pre-activations are approximately i.i.d. Gaussian, \cref{eq:lrelu_var} now applies layer-by-layer, making variance propagation through the nonlinearity tractable.

\paragraph{Residual connections.} Consider a stack of $n$ residual blocks~\cite{resnet} where $f_i$ denotes the $i$-th residual branch and $x_i$ the block output: $x_i=x_{i-1}+f_i(x_{i-1})$. Even if the primitives inside $f_i$ (linear layers, nonlinearities) are individually magnitude preserving, the \emph{addition itself} introduces variance drift. Under the same simplifying i.i.d. assumption, namely that the skip term $x_{i-1}$ and the residual term $f_i(x_{i-1})$ are approximately uncorrelated with comparable variance, we obtain $\text{Var}[x_i]\approx2\text{Var}[x_{i-1}]$ and thus $\text{Var}[x_n]\approx2^n\text{Var}[x_0]$. This implies exponential growth in depth if left unchecked. We might renormalize after every residual addition~\cite{sg2,edm2},~\eg: $x_i=(x_{i-1}+f_i(x_{i-1}))/\sqrt{2}$, but this attenuates the identity path at every block and compromises the identity-preserving behavior of pre-activation ResNets~\cite{resnet2}. Instead, we control the strength of each residual branch while leaving the skip path unchanged. We parameterize each residual update with an explicit learnable strength $\alpha_i$, and scale the input to the residual branch by a deterministic factor $\beta_i$~\cite{nfnetv1,nfnet}:
\begin{equation}
\label{eq:nfnet_res}
    x_i=x_{i-1}+\alpha_if_i(\beta_ix_{i-1}) \,.
\end{equation}
The role of $\beta_i$ is to keep the residual branch operating on a stable input scale, mimicking the effect of the pre-activation normalization in ResNet v2~\cite{resnet2}, so that variance does not drift as residual contributions accumulate. Under the same i.i.d./uncorrelated-branch approximation, this can be achieved by choosing $\beta_i$ as a function of the previous residual strengths:
\begin{equation}
    \beta_1=1, \qquad
    \beta_i=1\Big/\sqrt{\textstyle 1+\sum_{j=1}^{i-1}\alpha_j^2} \,.
\end{equation}
By design, $\beta_i$ is chosen so that $\text{Var}[\beta_ix_{i-1}]\approx\text{Var}[x_0]$ for all $i$. In particular, the final rescaling ensures $\text{Var}[\beta_{n+1}x_n]\approx\text{Var}[x_0]$, so the network output retains the same variance scale as the input.

\newpage  %
\section{A Roadmap of Improvements}
\label{sec:roadmap}

\begin{wraptable}{r}{0.58\textwidth}
\centering
\renewcommand{\arraystretch}{1.0}
\setlength{\tabcolsep}{5pt}
\resizebox{\linewidth}{!}{%
\begin{tabular}{
    @{}
    l@{\hspace{0.35em}}
    l
    S[table-format=2.2]
    c
    @{}
}
\toprule
\multicolumn{2}{@{}l}{\textbf{Configurations / ImageNet} $\mathbf{256\times256}$}
    & {FID$\downarrow$}
    & Params M, G\,/\,D \\
\midrule

{\small A}  & R3GAN~\cite{r3gan}
    & \CfgAFidImg & 20.87 / 22.06 \\

{\small B}  & + Preliminary improvements
    & \CfgBFidImg & 17.03 / 18.21 \\

{\color{black!45}{\small $\text{B}^*$}}
    & {\color{black!45}+ Premature depth scaling}
    & {\color{black!45}\CfgBStarFidImg}
    & {\color{black!45}16.30 / 16.93} \\

{\small C}  & + Magnitude-preserving architecture
    & \CfgCFidImg & 19.09 / 20.76 \\

{\small D}  & + Depth scaling revisited
    & \bfseries \CfgDFidImg & \GParamsOursS\ / \DParamsOursS \\

\bottomrule
\end{tabular}%
}
\caption{
While preliminary improvements appear to improve performance, deepening the network in \config*{B} degrades performance and discriminator magnitudes continue to grow. Our magnitude-preserving architecture improves FID in \config{C} and enables a deeper-and-narrower network in \config{D} to achieve low FID efficiently.
}
\label{tab:roadmap}
\end{wraptable}

Starting from R3GAN~\cite{r3gan}, we introduce architectural changes incrementally and track their effects on sample quality and discriminator magnitude (\cref{tab:roadmap}). Unless otherwise noted, we evaluate all configurations on class-conditional ImageNet $256\times256$. As is standard for high-resolution generation~\cite{edm2,dit,meanflow,drift,mar,var}, our GAN operates in a latent space using the fixed, open-source FLUX.2 autoencoder~\cite{flux2vae}, which provides $8\times$ spatial downsampling to a $32\times32\times32$ latent tensor and decodes generated latents back to image space. On ImageNet, all roadmap configurations are trained for \ImgAblationTrainLen\,M images with batch size 4096. We additionally use CIFAR-10 in pixel space for selected diagnostic ablations, trained for \CIFARAblationTrainLen\,M images with batch size 512. For speed, FID in this section uses a single evaluation rather than an average of random seeds.

\paragraph{Baseline (\bfconfig{A}).}
\configtarget{A}{a}
\begin{wrapfigure}[-1]{r}{0.40\textwidth}*
    \vspace{-1.2\baselineskip}
    \centering
    \input{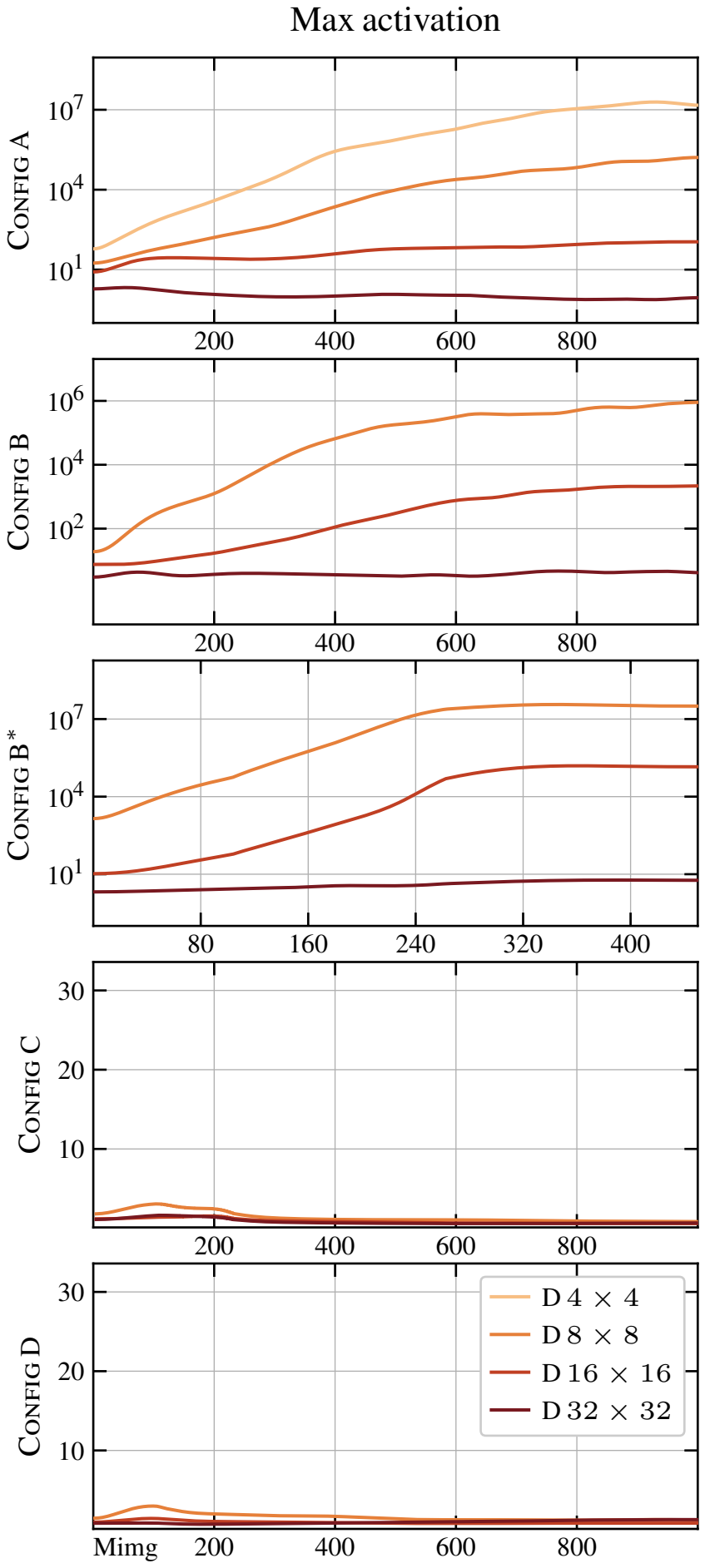}
    \caption{Max activation per stage of the discriminator (\cref{app:magnitude_stats}).}
    \label{fig:magnitude_plot}
\end{wrapfigure}

We adapt R3GAN's ImageNet $32\times32$ configuration to our experimental setting with two changes: (1) increasing the generator output and discriminator input from 3 to 32 channels to match the autoencoder latent space, and (2) reducing model width by 2$\times$ for faster iteration. This yields approximately 20\,M parameters each for $G$ and $D$. Following Karras~\etal~\cite{edm2}, we globally standardize the training-set latents to zero mean and standard deviation 0.5. \config{A} obtains an FID of \CfgAFidImg. \Cref{fig:magnitude_plot} shows a persistent increase in discriminator activation magnitude throughout training, concentrated most strongly in the late $4\times4$ stage near the classifier. This reproduces the magnitude pathology studied in \cref{sec:background} within our ImageNet training setting.

\paragraph{Preliminary improvements (\bfconfig{B}).}
\configtarget{B}{b}First, we apply several architectural and optimization improvements unrelated to magnitude preservation (\cref{app:config_b}). We increase the group size of the $3\times3$ convolutions from 16 to 32, remove the $4\times4$ residual blocks~\cite{edm}, adopt power EMA for post-hoc tuning~\cite{edm2}, simplify the bias parameterization~\cite{r3gan}, replace $1\times1$ + bilinear resampling with shuffle-based resampling~\cite{dcae} and low-pass filtering~\cite{sg1}, and reintroduce noise injection~\cite{sg1,noiseinject} in the generator. Together, these changes improve FID from \CfgAFidImg to \CfgBFidImg. However, discriminator activation magnitudes continue to grow substantially throughout training (\cref{fig:magnitude_plot}); the improved baseline retains the same magnitude pathology.

\paragraph{\color{black!45}{Premature depth scaling (\bfconfig{$\text{B}^*$}).}}
\configtarget{Bstar}{bstar}
Second, we reallocate capacity from width to depth while keeping the parameter count approximately fixed, doubling the number of blocks per stage from 2 to 4 and reducing width from 768 to 512. This deeper-and-narrower configuration initially appears promising, with FID decreasing substantially faster than \config{b} early in training. However, the improvement does not persist: FID eventually plateaus at \CfgBStarFidImg, while peak discriminator activation magnitude increases from approximately $10^6$ to $10^8$. At this scale, training also becomes increasingly sensitive to floating-point errors. We revisit the same deeper-and-narrower design in \config{D} after addressing the magnitude pathology in \config{c}.

\newpage  %
\begin{wrapfigure}[28]{r}{0.415\textwidth}
\vspace{-0.2\baselineskip}
\centering
{\small
\renewcommand{\arraystretch}{1.0}
\setlength{\tabcolsep}{5pt}
\begin{tabular*}{\linewidth}{@{\extracolsep{\fill}}l S[table-format=2.2]@{}}
\toprule
\textbf{Cumulative, in $G_\theta$ \& $D_\psi$} & {FID$\downarrow$} \\
\midrule
\config{B} & \CfgBFidImg \\
$+$ $\ell_2$ weight normalization & 9.82 \\
$+$ MP LReLU and weight centering & 9.71 \\
$+$ MP residuals & 9.29 \\
$+$ Feed-forward heads & 8.07 \\
$+$ Forced WN, EDM2 LR (\config{C}) & \bfseries \CfgCFidImg \\
\bottomrule
\end{tabular*}}
\captionof{table}{\config{C} ablation.}
\label{tab:config_c_ablation_main}
\vspace{0.4\baselineskip}
{\small
\renewcommand{\arraystretch}{1.0}
\setlength{\tabcolsep}{5pt}
\begin{tabular*}{\linewidth}{@{\extracolsep{\fill}}l S[table-format=2.2]@{}}
\toprule
\textbf{Magnitude-preserving architecture} & {FID$\downarrow$} \\
\midrule
Neither (\config{B}) & \CfgBFidImg \\
$G_\theta$ only & 20.18 \\
$D_\psi$ only & 8.68 \\
$G_\theta$ \& $D_\psi$ (\config{C}) & \bfseries \CfgCFidImg \\
\bottomrule
\end{tabular*}}
\captionof{table}{\textbf{MP in $D$, not $G$, drives the gain.}}
\label{tab:mp_gd}
\vspace{0.4\baselineskip}
\resizebox{\linewidth}{!}{\input{\dirFigures/fid-allconfigs/fid_kimgs.pgf}}
\captionof{figure}{FID-50k across all configs.}
\label{fig:fid_allconfigs}
\end{wrapfigure}

\paragraph{Magnitude-preserving architecture (\bfconfig{C}).}
\configtarget{C}{c}Next, we directly address the discriminator magnitude pathology by applying the magnitude-preserving components from \cref{sec:mag_preserv_components} to $D$: row-wise $\ell_2$ weight normalization~\cite{edm2}, weight centering~\cite{nfnetv1} and magnitude-preserving LReLU~\cite{lrelu}, and magnitude-preserving residual connections~\cite{nfnetv1,nfnet}. \config{C} also adds feed-forward heads and EDM2's forced weight normalization and learning-rate schedule~\cite{edm2}. \Cref{tab:config_c_ablation_main} adds these changes one at a time: $\ell_2$ weight normalization alone gives most of the gain, and together they lower FID from \CfgBFidImg to \CfgCFidImg (details in \cref{app:config_c}). With \config{C}, the discriminator magnitude growth disappears: peak activations stay below about 4.2 throughout training rather than growing by orders of magnitude (\cref{fig:magnitude_plot}).

Although $G$ does not exhibit the same magnitude pathology (\cref{app:magnitude_stats}), we use the same magnitude-preserving parameterization in $G$ in the final \config{C}. This provides an additional empirical gain when combined with MP-$D$ and simplifies hyperparameter tuning by keeping the two networks under a shared optimization regime. Magnitude-preserving weight parameterizations substantially alter optimization scale and learning-rate requirements~\cite{edm2}; applying them symmetrically avoids introducing separate optimization regimes for $G$ and $D$. Consistent with the discriminator-side pathology, applying the magnitude-preserving parameterization to $G$ alone provides no improvement over \config{b}, whereas applying it to $D$ alone yields most of the FID reduction (\cref{tab:mp_gd}).

\paragraph{Depth scaling revisited (\bfconfig{d}).}
\configtarget{D}{d}With discriminator magnitudes stabilized in \config{C}, we revisit the same deeper-and-narrower architecture as \config*{B}. In contrast to \config*{B}, discriminator activations remain bounded throughout training, and the promising early FID trajectory now translates into a final FID of \CfgDFidImg (\cref{fig:fid_allconfigs}).

\subsection{Diagnostic Ablations}
\label{sec:diagnostics}

\begin{table}[b]
\centering
\begin{minipage}[t]{0.20\linewidth}
\vspace{0pt}%
\setlength{\belowcaptionskip}{0pt}%
\captionsetup{position=top}%
\caption{\textbf{Diagnostic ablations.} Discriminator output gain is slightly worse, alt. weight constraints is significantly worse, and self-attention is slightly worse. Peak mag.: the largest per-stage max activation (\cref{app:magnitude_stats}).
}%
\label{tab:diagnostics_panels}%
\end{minipage}\hfill
\begin{minipage}[t]{0.78\linewidth}
\vspace{0pt}%
\renewcommand{\arraystretch}{1.05}%
\setlength{\tabcolsep}{4.5pt}%
\small
\begin{tabular}{@{}l c c c c c c@{}}
\toprule
\textbf{Variant} & Peak mag. & $\lambda$ & $\|\nabla_{x_{\mathcal{D}}} D\|^2$ & $\|\nabla_{x_\theta} D\|^2$ & $r_t$ & FID$\downarrow$ \\
\midrule
\multicolumn{7}{@{}l}{\emph{CIFAR-10}} \\
\addlinespace[2pt]
\config{d} (baseline)                    & 5.68  & 1   & 3.55                   & 3.53                   & 0.386 & \textbf{1.81} \\
\addlinespace[3pt]
\multicolumn{7}{@{}l}{\hspace{1em}\itshape Discriminator gain} \\
\hspace{1em}+ Learnable $\lambda$                       & 337    & 0.003  & 3.52                     & 3.51                     & 0.323   & 1.93 \\
\hspace{1em}+ $\cancel{\nabla}_\lambda [R_1+R_2]$          & 0.149  & 224.9  & 4.63                     & 4.57                     & 0.348    & 1.91 \\
\addlinespace[3pt]
\multicolumn{7}{@{}l}{\hspace{1em}\itshape Alternative weight constraints} \\
\hspace{1em}$\ell_1$ weight norm                        & 0.228  & 1     & $3.6\!\times\!10^{-6}$ & $3.6\!\times\!10^{-6}$ & 0.013 & 166.29 \\
\hspace{1em}Spectral norm                               & 0.118  & 1     & $1.3\!\times\!10^{-3}$ & $1.2\!\times\!10^{-3}$ & 0.042 & 31.12 \\
\addlinespace[3pt]
\multicolumn{7}{@{}l}{\hspace{1em}\itshape Self-attention} \\
\hspace{1em}+ Attention                                 & 3.11   & 1     & 8.69                   & 8.06                   & 0.622 & 2.03 \\
\midrule
\multicolumn{7}{@{}l}{\emph{ImageNet $256\times256$}} \\
\addlinespace[2pt]
\config{d} (baseline)                    & 1.38   & 1   & 0.141                  & 0.133                  & 0.616 & \textbf{\CfgDFidImg} \\
\hspace{1em}+ Attention                                 & 2.99   & 1     & 0.182                  & 0.175                  & 0.794 & 2.76 \\
\bottomrule
\end{tabular}%
\end{minipage}
\end{table}

\Cref{tab:diagnostics_panels} compares several alternatives to our magnitude-preserving design. Along with FID and peak discriminator activation magnitude, we report the squared input-gradient norms on real samples, $\|\nabla_{x_{\mathcal{D}}}D\|^2$, and on generated samples, $\|\nabla_{x_\theta}D\|^2$, which are the quantities entering $R_1$ and $R_2$. We also track the discriminator ranking statistic $r_t = \mathbb{E}\!\left[\operatorname{sgn}\!\left(D(x_{\mathcal{D}})-D(x_\theta)\right)\right]$, where $r_t=1$ indicates that $D$ consistently ranks real samples above generated samples, $r_t=0$ indicates no consistent ordering, and $r_t=-1$ indicates reverse ordering~\cite{sg2ada}. $\lambda$ denotes the explicit discriminator output gain noted below.

\begin{wrapfigure}[-5]{r}{0.40\textwidth}*
\input{\dirFigures/discriminator-gains/fig-discriminator_gains}
\par\medskip
\input{\dirFigures/altweight-constraints/fig-altweight_constraints}
\par\medskip
\input{\dirFigures/selfattention/fig-selfattention}
\end{wrapfigure}

\paragraph{Explicit discriminator gain.}
Our analysis in \cref{sec:background} suggests that part of the discriminator's progress can come from increasing sensitivity along already-discriminative directions. Therefore, a natural alternative to allowing this scale change to emerge inside the network is to expose it explicitly at the output: $D_{\psi,\lambda}(x)=\lambda D_\psi(x)$. In principle, the learnable gain $\lambda$ can absorb changes in output scale while reducing the incentive to realize the same amplification through the discriminator trunk. Naively, this does not work: because substituting $D_{\psi,\lambda}$ into \cref{eq:r1r2} makes both $R_1$ and $R_2$ scale as $\lambda^2$, $\lambda$ collapses toward zero, while the discriminator compensates through spectral sharpening and the magnitude pathology re-emerges in the trunk (\cref{fig:discriminator_gains}). Stopping the penalty gradient ($\cancel{\nabla}$) through $\lambda$ reverses this behavior: $\lambda$ grows large and trunk activations remain small, but sample quality does not improve over \config{D} (\cref{tab:diagnostics_panels}). We analyze these two outcomes in detail in \cref{app:d_gain}.

\paragraph{Alternative weight constraints.}
Row-wise $\ell_2$ normalization preserves magnitude statistically under the i.i.d. assumptions of \cref{sec:mag_preserv_components} and still permits spectral sharpening. Therefore, we test stronger row-wise $\ell_1$ and spectral normalization~\cite{spectralnorm} constraints that suppress this remaining amplification route. In both cases, discriminator magnitudes decrease throughout training, accompanied by $r_t$ approaching zero and very small discriminator input gradients (\cref{tab:diagnostics_panels,fig:altweight_constraints}). These runs perform substantially worse than \config{D}, consistent with the discriminator becoming too contractive to discriminate effectively. Detailed discussion is provided in \cref{app:alternative_constraints}.

\paragraph{Self-attention.}
We also test whether the magnitude-preserving design extends to self-attention by inserting a single attention block into both $G$ and $D$. We adapt the attention layer to preserve magnitude (\cref{app:attention}). With this design, attention trains stably without runaway magnitude growth and reduces FID faster early in training; it plateaus sooner, ending close to \config{D} on both CIFAR-10 and ImageNet (\cref{fig:selfattention}). The higher $r_t$ and discriminator input gradients indicate higher discriminative accuracy and greater input sensitivity, suggesting overfitting (\cref{tab:diagnostics_panels}). This is consistent with prior observations that vision transformers often require stronger regularization and larger data regimes~\cite{vit}. Although we do not use attention in our final models, a well-behaved magnitude-preserving attention block provides a basis for future architectures that require global interactions~\cite{gigagan} or conditioning~\cite{dalle2,parti}.

\section{Results}
\label{sec:experiments}
\vspace{-0.1cm}
Following the analyses in~\cref{sec:roadmap}, we evaluate image quality, distribution coverage, and generation cost on class-conditional ImageNet $256\times256$. To assess whether the benefit of magnitude preservation generalizes beyond ImageNet, we evaluate in pixel space on CIFAR-10 and FFHQ $256\times256$. In every setting, both networks are optimized from scratch, without pretrained discriminator features or external feature-alignment objectives. Our central result is that compact single-step GANs obtain strong fidelity alongside improving coverage as capacity grows. We report FID~\cite{fid,adm} and FD$_\mathrm{DINOv2}$~\cite{stein2023exposing}; \cref{app:implementation,app:results,app:which_fid} give the training details, protocol, and its rationale.

\begin{table}[t]
\centering
\newcommand{\capitem}{\par\small\noindent\hangindent=1em\hangafter=1\makebox[1em][l]{\textbullet}}%
\newcommand{\na}{\multicolumn{1}{c}{--}}%
\caption[R3GAN2 efficiently reaches low FID without guidance.]{\textbf{R3GAN2 efficiently reaches low FID without guidance.} Class-conditional ImageNet $256\times256$; \cref{tab:imagenet256_system_comparison_v2} adds more methods and standard deviations.
\capitem \textbf{FD}: 50k samples; mean of five seeds; $^\dagger$\,published under paper's protocol; `--': none or not reported.
\capitem \textbf{Feat.}: additional pretrained features in training, which can flatter that family's FD~\cite{kynkaanniemi2022role}. \textbf{I}: supervised ImageNet classifier, like FID's Inception; \textbf{D}: DINO family, like FD$_\mathrm{DINOv2}$'s. AE training (Domain) may also use them.
\capitem \textbf{Guide}: guidance reshapes the samples' distribution away from the model's learned conditional distribution. \textbf{CFG}: classifier-free guidance; \textbf{AG}: AutoGuidance; \textbf{CG}: classifier guidance from a pretrained classifier; subscript \textbf{t}: trained in, no sampling cost. TFLOPs include guidance.}
\label{tab:imagenet256_system_comparison_short}
\setlength{\tabcolsep}{4pt}
\renewcommand{\arraystretch}{1.05}
\resizebox{\linewidth}{!}{
\renewcommand*{\xspace}{}%
\begin{tabular}{@{}l l@{}r l@{}c l@{}r l@{\hspace{0.5pt}}S[table-format=3.2] S[table-format=2.2, round-mode=places, round-precision=2, table-space-text-post=$^\dagger$]@{\hspace{3pt}}S[table-format=3.1, round-mode=places, round-precision=1] S[table-format=1.2, round-mode=places, round-precision=2, table-space-text-post=$^\dagger$]@{\hspace{3pt}}S[table-format=3.1, round-mode=places, round-precision=1]@{}}
\toprule
& & & & & & & & & \multicolumn{2}{c}{FD$\downarrow$, unguided} & \multicolumn{2}{c}{FD$\downarrow$, guided} \\
\cmidrule(lr){10-11}\cmidrule(l){12-13}
Method                                 & Type             & Params              & Domain     & Feat. & Guide            & NFE          & \multicolumn{2}{c}{TFLOPs}        & {Incept.}                       & {DINOv2}         & {Incept.}           & {DINOv2}     \\
\midrule
MAR-H~\cite{mar}                       & AR               & 943\,M              & KL-16      & --    & CFG              & 256$\times$2 & $\approx$ & 189.52               & 2.35{$^\dagger$}                & \na              & 1.55{$^\dagger$}    & \na          \\
RAR-XXL~\cite{rar}                     & AR               & 1{,}500\,M          & MaskGIT-VQ & --    & CFG              & 256$\times$2 & $\approx$ &   1.73               & \na                             & \na              & 1.4914 & 160.904   \\
\midrule
JLT-B/1~\cite{fu2026jlt}               & Diffusion        & 130\,M              & FLUX.2 AE  & --    & CFG              & 99$\times$2  & $\approx$ &   9.75               & 16.121 & 367.33 & 2.9573 & 160.912   \\
DiT-XL/2~\cite{dit}                    & Diffusion        & \ParamsDiT\,M       & SD-VAE     & --    & CFG              & 250$\times$2 & $\approx$ & \TflopsDiT           & 9.62{$^\dagger$}                & \na              & \FidDiT{$^\dagger$} & \na          \\
SiT-XL/2{+}REPA~\cite{sit,repa}        & Diffusion        & 675\,M              & SD-VAE     & D     & CFG              & 250$\times$2 & $\approx$ & 100.64               & 5.90{$^\dagger$}                & \na              & 1.42{$^\dagger$}    & \na          \\
RAE~\cite{rae}                         & Diffusion        & 839\,M              & DINO-B     & --    & AG               & 50$\times$2  & $\approx$ &  18.00               & 1.5134 & 47.95        & 1.1471 & 35.93    \\
\midrule
$\alpha$-Flow-XL/2+~\cite{alphaflow}   & Flow-map         & 676\,M              & SD-VAE     & --    & CFG$_\mathrm{t}$ & 1            & $\approx$ &   0.86               & \na                             & \na              & 2.4639 & 152.704   \\
iMF-XL/2~\cite{imf}                    & Flow-map         & 610\,M              & SD-VAE     & --    & CFG$_\mathrm{t}$ & 1            & $\approx$ &   0.97               & 10.61020                         & 272.320          & 1.8170 & 105.38   \\
                                       &                  &                     &            &       & CFG$_\mathrm{t}$ & 2            & $\approx$ &   1.32               & \na                             & \na              & 1.6140           & 91.90    \\
FACM-XL/2~\cite{facm}                  & Flow-map         & 675\,M              & VA-VAE     & --    & CFG$_\mathrm{t}$ & 1            & $\approx$ &   0.86               & \na                             & \na              & 1.7240 & 82.389    \\
                                       & (distilled)      &                     &            &       & CFG$_\mathrm{t}$ & 2            & $\approx$ &   1.10               & \na                             & \na              & 1.3430           & 65.371    \\
\midrule
StyleGAN-XL~\cite{sgxl}                & GAN              & \ParamsStyleGANXL\,M & Pixel     & I     & CG$_\mathrm{t}$  & 1            &           & \TflopsStyleGANXL    & \na                             & \na              & 2.3420 & 214.904   \\
StyleSAN-XL~\cite{san}                 & GAN              & 166\,M              & Pixel      & I     & CG$_\mathrm{t}$  & 1            &           &   3.14               & \na                             & \na              & 2.2699 & 224.080   \\
GAT-XL/2~\cite{hyun2026gat}     & GAN       & \ParamsGAT\,M & SD-VAE & D & --      & 1     &                 & 0.86            & \FidGATFull                & \FdDinoGATFull     & \na                 & \na          \\
R3GAN2-\makebox[0pt][l]{S}\hphantom{M} (ours) & GAN       & \ParamsOursS\,M     & FLUX.2 AE  & --    & --               & 1            &           & \TflopsOursS         & \FidOursSFull                  & \FdDinoOursSFull       & \na                 & \na          \\
R3GAN2-\makebox[0pt][l]{M}\hphantom{M} (ours) & GAN       & \ParamsOursM\,M     & FLUX.2 AE  & --    & --               & 1            &           & \TflopsOursM         & \FidOursMFull                  & \FdDinoOursMFull       & \na                 & \na          \\
R3GAN2-\makebox[0pt][l]{L}\hphantom{M} (ours) & GAN       & \ParamsOursL\,M     & FLUX.2 AE  & --    & --               & 1            &           & \TflopsOursL         & \FidOursLFull                  & \FdDinoOursLFull       & \na                 & \na          \\
\bottomrule
\end{tabular}
}
\vspace{-0.6cm}
\end{table}

\subsection{ImageNet $256\times256$: Quality, Coverage, and Efficiency}
\label{sec:imagenet_results}

\vspace{-0.15cm}
\paragraph{Image quality and scaling.}
ImageNet has long posed a challenge for GANs. BigGAN~\cite{biggan} demonstrated high-fidelity synthesis but remained susceptible to training collapse and limited distribution coverage, while the StyleGAN~\cite{sg1,sg2,sg3} family struggled to extend its success to this diverse dataset. StyleGAN-XL~\cite{sgxl} achieved strong ImageNet results through a combination of pretrained convolutional and transformer feature networks, multiple projected discriminators~\cite{sauer2021projected}, progressive growing~\cite{pggan}, and auxiliary classifier guidance~\cite{adm}. R3GAN2 achieves better FID with a simpler adversarial setup: a single convolutional generator–discriminator pair trained jointly at a fixed resolution, without pretrained discriminator features or auxiliary classifier guidance. R3GAN2-S reaches FID \FidOursS with \ParamsOursS\,M, about one-tenth of StyleGAN-XL’s parameter count. It also matches the FID of the contemporary transformer GAN GAT-XL/2~\cite{hyun2026gat} (\num[round-mode=places,round-precision=2]{\FidGATFull}) with $35\times$ fewer parameters and with no pretrained features. Increasing architecture width further improves FID. R3GAN2-M also achieves lower FID than contemporary single-step generators iMF-XL/2~\cite{imf} and FACM-XL/2~\cite{facm}, using approximately one-tenth their generator parameters. Without guidance, our model at all three sizes outperforms diffusion methods DiT-XL/2~\cite{dit} and SiT-XL/2+REPA~\cite{sit,repa}, and R3GAN2 remains competitive against guided diffusion.
For DINOv2 FD, R3GAN2 also performs better than StyleGAN-XL. Compared to diffusion and one-step generators, R3GAN2 is less often competitive though continues to show improvements as model scale increases (samples in \cref{fig:samples-m-ffhq2-cifar3}).

\newcommand{\sgproot}{\dirFigures/sample-comparison-real/}
\input{\dirFigures/sample-comparison-real/fig-samples-m-ffhq2-cifar3}

\begin{wraptable}[17]{r}{0.5\linewidth}
\vspace{-0.04cm}
\centering
\newcommand{\capitem}{\par\small\noindent\hangindent=1em\hangafter=1\makebox[1em][l]{\textbullet}}%
\caption[R3GAN2 matches guided diffusion's precision with higher recall than earlier GANs.]{\small R3GAN2 matches diffusion's precision, with higher recall than earlier GANs. ImageNet $256\times256$.}
\label{tab:imagenet_quality_coverage}
\footnotesize
\setlength{\tabcolsep}{3pt}
\renewcommand*{\xspace}{}%
\sisetup{table-align-text-after=false}
\begin{tabular}{@{}l l S[table-format=1.2, round-mode=places, round-precision=2, round-pad=false, table-space-text-post=$^\dagger$] *{2}{S[table-format=1.3, round-mode=places, round-precision=3, round-pad=false, table-space-text-post=$^\dagger$]}@{}}
\toprule
Method & Guide & {FID$\downarrow$} & {Prec.$\uparrow$} & {Recall$\uparrow$} \\
\midrule
BigGAN-deep~\cite{biggan}                    & --               & 6.89208 & \PrecBigGANFull & \RecBigGANFull \\
StyleGAN-XL~\cite{sgxl}                      & CG$_\mathrm{t}$  & 2.34200 & \PrecStyleGANXLFull & \RecStyleGANXLFull \\
GAT-XL/2~\cite{hyun2026gat}           & --               & \FidGATFull & \PrecGATFull & \RecGATFull \\
R3GAN2-S (ours)                              & --               & \FidOursSFull & \PrecOursSFull & \RecOursSFull \\
R3GAN2-M (ours)                              & --               & \FidOursMFull & \PrecOursMFull & \RecOursMFull \\
R3GAN2-L (ours)                              & --               & \FidOursLFull & \PrecOursLFull & \RecOursLFull \\
\midrule
$\alpha$-Flow-XL/2+~\cite{alphaflow}         & CFG$_\mathrm{t}$ & 2.46394 & 0.76546 & 0.61374 \\
iMF-XL/2~\cite{imf}                          & CFG$_\mathrm{t}$ & 1.81696 & 0.78173 & 0.62530 \\
iMF-XL/2, $\omega{=}1$~\cite{imf}            & --               & 10.61020 & 0.62444 & 0.69766 \\
FACM-XL/2~\cite{facm}                        & CFG$_\mathrm{t}$ & 1.72396 & 0.78340 & 0.63300 \\
\midrule
ADM-G~\cite{adm}                             & CG               & \FidADMG{$^\dagger$} & 0.82{$^\dagger$} & 0.52{$^\dagger$} \\
LDM-4-G, $s{=}1.25$~\cite{rombach2022high}   & CFG              & 3.95{$^\dagger$} & 0.81{$^\dagger$} & 0.55{$^\dagger$} \\
DiT-XL/2-G, $s{=}1.50$~\cite{dit}            & CFG              & \FidDiT{$^\dagger$} & 0.83{$^\dagger$} & 0.57{$^\dagger$} \\
\bottomrule
\end{tabular}
\end{wraptable}
\vspace{-0.15cm}
\paragraph{Distribution coverage.}
Limited distribution coverage has long been a concern for GANs~\cite{adm}, with BigGAN-deep~\cite{biggan} obtaining recall of $\num[round-mode=places,round-precision=3]{\RecBigGANFull}$ and StyleGAN-XL~\cite{sgxl} of $\num[round-mode=places,round-precision=3]{\RecStyleGANXLFull}$. R3GAN2-S reaches recall of \RecOursS, increasing to \RecOursL for R3GAN2-L (\cref{tab:imagenet_quality_coverage}). GAT-XL/2~\cite{hyun2026gat} reaches recall of $\num[round-mode=places,round-precision=3]{\RecGATFull}$, which R3GAN2-M exceeds with $10\times$ fewer parameters. These coverage gains accompany lower FID while precision remains $\num[round-mode=places,round-precision=2]{\PrecOursSFull}$--$\num[round-mode=places,round-precision=2]{\PrecOursMFull}$ across scales, with R3GAN2-S matching StyleGAN-XL's precision (\PrecOursS versus $\num[round-mode=places,round-precision=3]{\PrecStyleGANXLFull}$). The joint improvement in fidelity and coverage shows that the limited coverage of earlier GANs is not intrinsic to adversarial training. The resulting precision--recall balance is comparable to that of representative guided diffusion models, despite R3GAN2 using no guidance: ADM-G ($0.52$), LDM-4-G ($0.55$; guidance scale $1.25$), and DiT-XL/2-G ($0.57$; guidance scale $1.50$), with similarly high precision of $0.81$--$0.83$~\cite{adm,rombach2022high,dit}. Contemporary guided one-step flow maps lean the other way, with higher recall ($0.61$--$0.63$) and lower precision ($0.77$--$0.78$); without guidance, iMF-XL/2 moves further that way.

\vspace{-0.1cm}
\paragraph{Generation efficiency.}
To generate a sample, guided DiT-XL/2~\cite{dit} requires $120$ TFLOPs over $250$ sampling steps with two evaluations per step for classifier-free guidance. One R3GAN2 sample requires one generator evaluation and one autoencoder decode: R3GAN2-S uses \TflopsOursS TFLOPs, with M at \TflopsOursM and L at \TflopsOursL, with AE decode included at $0.62$ TFLOPs. This is $190\times$ less than DiT-XL/2. 
Single-step models are more efficient than diffusion, and comparable to R3GAN2: iMF-XL/2~\cite{imf} uses $0.97$ TFLOPs and FACM-XL/2~\cite{facm} uses $0.86$ TFLOPs.
With a fixed and dominant decoding overhead, scaling R3GAN2 from S to L improves both FID and recall for little cost.

\vspace{-0.1cm}
\subsection{Pixel-Space Synthesis: FFHQ $256\times256$ and CIFAR-10}
\label{sec:pixel_results}
\vspace{-0.1cm}
For FFHQ synthesis, we use \config{C} rather than \config{D}, as we find empirically that this dataset favors a wider, shallower architecture. Our \ParamsOursFFHQ\,M-parameter generator achieves FID \FidOursFFHQ (\cref{tab:ffhq}), improving on R3GAN's $\num[round-mode=places,round-precision=2]{2.7564}$~\cite{r3gan}. This is comparable to StyleGAN-XL's $\num[round-mode=places,round-precision=2]{2.1949}$~\cite{sgxl}, while using fewer than half its 68\,M generator parameters and approximately $7\times$ fewer TFLOPs per image ($0.18$ versus $1.28$). We obtain these results directly in pixel space without an autoencoder or pretrained feature supervision in either network, whereas StyleGAN-XL uses pretrained ImageNet features in its discriminator.
On class-conditional CIFAR-10, R3GAN2 achieves FID \FidOursCIFAR (\cref{tab:cifar10}) with \ParamsOursCIFAR\,M generator parameters, improving on R3GAN's $\num[round-mode=places,round-precision=2]{1.9991}$~\cite{r3gan}. It also improves on class-conditional EDM~\cite{edm} ($\num[round-mode=places,round-precision=2]{1.8112}$), using a single network function evaluation compared with $35$ NFEs.

\begin{figure}[t]
    \centering
    \input{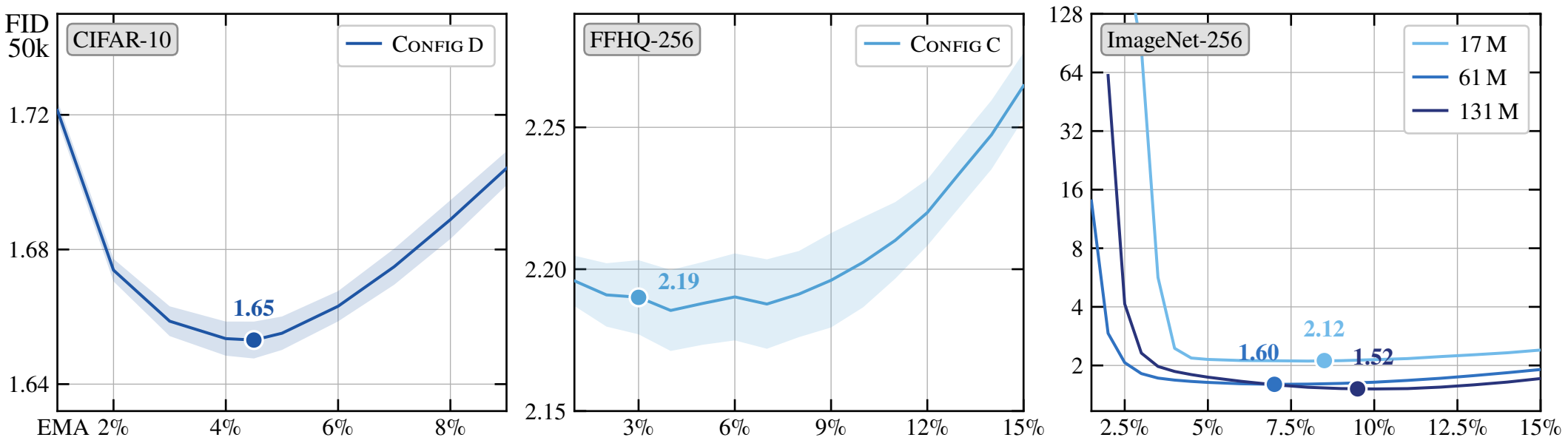}
    \caption{FID vs.\ post-hoc EMA length $\sigma_\mathrm{rel}$: mean of five runs; shading is standard error (on ImageNet, thinner than the line). Markers: each released model's $\sigma_\mathrm{rel}$ and five-run FID. We chose $\sigma_\mathrm{rel}$ on separate seeds to avoid biasing FID, so it is not the curve's minimum (on FFHQ, within one standard error of it).}
    \label{fig:ema_sensitivity}
\end{figure}
\vspace{-0.1cm}
\subsection{Post-hoc EMA Sensitivity}
\label{sec:ema_results}
\vspace{-0.1cm}
We use EDM2's post-hoc EMA reconstruction~\cite{edm2} to evaluate image quality across averaging horizons without retraining (\cref{fig:ema_sensitivity}). The released models use $\sigma_{\mathrm{rel}}$ of \EmaOursS\% (S), \EmaOursM\% (M) and \EmaOursL\% (L) on ImageNet, \EmaOursCIFAR\% on CIFAR-10 and \EmaOursFFHQ\% on FFHQ. Sensitivity varies across datasets: ImageNet and CIFAR-10 exhibit broad near-optimal regions, although very short horizons substantially degrade ImageNet quality. FFHQ is particularly insensitive: from 1\% to 9\%, FID varies less than between runs, and it rises only beyond about 10\%. Despite these differences, all of our models are less sensitive to the precise averaging horizon than EDM2, which exhibits a sharply defined optimum. The origin of this difference in averaging behavior remains unclear.

\FloatBarrier

\section{Discussion, Limitations, \& Future Work}
\label{sec:discussion}

\paragraph{Learning without pretrained feature supervision.}
R3GAN2 does not use pretrained feature backbones or external representation-alignment targets in either network. This differs from the pretrained discriminator features used by StyleGAN-XL~\cite{sgxl}, the alignment targets used by REPA~\cite{repa}, and the DINOv2 alignment of GAT-XL/2's discriminator~\cite{hyun2026gat}. Although this simplifies the adversarial training setup, it requires solving a harder joint learning problem: learning to generate while learning representations that define a meaningful measure of distributional discrepancy in high-dimensional space. Drifting Models~\cite{drift} illustrates this difficulty: its authors report unsuccessful ImageNet training without a feature encoder, even with VAE latents, and instead compute sample similarities in pretrained feature spaces. For ImageNet, R3GAN2 uses the FLUX.2 AE latent space, whose training data and procedure are not public. Our samples are bounded by the AE's reconstruction fidelity and inherit any biases of its training data, and other AEs may perform differently. However, R3GAN2's large efficiency gain is not explained by the FLUX.2 AE latent space: the JLT-B/1 diffusion model with 130\,M parameters, trained on the same latents, produces worse unguided results than our parameter-matched L model (FID \FidOursL vs.~16.12; DINOv2 FD \FdDinoOursL vs.~367.3). Improving the ability to learn representations within the generative training process is motivated by transfer-learning studies: on COCO~\cite{coco}, He~\etal~\cite{he2019rethinking} show that longer training allows randomly initialized models to match pretrained counterparts, while Zoph~\etal~\cite{zoph2020rethinking} find that more target-task data and stronger augmentation can diminish the benefits of pretraining. These findings motivate strengthening direct task learning, and our results demonstrate progress toward this goal by developing effective discriminator representations within joint adversarial optimization. This provides a foundation for further scaling.

\vspace{-0.1cm}
\paragraph{Efficiency implications for future generators.}
Computationally efficient adversarial generators imply promising future models using alternative autoencoders or generating directly in pixel space. Our results illustrate this opportunity: On FFHQ, direct pixel-space synthesis already realizes a sevenfold reduction in generation FLOPs relative to StyleGAN-XL~\cite{sgxl}. On ImageNet, excluding decoding, R3GAN2-M requires approximately $0.05$ TFLOPs per image, compared with $0.35$ for iMF-XL/2~\cite{imf} and $0.24$ for FACM-XL/2~\cite{facm}. The total cost is dominated by decoding; this finding motivates carrying efficient adversarial architectures into future generation systems with cheaper decoders (or none at all). Distilled decoders already make this practical: with TAEF2~\cite{taef2} for the FLUX.2 AE and the generator unchanged (a full class-conditional model over all 1{,}000 classes, in FP32), R3GAN2 generates ImageNet $256\times256$ images in real time in a web browser. R3GAN2-S runs at 30+ images per second on laptop-class AMD Radeon 880M GPUs, and R3GAN2-L at 60+ on desktop-class NVIDIA RTX 3080 GPUs. This speed costs some quality: decoded with TAEF2, R3GAN2-S has an FID of \FidOursSTaef rather than \FidOursS, with the same samples and evaluation protocol, so a better distilled decoder would narrow the gap.

\vspace{-0.1cm}
\paragraph{Untested scaling axes.} While our approach is efficient and shows evidence of scaling across our S, M, L models, behavior at higher resolutions ($512\times512$ and beyond), substantially larger models ($\geq$\,500\,M parameters), broader datasets, or under text-to-image conditioning remains untested. The self-attention diagnostic in \cref{sec:diagnostics}, which we present as opening a path to multimodal extensions, is itself stable but slightly underperforms our pure-convolutional \config{D}. The magnitude-preserving recipe itself could plateau or require revisiting at larger scales, and further tests of attention-based layers likely require a larger, more diverse training distribution. 

\vspace{-0.1cm}
\paragraph{Broader impacts.}
Generative models are often computationally expensive, using significant energy, and may drive the development of new data centers and power plants. On the positive side, our generator needs less inference compute than prior models of similar quality (\cref{tab:imagenet256_system_comparison_v2}), with potential influence on the development of other magnitude-preserving approaches. On the negative side, generative models are contentious as methods to create art, leading to the erasure of human-developed styles and low-quality mass-produced content, and our work makes it faster and cheaper to make such outputs.

\vspace{-0.1cm}
\paragraph{Conclusion.}
We identify discriminator magnitude growth as a key bottleneck for scaling GAN training to diverse high-resolution data and for producing efficient models. By replacing scale-exploitable components with magnitude-preserving layers, we effectively eliminate this pathology, enable depth scaling, and obtain highly efficient one-step ImageNet $256\times256$ generators. These results suggest that the limits of modern GANs are not inherent to adversarial training but depend upon restricting shortcut degenerate solutions found by discriminators to cheat the adversarial objective, such as the magnitude pathology that we investigate in this paper. Such degenerate solutions are analogous to reward hacking in reinforcement learning, and controlling magnitudes as an idea is gaining traction across a wider set of problems (activations in LLMs~\cite{attnmassive,attnsink,hlamassiveact}, optimizers that hold weight norms fixed~\cite{hyperball,muonh}, and recent large-scale models~\cite{inkling2small}). Further, our GAN results are achieved without any tricks or shortcuts like guidance or pretrained features, which can improve performance but divert research attention from potential fundamental improvements discoverable by studying freestanding models.

\begin{ack} NSF CAREER-2144956, Google's TPU Research Cloud, and Brown's secret NVIDIA B200 queue.
\end{ack}

{\small
\bibliographystyle{unsrtnat}
\bibliography{\dirRoot/main}

\begin{thebibliography}{141}
\providecommand{\natexlab}[1]{#1}
\providecommand{\url}[1]{\texttt{#1}}
\expandafter\ifx\csname urlstyle\endcsname\relax
  \providecommand{\doi}[1]{doi: #1}\else
  \providecommand{\doi}{doi: \begingroup \urlstyle{rm}\Url}\fi

\bibitem[Kingma and Welling(2014)]{vae}
Diederik~P Kingma and Max Welling.
\newblock Auto-encoding variational {Bayes}.
\newblock In \emph{International Conference on Learning Representations
  (ICLR)}, 2014.

\bibitem[Rezende and Mohamed(2015)]{flow}
Danilo Rezende and Shakir Mohamed.
\newblock Variational inference with normalizing flows.
\newblock In \emph{International conference on machine learning}, pages
  1530--1538. PMLR, 2015.

\bibitem[Goodfellow et~al.(2020)Goodfellow, Pouget-Abadie, Mirza, Xu,
  Warde-Farley, Ozair, Courville, and Bengio]{gan}
Ian Goodfellow, Jean Pouget-Abadie, Mehdi Mirza, Bing Xu, David Warde-Farley,
  Sherjil Ozair, Aaron Courville, and Yoshua Bengio.
\newblock Generative adversarial networks.
\newblock \emph{Communications of the ACM}, 63\penalty0 (11):\penalty0
  139--144, 2020.

\bibitem[Radford et~al.(2016)Radford, Metz, and Chintala]{dcgan}
Alec Radford, Luke Metz, and Soumith Chintala.
\newblock Unsupervised representation learning with deep convolutional
  generative adversarial networks.
\newblock In \emph{International Conference on Learning Representations
  (ICLR)}, 2016.

\bibitem[Yu et~al.(2022)Yu, Xu, Koh, Luong, Baid, Wang, Vasudevan, Ku, Yang,
  Ayan, et~al.]{parti}
Jiahui Yu, Yuanzhong Xu, Jing~Yu Koh, Thang Luong, Gunjan Baid, Zirui Wang,
  Vijay Vasudevan, Alexander Ku, Yinfei Yang, Burcu~Karagol Ayan, et~al.
\newblock Scaling autoregressive models for content-rich text-to-image
  generation.
\newblock \emph{Transactions on Machine Learning Research (TMLR)}, 2022.

\bibitem[Li et~al.(2024)Li, Tian, Li, Deng, and He]{mar}
Tianhong Li, Yonglong Tian, He~Li, Mingyang Deng, and Kaiming He.
\newblock Autoregressive image generation without vector quantization.
\newblock \emph{Advances in Neural Information Processing Systems},
  37:\penalty0 56424--56445, 2024.

\bibitem[Esser et~al.(2021)Esser, Rombach, and Ommer]{vqgan}
Patrick Esser, Robin Rombach, and Bj{\"o}rn Ommer.
\newblock Taming transformers for high-resolution image synthesis.
\newblock In \emph{Proceedings of the IEEE/CVF conference on computer vision
  and pattern recognition}, pages 12873--12883, 2021.

\bibitem[Ho et~al.(2020)Ho, Jain, and Abbeel]{ddpm}
Jonathan Ho, Ajay Jain, and Pieter Abbeel.
\newblock Denoising diffusion probabilistic models.
\newblock \emph{Advances in neural information processing systems},
  33:\penalty0 6840--6851, 2020.

\bibitem[Karras et~al.(2022)Karras, Aittala, Aila, and Laine]{edm}
Tero Karras, Miika Aittala, Timo Aila, and Samuli Laine.
\newblock Elucidating the design space of diffusion-based generative models.
\newblock \emph{Advances in Neural Information Processing Systems},
  35:\penalty0 26565--26577, 2022.

\bibitem[Karras et~al.(2024)Karras, Aittala, Lehtinen, Hellsten, Aila, and
  Laine]{edm2}
Tero Karras, Miika Aittala, Jaakko Lehtinen, Janne Hellsten, Timo Aila, and
  Samuli Laine.
\newblock Analyzing and improving the training dynamics of diffusion models.
\newblock In \emph{IEEE/CVF Conference on Computer Vision and Pattern
  Recognition (CVPR)}, pages 24174--24184, 2024.

\bibitem[Lipman et~al.(2023)Lipman, Chen, Ben-Hamu, Nickel, and Le]{flowmatch}
Yaron Lipman, Ricky~TQ Chen, Heli Ben-Hamu, Maximilian Nickel, and Matt Le.
\newblock Flow matching for generative modeling.
\newblock In \emph{International Conference on Learning Representations
  (ICLR)}, 2023.

\bibitem[Geng et~al.(2025)Geng, Deng, Bai, Kolter, and He]{meanflow}
Zhengyang Geng, Mingyang Deng, Xingjian Bai, J~Zico Kolter, and Kaiming He.
\newblock Mean flows for one-step generative modeling.
\newblock In \emph{Advances in Neural Information Processing Systems
  (NeurIPS)}, volume~38, 2025.

\bibitem[Deng et~al.(2026)Deng, Li, Li, Du, and He]{drift}
Mingyang Deng, He~Li, Tianhong Li, Yilun Du, and Kaiming He.
\newblock Generative modeling via drifting.
\newblock In \emph{Advances in Neural Information Processing Systems
  (NeurIPS)}, 2026.

\bibitem[Huang et~al.(2024)Huang, Gokaslan, Kuleshov, and Tompkin]{r3gan}
Nick Huang, Aaron Gokaslan, Volodymyr Kuleshov, and James Tompkin.
\newblock The {GAN} is dead; long live the {GAN}! {A} modern {GAN} baseline.
\newblock \emph{Advances in Neural Information Processing Systems},
  37:\penalty0 44177--44215, 2024.

\bibitem[Jolicoeur-Martineau(2019)]{rgan}
Alexia Jolicoeur-Martineau.
\newblock The relativistic discriminator: a key element missing from standard
  {GAN}.
\newblock In \emph{International Conference on Learning Representations
  (ICLR)}, 2019.

\bibitem[Sun et~al.(2020)Sun, Fang, and Schwing]{rpgan}
Ruoyu Sun, Tiantian Fang, and Alexander Schwing.
\newblock Towards a better global loss landscape of {GANs}.
\newblock \emph{Advances in Neural Information Processing Systems},
  33:\penalty0 10186--10198, 2020.

\bibitem[Mescheder et~al.(2018)Mescheder, Geiger, and Nowozin]{r1}
Lars Mescheder, Andreas Geiger, and Sebastian Nowozin.
\newblock Which training methods for {GANs} do actually converge?
\newblock In \emph{International conference on machine learning}, pages
  3481--3490. PMLR, 2018.

\bibitem[Krizhevsky and Hinton(2009)]{krizhevsky2009learning}
Alex Krizhevsky and Geoffrey~E Hinton.
\newblock Learning multiple layers of features from tiny images.
\newblock Technical report, University of Toronto, 2009.

\bibitem[Deng et~al.(2009)Deng, Dong, Socher, Li, Li, and Fei-Fei]{imgnet}
Jia Deng, Wei Dong, Richard Socher, Li-Jia Li, Kai Li, and Li~Fei-Fei.
\newblock {ImageNet}: A large-scale hierarchical image database.
\newblock In \emph{2009 IEEE Conference on Computer Vision and Pattern
  Recognition}, pages 248--255, 2009.
\newblock \doi{10.1109/CVPR.2009.5206848}.

\bibitem[Jordan et~al.(2024)Jordan, Jin, Boza, You, Cesista, Newhouse, and
  Bernstein]{muon}
Keller Jordan, Yuchen Jin, Vlado Boza, Jiacheng You, Franz Cesista, Laker
  Newhouse, and Jeremy Bernstein.
\newblock {Muon}: An optimizer for hidden layers in neural networks, 2024.
\newblock URL \url{https://kellerjordan.github.io/posts/muon/}.

\bibitem[Xie et~al.(2026)Xie, Wei, Cao, Zhao, Deng, Li, Dai, Gao, Chang, Yu,
  et~al.]{mhc}
Zhenda Xie, Yixuan Wei, Huanqi Cao, Chenggang Zhao, Chengqi Deng, Jiashi Li,
  Damai Dai, Huazuo Gao, Jiang Chang, Kuai Yu, et~al.
\newblock {mHC}: Manifold-constrained hyper-connections.
\newblock In \emph{International Conference on Machine Learning (ICML)}, 2026.

\bibitem[Bernstein(2025)]{stiefel}
Jeremy Bernstein.
\newblock Modular manifolds.
\newblock \emph{Thinking Machines Lab: Connectionism}, 2025.
\newblock \doi{10.64434/tml.20250926}.
\newblock URL \url{https://thinkingmachines.ai/blog/modular-manifolds/}.

\bibitem[Sauer et~al.(2021)Sauer, Chitta, M{\"u}ller, and
  Geiger]{sauer2021projected}
Axel Sauer, Kashyap Chitta, Jens M{\"u}ller, and Andreas Geiger.
\newblock Projected {GANs} converge faster.
\newblock \emph{Advances in Neural Information Processing Systems},
  34:\penalty0 17480--17492, 2021.

\bibitem[Sauer et~al.(2022)Sauer, Schwarz, and Geiger]{sgxl}
Axel Sauer, Katja Schwarz, and Andreas Geiger.
\newblock {StyleGAN-XL}: Scaling {StyleGAN} to large diverse datasets.
\newblock In \emph{ACM SIGGRAPH 2022 conference proceedings}, pages 1--10,
  2022.

\bibitem[Peebles and Xie(2023)]{dit}
William Peebles and Saining Xie.
\newblock Scalable diffusion models with transformers.
\newblock In \emph{Proceedings of the IEEE/CVF International Conference on
  Computer Vision}, pages 4195--4205, 2023.

\bibitem[Boer~Bohan(2026)]{taef2}
Ollin Boer~Bohan.
\newblock {TAEF2}: Tiny {AutoEncoder} for {FLUX.2}.
\newblock \url{https://huggingface.co/madebyollin/taef2}, 2026.

\bibitem[Boer~Bohan(2023)]{taesd}
Ollin Boer~Bohan.
\newblock {TAESD}: Tiny {AutoEncoder} for {Stable Diffusion}.
\newblock \url{https://github.com/madebyollin/taesd}, 2023.

\bibitem[Hyun et~al.(2026)Hyun, Lee, and Heo]{hyun2026gat}
Sangeek Hyun, MinKyu Lee, and Jae-Pil Heo.
\newblock Scalable {GAN}s with transformers.
\newblock In \emph{Proceedings of the 43rd International Conference on Machine
  Learning}, 2026.
\newblock arXiv:2509.24935.

\bibitem[Wu and He(2018)]{groupnorm}
Yuxin Wu and Kaiming He.
\newblock Group normalization.
\newblock In \emph{Proceedings of the European conference on computer vision
  (ECCV)}, pages 3--19, 2018.

\bibitem[Ba et~al.(2016)Ba, Kiros, and Hinton]{ln}
Jimmy~Lei Ba, Jamie~Ryan Kiros, and Geoffrey~E Hinton.
\newblock Layer normalization.
\newblock \emph{arXiv preprint arXiv:1607.06450}, 2016.

\bibitem[Karras et~al.(2020{\natexlab{a}})Karras, Laine, Aittala, Hellsten,
  Lehtinen, and Aila]{sg2}
Tero Karras, Samuli Laine, Miika Aittala, Janne Hellsten, Jaakko Lehtinen, and
  Timo Aila.
\newblock Analyzing and improving the image quality of {StyleGAN}.
\newblock In \emph{Proceedings of the IEEE/CVF conference on computer vision
  and pattern recognition}, pages 8110--8119, 2020{\natexlab{a}}.

\bibitem[Sadat et~al.(2024)Sadat, Buhmann, Bradley, Hilliges, and
  Weber]{litevae}
Seyedmorteza Sadat, Jakob Buhmann, Derek Bradley, Otmar Hilliges, and Romann~M
  Weber.
\newblock {LiteVAE}: Lightweight and efficient variational autoencoders for
  latent diffusion models.
\newblock In \emph{Advances in Neural Information Processing Systems
  (NeurIPS)}, volume~37, 2024.

\bibitem[Schoenholz et~al.(2017)Schoenholz, Gilmer, Ganguli, and
  Sohl-Dickstein]{meanfield}
Samuel~S Schoenholz, Justin Gilmer, Surya Ganguli, and Jascha Sohl-Dickstein.
\newblock Deep information propagation.
\newblock In \emph{International Conference on Learning Representations
  (ICLR)}, 2017.

\bibitem[Brock et~al.(2021{\natexlab{a}})Brock, De, Smith, and Simonyan]{nfnet}
Andrew Brock, Soham De, Samuel~L Smith, and Karen Simonyan.
\newblock High-performance large-scale image recognition without normalization.
\newblock In \emph{International Conference on Machine Learning}, pages
  1059--1071. PMLR, 2021{\natexlab{a}}.

\bibitem[Brock et~al.(2021{\natexlab{b}})Brock, De, and Smith]{nfnetv1}
Andrew Brock, Soham De, and Samuel~L Smith.
\newblock Characterizing signal propagation to close the performance gap in
  unnormalized {ResNets}.
\newblock In \emph{International Conference on Learning Representations
  (ICLR)}, 2021{\natexlab{b}}.

\bibitem[Arpit et~al.(2016)Arpit, Zhou, Kota, and Govindaraju]{lrelu}
Devansh Arpit, Yingbo Zhou, Bhargava Kota, and Venu Govindaraju.
\newblock Normalization propagation: A parametric technique for removing
  internal covariate shift in deep networks.
\newblock In \emph{International Conference on Machine Learning}, pages
  1168--1176. PMLR, 2016.

\bibitem[He et~al.(2016{\natexlab{a}})He, Zhang, Ren, and Sun]{resnet}
Kaiming He, Xiangyu Zhang, Shaoqing Ren, and Jian Sun.
\newblock Deep residual learning for image recognition.
\newblock In \emph{Proceedings of the IEEE conference on computer vision and
  pattern recognition}, pages 770--778, 2016{\natexlab{a}}.

\bibitem[He et~al.(2016{\natexlab{b}})He, Zhang, Ren, and Sun]{resnet2}
Kaiming He, Xiangyu Zhang, Shaoqing Ren, and Jian Sun.
\newblock Identity mappings in deep residual networks.
\newblock In \emph{European Conference on Computer Vision (ECCV)}, pages
  630--645. Springer, 2016{\natexlab{b}}.

\bibitem[Tian et~al.(2024)Tian, Jiang, Yuan, Peng, and Wang]{var}
Keyu Tian, Yi~Jiang, Zehuan Yuan, Bingyue Peng, and Liwei Wang.
\newblock Visual autoregressive modeling: Scalable image generation via
  next-scale prediction.
\newblock \emph{Advances in neural information processing systems},
  37:\penalty0 84839--84865, 2024.

\bibitem[{Black Forest Labs}(2025)]{flux2vae}
{Black Forest Labs}.
\newblock {FLUX.2}: Frontier visual intelligence.
\newblock \url{https://bfl.ai/blog/flux-2}, 2025.

\bibitem[Chen et~al.(2025)Chen, Cai, Chen, Xie, Yang, Tang, Li, Lu, and
  Han]{dcae}
Junyu Chen, Han Cai, Junsong Chen, Enze Xie, Shang Yang, Haotian Tang, Muyang
  Li, Yao Lu, and Song Han.
\newblock Deep compression autoencoder for efficient high-resolution diffusion
  models.
\newblock In \emph{International Conference on Learning Representations
  (ICLR)}, 2025.

\bibitem[Karras et~al.(2019)Karras, Laine, and Aila]{sg1}
Tero Karras, Samuli Laine, and Timo Aila.
\newblock A style-based generator architecture for generative adversarial
  networks.
\newblock In \emph{Proceedings of the IEEE/CVF conference on computer vision
  and pattern recognition}, pages 4401--4410, 2019.

\bibitem[Feng et~al.(2021)Feng, Zhao, and Zha]{noiseinject}
Ruili Feng, Deli Zhao, and Zheng-Jun Zha.
\newblock Understanding noise injection in {GANs}.
\newblock In Marina Meila and Tong Zhang, editors, \emph{Proceedings of the
  38th International Conference on Machine Learning}, volume 139 of
  \emph{Proceedings of Machine Learning Research}, pages 3284--3293. PMLR,
  18--24 Jul 2021.
\newblock URL \url{https://proceedings.mlr.press/v139/feng21g.html}.

\bibitem[Karras et~al.(2020{\natexlab{b}})Karras, Aittala, Hellsten, Laine,
  Lehtinen, and Aila]{sg2ada}
Tero Karras, Miika Aittala, Janne Hellsten, Samuli Laine, Jaakko Lehtinen, and
  Timo Aila.
\newblock Training generative adversarial networks with limited data.
\newblock \emph{Advances in neural information processing systems},
  33:\penalty0 12104--12114, 2020{\natexlab{b}}.

\bibitem[Miyato et~al.(2018)Miyato, Kataoka, Koyama, and Yoshida]{spectralnorm}
Takeru Miyato, Toshiki Kataoka, Masanori Koyama, and Yuichi Yoshida.
\newblock Spectral normalization for generative adversarial networks.
\newblock In \emph{International Conference on Learning Representations
  (ICLR)}, 2018.

\bibitem[Dosovitskiy et~al.(2021)Dosovitskiy, Beyer, Kolesnikov, Weissenborn,
  Zhai, Unterthiner, Dehghani, Minderer, Heigold, Gelly, et~al.]{vit}
Alexey Dosovitskiy, Lucas Beyer, Alexander Kolesnikov, Dirk Weissenborn,
  Xiaohua Zhai, Thomas Unterthiner, Mostafa Dehghani, Matthias Minderer, Georg
  Heigold, Sylvain Gelly, et~al.
\newblock An image is worth 16x16 words: Transformers for image recognition at
  scale.
\newblock In \emph{International Conference on Learning Representations
  (ICLR)}, 2021.

\bibitem[Kang et~al.(2023{\natexlab{a}})Kang, Zhu, Zhang, Park, Shechtman,
  Paris, and Park]{gigagan}
Minguk Kang, Jun-Yan Zhu, Richard Zhang, Jaesik Park, Eli Shechtman, Sylvain
  Paris, and Taesung Park.
\newblock Scaling up {GANs} for text-to-image synthesis.
\newblock In \emph{Proceedings of the IEEE/CVF Conference on Computer Vision
  and Pattern Recognition}, pages 10124--10134, 2023{\natexlab{a}}.

\bibitem[Ramesh et~al.(2022)Ramesh, Dhariwal, Nichol, Chu, and Chen]{dalle2}
Aditya Ramesh, Prafulla Dhariwal, Alex Nichol, Casey Chu, and Mark Chen.
\newblock Hierarchical text-conditional image generation with {CLIP} latents.
\newblock \emph{arXiv preprint arXiv:2204.06125}, 2022.

\bibitem[Heusel et~al.(2017)Heusel, Ramsauer, Unterthiner, Nessler, and
  Hochreiter]{fid}
Martin Heusel, Hubert Ramsauer, Thomas Unterthiner, Bernhard Nessler, and Sepp
  Hochreiter.
\newblock Gans trained by a two time-scale update rule converge to a local nash
  equilibrium.
\newblock \emph{Advances in neural information processing systems}, 30, 2017.

\bibitem[Dhariwal and Nichol(2021)]{adm}
Prafulla Dhariwal and Alexander Nichol.
\newblock Diffusion models beat {GANs} on image synthesis.
\newblock \emph{Advances in neural information processing systems},
  34:\penalty0 8780--8794, 2021.

\bibitem[Stein et~al.(2023)Stein, Cresswell, Hosseinzadeh, Sui, Ross,
  Villecroze, Liu, Caterini, Taylor, and Loaiza-Ganem]{stein2023exposing}
George Stein, Jesse~C. Cresswell, Rasa Hosseinzadeh, Yi~Sui, Brendan~Leigh
  Ross, Valentin Villecroze, Zhaoyan Liu, Anthony~L. Caterini, J.~Eric~T.
  Taylor, and Gabriel Loaiza-Ganem.
\newblock Exposing flaws of generative model evaluation metrics and their
  unfair treatment of diffusion models.
\newblock In \emph{Advances in Neural Information Processing Systems
  (NeurIPS)}, 2023.

\bibitem[Kynk{\"a}{\"a}nniemi et~al.(2023)Kynk{\"a}{\"a}nniemi, Karras,
  Aittala, Aila, and Lehtinen]{kynkaanniemi2022role}
Tuomas Kynk{\"a}{\"a}nniemi, Tero Karras, Miika Aittala, Timo Aila, and Jaakko
  Lehtinen.
\newblock The role of {ImageNet} classes in {Fr\'echet} {Inception} distance.
\newblock In \emph{International Conference on Learning Representations
  (ICLR)}, 2023.

\bibitem[Yu et~al.(2025{\natexlab{a}})Yu, He, Deng, Shen, and Chen]{rar}
Qihang Yu, Ju~He, Xueqing Deng, Xiaohui Shen, and Liang-Chieh Chen.
\newblock Randomized autoregressive visual generation.
\newblock In \emph{IEEE/CVF International Conference on Computer Vision
  (ICCV)}, pages 18431--18441, 2025{\natexlab{a}}.

\bibitem[Fu et~al.(2026)Fu, Wang, Zhou, Cen, and Zhu]{fu2026jlt}
Funing Fu, Tenghui Wang, Guanyu Zhou, Junyong Cen, and Qichao Zhu.
\newblock Equivalent flows, unequal learning: Clean-latent prediction in
  transformers.
\newblock \emph{arXiv preprint arXiv:2605.27102v3}, 2026.

\bibitem[Ma et~al.(2024)Ma, Goldstein, Albergo, Boffi, Vanden-Eijnden, and
  Xie]{sit}
Nanye Ma, Mark Goldstein, Michael~S. Albergo, Nicholas~M. Boffi, Eric
  Vanden-Eijnden, and Saining Xie.
\newblock {SiT}: Exploring flow and diffusion-based generative models with
  scalable interpolant transformers.
\newblock In \emph{European Conference on Computer Vision (ECCV)}, 2024.

\bibitem[Yu et~al.(2025{\natexlab{b}})Yu, Kwak, Jang, Jeong, Huang, Shin, and
  Xie]{repa}
Sihyun Yu, Sangkyung Kwak, Huiwon Jang, Jongheon Jeong, Jonathan Huang, Jinwoo
  Shin, and Saining Xie.
\newblock Representation alignment for generation: Training diffusion
  transformers is easier than you think.
\newblock In \emph{International Conference on Learning Representations
  (ICLR)}, 2025{\natexlab{b}}.

\bibitem[Zheng et~al.(2026)Zheng, Ma, Tong, and Xie]{rae}
Boyang Zheng, Nanye Ma, Shengbang Tong, and Saining Xie.
\newblock Diffusion transformers with representation autoencoders.
\newblock In \emph{International Conference on Learning Representations
  (ICLR)}, 2026.

\bibitem[Zhang et~al.(2026)Zhang, Siarohin, Menapace, Vasilkovsky, Tulyakov,
  Qu, and Skorokhodov]{alphaflow}
Huijie Zhang, Aliaksandr Siarohin, Willi Menapace, Michael Vasilkovsky, Sergey
  Tulyakov, Qing Qu, and Ivan Skorokhodov.
\newblock {AlphaFlow}: Understanding and improving {MeanFlow} models.
\newblock In \emph{International Conference on Learning Representations
  (ICLR)}, 2026.

\bibitem[Geng et~al.(2026)Geng, Lu, Wu, Shechtman, Kolter, and He]{imf}
Zhengyang Geng, Yiyang Lu, Zongze Wu, Eli Shechtman, J~Zico Kolter, and Kaiming
  He.
\newblock Improved mean flows: On the challenges of fastforward generative
  models.
\newblock In \emph{IEEE/CVF Conference on Computer Vision and Pattern
  Recognition (CVPR)}, 2026.

\bibitem[Peng et~al.(2026)Peng, Zhu, Liu, Wu, Li, Sun, and Wu]{facm}
Yansong Peng, Kai Zhu, Yu~Liu, Pingyu Wu, Hebei Li, Xiaoyan Sun, and Feng Wu.
\newblock {FACM}: Flow-anchored consistency models.
\newblock In \emph{International Conference on Learning Representations
  (ICLR)}, 2026.

\bibitem[Takida et~al.(2024)Takida, Imaizumi, Shibuya, Lai, Uesaka, Murata, and
  Mitsufuji]{san}
Yuhta Takida, Masaaki Imaizumi, Takashi Shibuya, Chieh-Hsin Lai, Toshimitsu
  Uesaka, Naoki Murata, and Yuki Mitsufuji.
\newblock {SAN}: Inducing metrizability of {GAN} with discriminative normalized
  linear layer.
\newblock In \emph{International Conference on Learning Representations
  (ICLR)}, 2024.

\bibitem[Brock et~al.(2019)Brock, Donahue, and Simonyan]{biggan}
Andrew Brock, Jeff Donahue, and Karen Simonyan.
\newblock Large scale {GAN} training for high fidelity natural image synthesis.
\newblock In \emph{International Conference on Learning Representations
  (ICLR)}, 2019.

\bibitem[Karras et~al.(2021)Karras, Aittala, Laine, H{\"a}rk{\"o}nen, Hellsten,
  Lehtinen, and Aila]{sg3}
Tero Karras, Miika Aittala, Samuli Laine, Erik H{\"a}rk{\"o}nen, Janne
  Hellsten, Jaakko Lehtinen, and Timo Aila.
\newblock Alias-free generative adversarial networks.
\newblock \emph{Advances in Neural Information Processing Systems},
  34:\penalty0 852--863, 2021.

\bibitem[Karras et~al.(2018)Karras, Aila, Laine, and Lehtinen]{pggan}
Tero Karras, Timo Aila, Samuli Laine, and Jaakko Lehtinen.
\newblock Progressive growing of {GAN}s for improved quality, stability, and
  variation.
\newblock In \emph{International Conference on Learning Representations
  (ICLR)}, 2018.

\bibitem[Rombach et~al.(2022)Rombach, Blattmann, Lorenz, Esser, and
  Ommer]{rombach2022high}
Robin Rombach, Andreas Blattmann, Dominik Lorenz, Patrick Esser, and Bj{\"o}rn
  Ommer.
\newblock High-resolution image synthesis with latent diffusion models.
\newblock In \emph{Proceedings of the IEEE/CVF conference on computer vision
  and pattern recognition}, pages 10684--10695, 2022.

\bibitem[Lin et~al.(2014)Lin, Maire, Belongie, Hays, Perona, Ramanan,
  Doll{\'a}r, and Zitnick]{coco}
Tsung-Yi Lin, Michael Maire, Serge Belongie, James Hays, Pietro Perona, Deva
  Ramanan, Piotr Doll{\'a}r, and C~Lawrence Zitnick.
\newblock Microsoft coco: Common objects in context.
\newblock In \emph{European conference on computer vision}, pages 740--755.
  Springer, 2014.

\bibitem[He et~al.(2019)He, Girshick, and Doll{\'a}r]{he2019rethinking}
Kaiming He, Ross Girshick, and Piotr Doll{\'a}r.
\newblock Rethinking imagenet pre-training.
\newblock In \emph{2019 IEEE/CVF International Conference on Computer Vision
  (ICCV)}, pages 4917--4926. IEEE, 2019.

\bibitem[Zoph et~al.(2020)Zoph, Ghiasi, Lin, Cui, Liu, Cubuk, and
  Le]{zoph2020rethinking}
Barret Zoph, Golnaz Ghiasi, Tsung-Yi Lin, Yin Cui, Hanxiao Liu, Ekin~Dogus
  Cubuk, and Quoc Le.
\newblock Rethinking pre-training and self-training.
\newblock \emph{Advances in neural information processing systems},
  33:\penalty0 3833--3845, 2020.

\bibitem[Sun et~al.(2024{\natexlab{a}})Sun, Chen, Kolter, and Liu]{attnmassive}
Mingjie Sun, Xinlei Chen, J~Zico Kolter, and Zhuang Liu.
\newblock Massive activations in large language models.
\newblock In \emph{First Conference on Language Modeling}, 2024{\natexlab{a}}.
\newblock URL \url{https://openreview.net/forum?id=F7aAhfitX6}.

\bibitem[Xiao et~al.(2024)Xiao, Tian, Chen, Han, and Lewis]{attnsink}
Guangxuan Xiao, Yuandong Tian, Beidi Chen, Song Han, and Mike Lewis.
\newblock Efficient streaming language models with attention sinks.
\newblock In \emph{The Twelfth International Conference on Learning
  Representations}, 2024.
\newblock URL \url{https://openreview.net/forum?id=NG7sS51zVF}.

\bibitem[Su et~al.(2026)Su, Sun, Zhuang, Zhang, Xiao, Shen, Xiong, Zhang, Zhou,
  Zhang, Wong, and Kuo]{hlamassiveact}
Zunhai Su, Bohan Sun, Xialie Zhuang, Shuibai Zhang, He~Xiao, Hui Shen, Jing
  Xiong, Hengyuan Zhang, Zhongzhu Zhou, Tiantian Zhang, Ngai Wong, and
  Chuan-Wei Kuo.
\newblock Massive activations in hybrid linear attention large language models:
  Pre-attention spikes and inter-spike plateaus.
\newblock \emph{arXiv preprint arXiv:2608.12149}, 2026.

\bibitem[Wen et~al.(2026)Wen, Dang, Lyu, Ma, and Liang]{hyperball}
Kaiyue Wen, Xingyu Dang, Kaifeng Lyu, Tengyu Ma, and Percy Liang.
\newblock Fantastic pretraining optimizers and where to find them {II}:
  {Hyperball} optimization.
\newblock \emph{arXiv preprint arXiv:2606.16899}, 2026.

\bibitem[Ren et~al.(2026)Ren, Liu, Shen, and Chen]{muonh}
Liliang Ren, Yang Liu, Yelong Shen, and Weizhu Chen.
\newblock Rethinking language model scaling under transferable hypersphere
  optimization.
\newblock \emph{arXiv preprint arXiv:2603.28743}, 2026.

\bibitem[{Thinking Machines Lab}(2026)]{inkling2small}
{Thinking Machines Lab}.
\newblock Introducing {Inkling} 2 {Small}.
\newblock \url{https://thinkingmachines.ai/news/inkling-2-small/}, November
  2026.

\bibitem[Sinkhorn and Knopp(1967)]{sinkhorn1967knopp}
Richard Sinkhorn and Paul Knopp.
\newblock Concerning nonnegative matrices and doubly stochastic matrices.
\newblock \emph{Pacific Journal of Mathematics}, 21\penalty0 (2):\penalty0
  343--348, 1967.

\bibitem[Zhu et~al.(2025)Zhu, Huang, Huang, Zeng, Mao, Wu, Min, and
  Zhou]{hyperconnections}
Defa Zhu, Hongzhi Huang, Zihao Huang, Yutao Zeng, Yunyao Mao, Banggu Wu, Qiyang
  Min, and Xun Zhou.
\newblock Hyper-connections.
\newblock In \emph{International Conference on Learning Representations
  (ICLR)}, 2025.

\bibitem[Boumal(2023)]{boumal2023intro}
Nicolas Boumal.
\newblock \emph{An Introduction to Optimization on Smooth Manifolds}.
\newblock Cambridge University Press, 2023.

\bibitem[Liu et~al.(2022)Liu, Mao, Wu, Feichtenhofer, Darrell, and
  Xie]{convnext}
Zhuang Liu, Hanzi Mao, Chao-Yuan Wu, Christoph Feichtenhofer, Trevor Darrell,
  and Saining Xie.
\newblock A {ConvNet} for the 2020s.
\newblock In \emph{Proceedings of the IEEE/CVF Conference on Computer Vision
  and Pattern Recognition}, pages 11976--11986, 2022.

\bibitem[Shi et~al.(2016)Shi, Caballero, Husz{\'a}r, Totz, Aitken, Bishop,
  Rueckert, and Wang]{pixshuffle}
Wenzhe Shi, Jose Caballero, Ferenc Husz{\'a}r, Johannes Totz, Andrew~P Aitken,
  Rob Bishop, Daniel Rueckert, and Zehan Wang.
\newblock Real-time single image and video super-resolution using an efficient
  sub-pixel convolutional neural network.
\newblock In \emph{Proceedings of the IEEE conference on computer vision and
  pattern recognition}, pages 1874--1883, 2016.

\bibitem[Jacot et~al.(2018)Jacot, Gabriel, and Hongler]{ntk}
Arthur Jacot, Franck Gabriel, and Cl{\'e}ment Hongler.
\newblock Neural tangent kernel: Convergence and generalization in neural
  networks.
\newblock \emph{Advances in neural information processing systems}, 31, 2018.

\bibitem[Franceschi et~al.(2023)Franceschi, Gartrell, Dos~Santos, Issenhuth,
  de~B{\'e}zenac, Chen, and Rakotomamonjy]{particle}
Jean-Yves Franceschi, Mike Gartrell, Ludovic Dos~Santos, Thibaut Issenhuth,
  Emmanuel de~B{\'e}zenac, Micka{\"e}l Chen, and Alain Rakotomamonjy.
\newblock Unifying {GANs} and score-based diffusion as generative particle
  models.
\newblock \emph{Advances in Neural Information Processing Systems},
  36:\penalty0 59729--59760, 2023.

\bibitem[Salimans and Kingma(2016)]{wn}
Tim Salimans and Diederik~P Kingma.
\newblock Weight normalization: A simple reparameterization to accelerate
  training of deep neural networks.
\newblock \emph{Advances in neural information processing systems}, 29, 2016.

\bibitem[Kingma and Ba(2015)]{kingma2014adam}
Diederik~P Kingma and Jimmy~Lei Ba.
\newblock {Adam}: A method for stochastic optimization.
\newblock In \emph{International Conference on Learning Representations
  (ICLR)}, 2015.

\bibitem[Nestler(2026)]{avnorm}
Lucas Nestler.
\newblock {AVnorm}.
\newblock \url{https://convergentthinking.sh/posts/avnorm/}, 2026.
\newblock Blog post.

\bibitem[Gu et~al.(2025{\natexlab{a}})Gu, Pang, Du, Liu, Zhang, Du, Wang, and
  Lin]{kvbias}
Xiangming Gu, Tianyu Pang, Chao Du, Qian Liu, Fengzhuo Zhang, Cunxiao Du,
  Ye~Wang, and Min Lin.
\newblock When attention sink emerges in language models: An empirical view.
\newblock In \emph{International Conference on Learning Representations
  (ICLR)}, 2025{\natexlab{a}}.

\bibitem[Gidel et~al.(2019)Gidel, Hemmat, Pezeshki, Le~Priol, Huang,
  Lacoste-Julien, and Mitliagkas]{ganmomentum}
Gauthier Gidel, Reyhane~Askari Hemmat, Mohammad Pezeshki, R{\'e}mi Le~Priol,
  Gabriel Huang, Simon Lacoste-Julien, and Ioannis Mitliagkas.
\newblock Negative momentum for improved game dynamics.
\newblock In \emph{The 22nd International Conference on Artificial Intelligence
  and Statistics}, pages 1802--1811. PMLR, 2019.

\bibitem[Kynk{\"a}{\"a}nniemi et~al.(2019)Kynk{\"a}{\"a}nniemi, Karras, Laine,
  Lehtinen, and Aila]{kynkaanniemi2019improved}
Tuomas Kynk{\"a}{\"a}nniemi, Tero Karras, Samuli Laine, Jaakko Lehtinen, and
  Timo Aila.
\newblock Improved precision and recall metric for assessing generative models.
\newblock \emph{Advances in Neural Information Processing Systems}, 32, 2019.

\bibitem[Zhou et~al.(2025)Zhou, Ermon, and Song]{imm}
Linqi Zhou, Stefano Ermon, and Jiaming Song.
\newblock Inductive moment matching.
\newblock In \emph{International Conference on Machine Learning (ICML)}, volume
  267 of \emph{Proceedings of Machine Learning Research}, 2025.

\bibitem[Tschannen et~al.(2025)Tschannen, Susano~Pinto, and
  Kolesnikov]{jetformer}
Michael Tschannen, Andr{\'e} Susano~Pinto, and Alexander Kolesnikov.
\newblock {JetFormer}: An autoregressive generative model of raw images and
  text.
\newblock In \emph{International Conference on Learning Representations
  (ICLR)}, 2025.

\bibitem[Chang et~al.(2022)Chang, Zhang, Jiang, Liu, and Freeman]{maskgit}
Huiwen Chang, Han Zhang, Lu~Jiang, Ce~Liu, and William~T Freeman.
\newblock {MaskGIT}: Masked generative image transformer.
\newblock In \emph{CVPR}, 2022.

\bibitem[Lee et~al.(2022{\natexlab{a}})Lee, Kim, Kim, Cho, and
  Han]{rqtransformer}
Doyup Lee, Chiheon Kim, Saehoon Kim, Minsu Cho, and Wook{-}Shin Han.
\newblock Autoregressive image generation using residual quantization.
\newblock In \emph{CVPR}, 2022{\natexlab{a}}.

\bibitem[Gu et~al.(2025{\natexlab{b}})Gu, Chen, Berthelot, Zheng, Wang, Zhang,
  Dinh, Bautista, Susskind, and Zhai]{starflow}
Jiatao Gu, Tianrong Chen, David Berthelot, Huangjie Zheng, Yuyang Wang,
  Ruixiang Zhang, Laurent Dinh, Miguel~Angel Bautista, Josh Susskind, and
  Shuangfei Zhai.
\newblock {STARFlow}: Scaling latent normalizing flows for high-resolution
  image synthesis.
\newblock In \emph{Advances in Neural Information Processing Systems
  (NeurIPS)}, volume~38, 2025{\natexlab{b}}.

\bibitem[Sun et~al.(2024{\natexlab{b}})Sun, Jiang, Chen, Zhang, Peng, Luo, and
  Yuan]{llamagen}
Peize Sun, Yi~Jiang, Shoufa Chen, Shilong Zhang, Bingyue Peng, Ping Luo, and
  Zehuan Yuan.
\newblock Autoregressive model beats diffusion: {Llama} for scalable image
  generation.
\newblock \emph{arXiv preprint arXiv:2406.06525}, 2024{\natexlab{b}}.

\bibitem[Ren et~al.(2025)Ren, Yu, He, Shen, Yuille, and Chen]{xar}
Sucheng Ren, Qihang Yu, Ju~He, Xiaohui Shen, Alan Yuille, and Liang-Chieh Chen.
\newblock Beyond next-token: Next-{X} prediction for autoregressive visual
  generation.
\newblock In \emph{IEEE/CVF International Conference on Computer Vision
  (ICCV)}, pages 15781--15791, 2025.

\bibitem[Hoogeboom et~al.(2023)Hoogeboom, Heek, and Salimans]{simplediffusion}
Emiel Hoogeboom, Jonathan Heek, and Tim Salimans.
\newblock simple diffusion: End-to-end diffusion for high resolution images.
\newblock In \emph{International Conference on Machine Learning (ICML)}, 2023.
\newblock arXiv:2301.11093.

\bibitem[Hoogeboom et~al.(2025)Hoogeboom, Mensink, Heek, Lamerigts, Gao, and
  Salimans]{sid2}
Emiel Hoogeboom, Thomas Mensink, Jonathan Heek, Kay Lamerigts, Ruiqi Gao, and
  Tim Salimans.
\newblock Simpler diffusion ({SiD2}): 1.5 {FID} on {ImageNet512} with
  pixel-space diffusion.
\newblock In \emph{IEEE/CVF Conference on Computer Vision and Pattern
  Recognition (CVPR)}, 2025.

\bibitem[Yao et~al.(2025)Yao, Yang, and Wang]{lightningdit}
Jingfeng Yao, Bin Yang, and Xinggang Wang.
\newblock Reconstruction vs. generation: Taming optimization dilemma in latent
  diffusion models.
\newblock In \emph{IEEE/CVF Conference on Computer Vision and Pattern
  Recognition (CVPR)}, pages 15703--15712, 2025.

\bibitem[Wang et~al.(2026{\natexlab{a}})Wang, Tian, Huang, and Wang]{ddt}
Shuai Wang, Zhi Tian, Weilin Huang, and Limin Wang.
\newblock {DDT}: Decoupled diffusion transformer.
\newblock In \emph{IEEE/CVF Conference on Computer Vision and Pattern
  Recognition (CVPR)}, 2026{\natexlab{a}}.

\bibitem[Song and Dhariwal(2024)]{icm}
Yang Song and Prafulla Dhariwal.
\newblock Improved techniques for training consistency models.
\newblock In \emph{The Twelfth International Conference on Learning
  Representations}, 2024.

\bibitem[Frans et~al.(2025)Frans, Hafner, Levine, and Abbeel]{shortcut}
Kevin Frans, Danijar Hafner, Sergey Levine, and Pieter Abbeel.
\newblock One step diffusion via shortcut models.
\newblock In \emph{International Conference on Learning Representations
  (ICLR)}, 2025.

\bibitem[Wang et~al.(2026{\natexlab{b}})Wang, Zhang, Yue, Yue, Li, Ouyang, and
  Bai]{tim}
ZiDong Wang, Yiyuan Zhang, Xiaoyu Yue, Xiangyu Yue, Yangguang Li, Wanli Ouyang,
  and Lei Bai.
\newblock Transition models: Rethinking the generative learning objective.
\newblock In \emph{IEEE/CVF Conference on Computer Vision and Pattern
  Recognition (CVPR)}, 2026{\natexlab{b}}.

\bibitem[Chen et~al.(2026)Chen, Zhang, Tan, Guibas, Wetzstein, and Bi]{piflow}
Hansheng Chen, Kai Zhang, Hao Tan, Leonidas Guibas, Gordon Wetzstein, and Sai
  Bi.
\newblock {$\pi$-Flow}: Policy-based few-step generation via imitation
  distillation.
\newblock In \emph{International Conference on Learning Representations
  (ICLR)}, 2026.

\bibitem[Kang et~al.(2023{\natexlab{b}})Kang, Shin, and Park]{studio}
Minguk Kang, Joonghyuk Shin, and Jaesik Park.
\newblock {StudioGAN}: a taxonomy and benchmark of {GANs} for image synthesis.
\newblock \emph{IEEE Transactions on Pattern Analysis and Machine
  Intelligence}, 2023{\natexlab{b}}.

\bibitem[Song et~al.(2021{\natexlab{a}})Song, Sohl-Dickstein, Kingma, Kumar,
  Ermon, and Poole]{sde}
Yang Song, Jascha Sohl-Dickstein, Diederik~P Kingma, Abhishek Kumar, Stefano
  Ermon, and Ben Poole.
\newblock Score-based generative modeling through stochastic differential
  equations.
\newblock In \emph{International Conference on Learning Representations
  (ICLR)}, 2021{\natexlab{a}}.

\bibitem[Song et~al.(2021{\natexlab{b}})Song, Meng, and Ermon]{ddim}
Jiaming Song, Chenlin Meng, and Stefano Ermon.
\newblock Denoising diffusion implicit models.
\newblock In \emph{International Conference on Learning Representations},
  2021{\natexlab{b}}.

\bibitem[Jiang et~al.(2021)Jiang, Chang, and Wang]{transgan}
Yifan Jiang, Shiyu Chang, and Zhangyang Wang.
\newblock {TransGAN}: Two pure transformers can make one strong {GAN}, and that
  can scale up.
\newblock In \emph{Advances in Neural Information Processing Systems},
  volume~34, 2021.

\bibitem[Lee et~al.(2022{\natexlab{b}})Lee, Chang, Jiang, Zhang, Tu, and
  Liu]{vitgan}
Kwonjoon Lee, Huiwen Chang, Lu~Jiang, Han Zhang, Zhuowen Tu, and Ce~Liu.
\newblock {ViTGAN}: Training {GANs} with vision transformers.
\newblock In \emph{International Conference on Learning Representations
  (ICLR)}, 2022{\natexlab{b}}.

\bibitem[Xiao et~al.(2022)Xiao, Kreis, and Vahdat]{ddgan}
Zhisheng Xiao, Karsten Kreis, and Arash Vahdat.
\newblock Tackling the generative learning trilemma with denoising diffusion
  {GANs}.
\newblock In \emph{International Conference on Learning Representations
  (ICLR)}, 2022.

\bibitem[Wang et~al.(2023)Wang, Zheng, He, Chen, and Zhou]{diffusiongan}
Zhendong Wang, Huangjie Zheng, Pengcheng He, Weizhu Chen, and Mingyuan Zhou.
\newblock {Diffusion-GAN}: Training {GANs} with diffusion.
\newblock In \emph{The Eleventh International Conference on Learning
  Representations}, 2023.

\bibitem[Lu et~al.(2024)Lu, Salah, and Poppe]{compsampling}
Hui Lu, Albert~Ali Salah, and Ronald Poppe.
\newblock Compensation sampling for improved convergence in diffusion models.
\newblock In \emph{European Conference on Computer Vision (ECCV)}, 2024.

\bibitem[Preechakul et~al.(2022)Preechakul, Chatthee, Wizadwongsa, and
  Suwajanakorn]{diffae}
Konpat Preechakul, Nattanat Chatthee, Suttisak Wizadwongsa, and Supasorn
  Suwajanakorn.
\newblock Diffusion autoencoders: Toward a meaningful and decodable
  representation.
\newblock In \emph{Proceedings of the IEEE/CVF Conference on Computer Vision
  and Pattern Recognition (CVPR)}, pages 10619--10629, June 2022.

\bibitem[Singh et~al.(2023)Singh, Shukla, and Turaga]{polyinr}
Rajhans Singh, Ankita Shukla, and Pavan Turaga.
\newblock Polynomial implicit neural representations for large diverse
  datasets.
\newblock In \emph{Proceedings of the IEEE/CVF Conference on Computer Vision
  and Pattern Recognition (CVPR)}, pages 2041--2051, 2023.

\bibitem[Parmar et~al.(2022)Parmar, Zhang, and Zhu]{parmar2022aliased}
Gaurav Parmar, Richard Zhang, and Jun-Yan Zhu.
\newblock On aliased resizing and surprising subtleties in {GAN} evaluation.
\newblock In \emph{Proceedings of the IEEE/CVF Conference on Computer Vision
  and Pattern Recognition (CVPR)}, 2022.

\bibitem[Chong and Forsyth(2020)]{chong2020effectively}
Min~Jin Chong and David Forsyth.
\newblock Effectively unbiased {FID} and {Inception} score and where to find
  them.
\newblock In \emph{Proceedings of the IEEE/CVF Conference on Computer Vision
  and Pattern Recognition (CVPR)}, 2020.

\bibitem[Lucic et~al.(2018)Lucic, Kurach, Michalski, Gelly, and
  Bousquet]{lucic2018gans}
Mario Lucic, Karol Kurach, Marcin Michalski, Sylvain Gelly, and Olivier
  Bousquet.
\newblock Are {GANs} created equal? {A} large-scale study.
\newblock In \emph{Advances in Neural Information Processing Systems
  (NeurIPS)}, 2018.

\bibitem[Chan et~al.(2021)Chan, Monteiro, Kellnhofer, Wu, and Wetzstein]{pigan}
Eric~R Chan, Marco Monteiro, Petr Kellnhofer, Jiajun Wu, and Gordon Wetzstein.
\newblock pi-gan: Periodic implicit generative adversarial networks for
  3d-aware image synthesis.
\newblock In \emph{Proceedings of the IEEE/CVF conference on computer vision
  and pattern recognition}, pages 5799--5809, 2021.

\bibitem[Chan et~al.(2022)Chan, Lin, Chan, Nagano, Pan, De~Mello, Gallo,
  Guibas, Tremblay, Khamis, et~al.]{eg3d}
Eric~R Chan, Connor~Z Lin, Matthew~A Chan, Koki Nagano, Boxiao Pan, Shalini
  De~Mello, Orazio Gallo, Leonidas~J Guibas, Jonathan Tremblay, Sameh Khamis,
  et~al.
\newblock Efficient geometry-aware 3d generative adversarial networks.
\newblock In \emph{Proceedings of the IEEE/CVF Conference on Computer Vision
  and Pattern Recognition}, pages 16123--16133, 2022.

\bibitem[Bora et~al.(2018)Bora, Price, and Dimakis]{ambientgan}
Ashish Bora, Eric Price, and Alexandros~G. Dimakis.
\newblock {AmbientGAN}: Generative models from lossy measurements.
\newblock In \emph{International Conference on Learning Representations
  (ICLR)}, 2018.

\bibitem[Sauer et~al.(2024)Sauer, Lorenz, Blattmann, and Rombach]{add}
Axel Sauer, Dominik Lorenz, Andreas Blattmann, and Robin Rombach.
\newblock Adversarial diffusion distillation.
\newblock In \emph{Proceedings of the European Conference on Computer Vision
  (ECCV)}, 2024.

\bibitem[Yin et~al.(2024)Yin, Gharbi, Park, Zhang, Shechtman, Durand, and
  Freeman]{dmd2}
Tianwei Yin, Micha{\"e}l Gharbi, Taesung Park, Richard Zhang, Eli Shechtman,
  Fr{\'e}do Durand, and William~T. Freeman.
\newblock Improved distribution matching distillation for fast image synthesis.
\newblock In \emph{Advances in Neural Information Processing Systems
  (NeurIPS)}, 2024.

\bibitem[Gulrajani et~al.(2017)Gulrajani, Ahmed, Arjovsky, Dumoulin, and
  Courville]{wgan-gp}
Ishaan Gulrajani, Faruk Ahmed, Martin Arjovsky, Vincent Dumoulin, and Aaron~C
  Courville.
\newblock Improved training of wasserstein gans.
\newblock \emph{Advances in neural information processing systems}, 30, 2017.

\bibitem[Wang et~al.(2018{\natexlab{a}})Wang, Yu, Wu, Gu, Liu, Dong, Qiao, and
  Change~Loy]{esrgan}
Xintao Wang, Ke~Yu, Shixiang Wu, Jinjin Gu, Yihao Liu, Chao Dong, Yu~Qiao, and
  Chen Change~Loy.
\newblock Esrgan: Enhanced super-resolution generative adversarial networks.
\newblock In \emph{Proceedings of the European conference on computer vision
  (ECCV) workshops}, pages 0--0, 2018{\natexlab{a}}.

\bibitem[Shokri et~al.(2017)Shokri, Stronati, Song, and
  Shmatikov]{shokri2017membership}
Reza Shokri, Marco Stronati, Congzheng Song, and Vitaly Shmatikov.
\newblock Membership inference attacks against machine learning models.
\newblock In \emph{IEEE Symposium on Security and Privacy (S\&P)}, 2017.
\newblock \doi{10.1109/SP.2017.41}.

\bibitem[Hayes et~al.(2019)Hayes, Melis, Danezis, and De~Cristofaro]{logan}
Jamie Hayes, Luca Melis, George Danezis, and Emiliano De~Cristofaro.
\newblock {LOGAN}: Membership inference attacks against generative models.
\newblock \emph{Proceedings on Privacy Enhancing Technologies}, 2019.
\newblock \doi{10.2478/popets-2019-0008}.

\bibitem[Pizzi et~al.(2022)Pizzi, Dutta~Roy, Nagavara~Ravindra, Goyal, and
  Douze]{sscd}
Ed~Pizzi, Sreya Dutta~Roy, Sugosh Nagavara~Ravindra, Priya Goyal, and Matthijs
  Douze.
\newblock A self-supervised descriptor for image copy detection.
\newblock In \emph{Proceedings of the IEEE/CVF Conference on Computer Vision
  and Pattern Recognition (CVPR)}, pages 14512--14522, 2022.

\bibitem[Somepalli et~al.(2023)Somepalli, Singla, Goldblum, Geiping, and
  Goldstein]{somepalli2023diffusion}
Gowthami Somepalli, Vasu Singla, Micah Goldblum, Jonas Geiping, and Tom
  Goldstein.
\newblock Diffusion art or digital forgery? {Investigating} data replication in
  diffusion models.
\newblock In \emph{Proceedings of the IEEE/CVF Conference on Computer Vision
  and Pattern Recognition (CVPR)}, pages 6048--6058, 2023.

\bibitem[Sim{\'e}oni et~al.(2025)Sim{\'e}oni, Vo, Seitzer, Baldassarre, Oquab,
  Jose, Khalidov, Szafraniec, Yi, Ramamonjisoa, Massa, Haziza, Wehrstedt, Wang,
  Darcet, Moutakanni, Sentana, Roberts, Vedaldi, Tolan, Brandt, Couprie,
  Mairal, J{\'e}gou, Labatut, and Bojanowski]{dinov3}
Oriane Sim{\'e}oni, Huy~V. Vo, Maximilian Seitzer, Federico Baldassarre, Maxime
  Oquab, Cijo Jose, Vasil Khalidov, Marc Szafraniec, Seungeun Yi, Micha{\"e}l
  Ramamonjisoa, Francisco Massa, Daniel Haziza, Luca Wehrstedt, Jianyuan Wang,
  Timoth{\'e}e Darcet, Th{\'e}o Moutakanni, Leonel Sentana, Claire Roberts,
  Andrea Vedaldi, Jamie Tolan, John Brandt, Camille Couprie, Julien Mairal,
  Herv{\'e} J{\'e}gou, Patrick Labatut, and Piotr Bojanowski.
\newblock {DINOv3}.
\newblock \emph{arXiv preprint arXiv:2508.10104}, 2025.

\bibitem[Shazeer(2020)]{glu}
Noam Shazeer.
\newblock {GLU} variants improve transformer.
\newblock \emph{arXiv preprint arXiv:2002.05202}, 2020.

\bibitem[So et~al.(2021)So, Ma{\'n}ke, Liu, Dai, Shazeer, and Le]{primer}
David So, Wojciech Ma{\'n}ke, Hanxiao Liu, Zihang Dai, Noam Shazeer, and Quoc~V
  Le.
\newblock Searching for efficient transformers for language modeling.
\newblock \emph{Advances in neural information processing systems},
  34:\penalty0 6010--6022, 2021.

\bibitem[Mont\'{u}far et~al.(2014)Mont\'{u}far, Pascanu, Cho, and
  Bengio]{montufar2014}
Guido Mont\'{u}far, Razvan Pascanu, Kyunghyun Cho, and Yoshua Bengio.
\newblock On the number of linear regions of deep neural networks.
\newblock In Z.~Ghahramani, M.~Welling, C.~Cortes, N.~Lawrence, and
  K.~Weinberger, editors, \emph{Advances in Neural Information Processing
  Systems}, volume~27. Curran Associates, Inc., 2014.
\newblock URL
  \url{https://proceedings.neurips.cc/paper_files/paper/2014/file/fa6f2a469cc4d61a92d96e74617c3d2a-Paper.pdf}.

\bibitem[Yu et~al.(2026)Yu, Xiong, Nie, Sheng, Liu, and Luo]{pit}
Yongsheng Yu, Wei Xiong, Weili Nie, Yichen Sheng, Shiqiu Liu, and Jiebo Luo.
\newblock {PixelDiT}: Pixel diffusion transformers for image generation.
\newblock In \emph{Proceedings of the IEEE/CVF Conference on Computer Vision
  and Pattern Recognition (CVPR)}, pages 14273--14282, June 2026.

\bibitem[Ma et~al.(2026)Ma, Wei, Wang, Zhang, and Tian]{deco}
Zehong Ma, Longhui Wei, Shuai Wang, Shiliang Zhang, and Qi~Tian.
\newblock {DeCo}: Frequency-decoupled pixel diffusion for end-to-end image
  generation.
\newblock In \emph{Proceedings of the IEEE/CVF Conference on Computer Vision
  and Pattern Recognition (CVPR)}, pages 43600--43610, June 2026.

\bibitem[Jun et~al.(2020)Jun, Child, Chen, Schulman, Ramesh, Radford, and
  Sutskever]{disaug}
Heewoo Jun, Rewon Child, Mark Chen, John Schulman, Aditya Ramesh, Alec Radford,
  and Ilya Sutskever.
\newblock Distribution augmentation for generative modeling.
\newblock In Hal~Daumé III and Aarti Singh, editors, \emph{Proceedings of the
  37th International Conference on Machine Learning}, volume 119 of
  \emph{Proceedings of Machine Learning Research}, pages 5006--5019. PMLR,
  13--18 Jul 2020.
\newblock URL \url{https://proceedings.mlr.press/v119/jun20a.html}.

\bibitem[Koike et~al.(2026)Koike, Nakagawa, Waida, and Kanamori]{scalegan}
Yoshitaka Koike, Takumi Nakagawa, Hiroki Waida, and Takafumi Kanamori.
\newblock Noiseless {Diffusion-GAN}: Scaling-based data augmentation for
  generative models.
\newblock \emph{Neural Networks}, 197:\penalty0 108458, 2026.
\newblock ISSN 0893-6080.
\newblock \doi{10.1016/j.neunet.2025.108458}.
\newblock URL
  \url{https://www.sciencedirect.com/science/article/pii/S0893608025013395}.

\bibitem[Wang et~al.(2018{\natexlab{b}})Wang, Liu, Zhu, Tao, Kautz, and
  Catanzaro]{pix2pixhd}
Ting-Chun Wang, Ming-Yu Liu, Jun-Yan Zhu, Andrew Tao, Jan Kautz, and Bryan
  Catanzaro.
\newblock High-resolution image synthesis and semantic manipulation with
  conditional {GANs}.
\newblock In \emph{Proceedings of the IEEE Conference on Computer Vision and
  Pattern Recognition (CVPR)}, June 2018{\natexlab{b}}.

\bibitem[Dasoulas et~al.(2021)Dasoulas, Scaman, and Virmaux]{lipschitzattn}
George Dasoulas, Kevin Scaman, and Aladin Virmaux.
\newblock Lipschitz normalization for self-attention layers with application to
  graph neural networks.
\newblock In Marina Meila and Tong Zhang, editors, \emph{Proceedings of the
  38th International Conference on Machine Learning}, volume 139 of
  \emph{Proceedings of Machine Learning Research}, pages 2456--2466. PMLR,
  18--24 Jul 2021.
\newblock URL \url{https://proceedings.mlr.press/v139/dasoulas21a.html}.

\bibitem[Su et~al.(2024)Su, Ahmed, Lu, Pan, Bo, and Liu]{rope}
Jianlin Su, Murtadha Ahmed, Yu~Lu, Shengfeng Pan, Wen Bo, and Yunfeng Liu.
\newblock {RoFormer}: Enhanced transformer with rotary position embedding.
\newblock \emph{Neurocomputing}, 568:\penalty0 127063, 2024.
\newblock ISSN 0925-2312.
\newblock \doi{10.1016/j.neucom.2023.127063}.
\newblock URL
  \url{https://www.sciencedirect.com/science/article/pii/S0925231223011864}.

\bibitem[Wu et~al.(2021)Wu, Xiao, Codella, Liu, Dai, Yuan, and Zhang]{cvt}
Haiping Wu, Bin Xiao, Noel Codella, Mengchen Liu, Xiyang Dai, Lu~Yuan, and Lei
  Zhang.
\newblock {CvT}: Introducing convolutions to vision transformers.
\newblock In \emph{Proceedings of the IEEE/CVF International Conference on
  Computer Vision (ICCV)}, pages 22--31, October 2021.

\bibitem[{Kimi Team} et~al.(2025){Kimi Team}, Zhang, Lin, Yao, Hu, Meng, Liu,
  Men, Yang, Li, et~al.]{kimilinear}
{Kimi Team}, Yu~Zhang, Zongyu Lin, Xingcheng Yao, Jiaxi Hu, Fanqing Meng,
  Chengyin Liu, Xin Men, Songlin Yang, Zhiyuan Li, et~al.
\newblock {Kimi Linear}: An expressive, efficient attention architecture.
\newblock \emph{arXiv preprint arXiv:2510.26692}, 2025.

\bibitem[Lie(2023)]{lie2023cerebras}
Sean Lie.
\newblock Cerebras architecture deep dive: First look inside the
  hardware/software co-design for deep learning.
\newblock \emph{IEEE Micro}, 43\penalty0 (3):\penalty0 18--30, 2023.

\bibitem[Abts et~al.(2020)Abts, Ross, Sparling, Wong-VanHaren,
  et~al.]{abts2020think}
Dennis Abts, Jonathan Ross, Jonathan Sparling, Mark Wong-VanHaren, et~al.
\newblock Think fast: A tensor streaming processor ({TSP}) for accelerating
  deep learning workloads.
\newblock In \emph{ACM/IEEE International Symposium on Computer Architecture
  (ISCA)}, pages 145--158, 2020.
\newblock \doi{10.1109/ISCA45697.2020.00023}.

\end{thebibliography}
}

\appendix

\clearpage
\appendix
\crefalias{section}{appendix}\crefalias{subsection}{appendix}  %
\counterwithin{figure}{section}\counterwithin{table}{section}  %

\section*{Appendix Overview}

{\setlength{\leftmargini}{1.3em}%
\begin{itemize}
    \item[\ref{app:magnitude}] \textbf{\nameref{app:magnitude}.} Defines the activation-magnitude statistics used throughout the paper and compares them for $G$ and $D$ across the roadmap (\cref{app:magnitude_stats}); constructs a kernel discriminator showing that the $R_1$ and $R_2$ penalties do not prevent unbounded discriminator activation magnitude (\cref{app:scale_degeneracy}); and measures the amplification of persistent discriminative directions (\cref{app:persistent_amplify}).
    \item[\ref{app:mp_constraints}] \textbf{\nameref{app:mp_constraints}.} Discusses alternative weight constraints and shows how row-wise $\ell_2$ normalization still permits spectral sharpening (\cref{app:spectral_sharpening}).
    \item[\ref{app:roadmap}] \textbf{\nameref{app:roadmap}.} Details the changes that define \config{B} and \config{C}: the preliminary improvements of \config{B}, the magnitude-preserving architecture of \config{C} (ablated in \cref{tab:config_c_ablation_main}), and the resampling operators.
    \item[\ref{app:diagnostics}] \textbf{\nameref{app:diagnostics}.} Details the diagnostic ablations: explicit discriminator gain, alternative weight constraints, and magnitude-preserving self-attention.
    \item[\ref{app:implementation}] \textbf{\nameref{app:implementation}.} Lists the hyperparameters and schedules of our final models (\cref{tab:hyperparam}) and describes our efficient implementation: an explicit VJP for the gradient penalty, mixed precision, custom CUDA kernels, and measured training throughput.
    \item[\ref{app:results}] \textbf{\nameref{app:results}.} The evaluation protocol, the full ImageNet comparison (\cref{tab:imagenet256_system_comparison_v2}), a breakdown of inference cost (\cref{fig:flops_barchart}), the CIFAR-10 and FFHQ comparisons (\cref{tab:cifar10,tab:ffhq}), further metrics (\cref{tab:additional_metrics}), and qualitative samples.
    \item[\ref{app:which_fid}] \textbf{\nameref{app:which_fid}} Explains each choice in our FID protocol, measures how far each moves our FID (\cref{tab:fid_variation}), and shows how the choice of reference statistics shifts and reorders baselines.
    \item[\ref{app:questions}] \textbf{\nameref{app:questions}.} This section includes results on using the discriminator as a classifier and memorization.
    \item[\ref{sec:negative_results}] \textbf{\nameref{sec:negative_results}.} Ideas that did not help, directions for future work, and why one-step convolutional generators may suit dataflow accelerators.
\end{itemize}}

\section{Activation Magnitude Dynamics}
\label{app:magnitude}

This section provides a more detailed analysis of the activation-magnitude behavior discussed in \cref{sec:background}. First, we define the magnitude statistics used throughout the paper and compare their evolution in the generator and discriminator. Then, we examine the discriminator-side phenomenon more closely through an exactly analyzable scale-degenerate construction and an empirical analysis of persistent discriminative responses.

\subsection{Magnitude Measurements}
\label{app:magnitude_stats}
\paragraph{Measurement.}
Following Karras~\etal~\cite{edm2}, we measure activation magnitude using the spatial RMS of individual feature maps. First, for an activation tensor
\(x\in\mathbb{R}^{\mathrm{N}\times\mathrm{C}\times\mathrm{H}\times\mathrm{W}}\),
we compute
\begin{equation}
    r_{n,c}(x)
    =
    \sqrt{
        \frac{1}{\mathrm{H}\mathrm{W}}
        \sum_{h=1}^{\mathrm{H}}
        \sum_{w=1}^{\mathrm{W}}
        x_{nchw}^{2}
    }.
\end{equation}
Then, we aggregate across channels using either the mean
\begin{equation}
    \frac{1}{\mathrm{N}}
    \sum_{n=1}^{\mathrm{N}}
    \frac{1}{\mathrm{C}}
    \sum_{c=1}^{\mathrm{C}}
    r_{n,c}(x),
\end{equation}
or the maximum
\begin{equation}
    \frac{1}{\mathrm{N}}
    \sum_{n=1}^{\mathrm{N}}
    \max_c r_{n,c}(x).
\end{equation}
At each nonterminal resolution stage, we measure the signal after the residual blocks and immediately before the following resampling transition. The discriminator is measured on real images, the generator on generated ones. When the transition applies an accumulated-variance gain, we apply the same gain to the measured signal. At the final resolution, we measure the corresponding signal before the output head.

\begin{figure}[htbp]
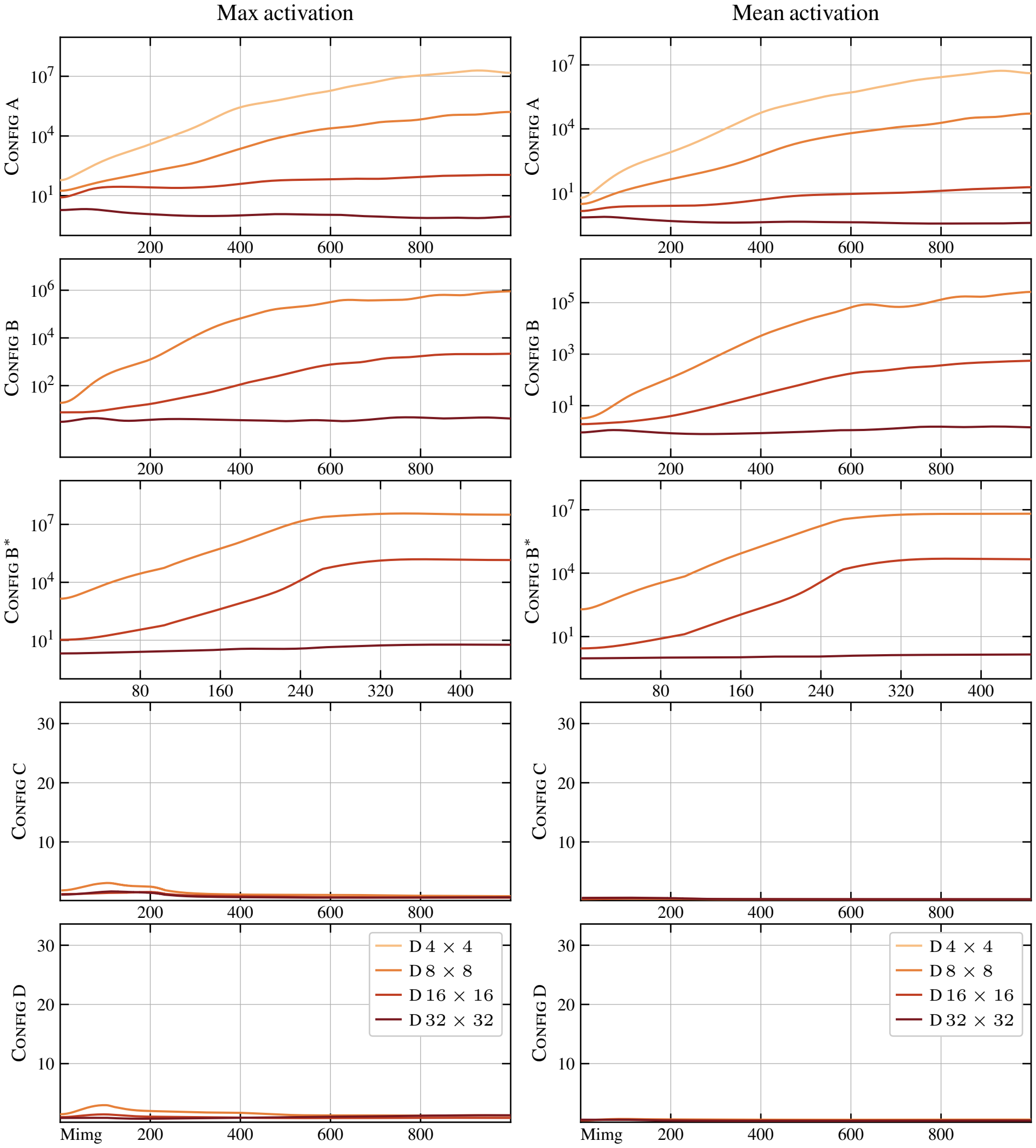

    \centering
    \input{\dirFigures/magnitude-d/mag_d_all_max_wide.pgf}
    \input{\dirFigures/magnitude-d/mag_d_all_avg_wide.pgf}
    \caption{Discriminator activation magnitudes throughout training, reported using the maximum (left) and mean (right) channel RMS defined in \cref{app:magnitude_stats}.}
    \label{fig:magnitude_plot_max_mean}
\end{figure}

\paragraph{Discriminator magnitude dynamics.}
\Cref{fig:magnitude_plot_max_mean} shows both statistics throughout training for the discriminator stages of \configs{a}{d}. The maximum and mean channel RMS exhibit the same qualitative behavior. In \configs{a}{b}, activation magnitudes grow continuously through training, with the strongest growth concentrated in the later discriminator stages. This behavior becomes substantially more severe in the deeper \config*{B}, where peak magnitudes reach approximately $10^8$. In contrast, after introducing the magnitude-preserving architecture in \config{C}, discriminator magnitudes remain bounded throughout training, and the same remains true after depth scaling in \config{D}. The mean channel RMS is typically 2--8$\times$ smaller (median about $3\times$) than the maximum channel RMS, but follows the same overall trajectory, indicating that the observed growth is not confined to a single exceptional channel.

\begin{figure}[htbp]
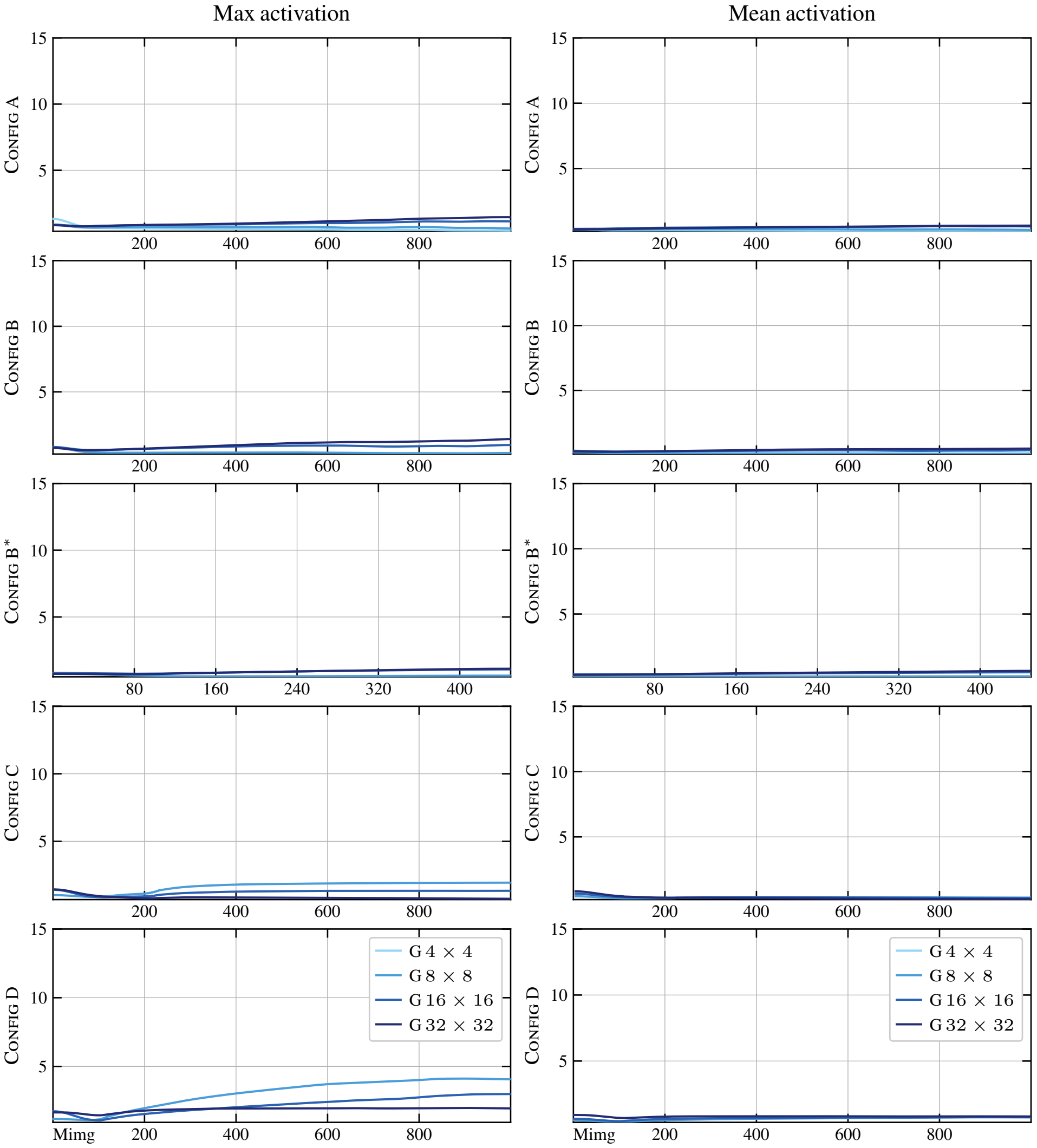

    \centering
    \input{\dirFigures/magnitude-g/mag_g_all_max.pgf}
    \input{\dirFigures/magnitude-g/mag_g_all_avg.pgf}
    \caption{Generator activation magnitudes throughout the ImageNet ablation roadmap, measured using maximum (left) and mean (right) channel RMS.}
    \label{fig:app_g_magnitude}
\end{figure}

\paragraph{Generator magnitude dynamics.}
\Cref{fig:app_g_magnitude} shows the corresponding generator measurements across the full ImageNet ablation roadmap. Mean channel RMS remains below about $1.3$ and maximum channel RMS below about $4.5$ throughout training in every configuration, including the pathological \config*{B}. Thus, the generator has no magnitude pathology, yet magnitude-preserving parameterization still helps $G$ in \config{C} (\cref{tab:mp_gd}), so it does more than correct runaway activation scale.

\subsection{A Constructive Scale Degeneracy of the Empirical Discriminator}
\label{app:scale_degeneracy}

We now give an exactly analyzable example of the scale degree of freedom discussed in \cref{sec:background}. Consider finite, disjoint sets of real and generated samples
$\mathcal{X}_{\mathcal D}$ and $\mathcal{X}_{\theta}$. Define the scalar kernel score
\begin{equation}
    \phi(x)
    =
    \max_{x_{\mathcal D}\in\mathcal{X}_{\mathcal D}}
    2\exp\!\left(-\|x-x_{\mathcal D}\|_d^2\right)-1,
    \label{eq:kernel_score}
\end{equation}
where $\|\cdot\|_d$ denotes a distance and the kernel bandwidth is chosen
such that $\phi(x_\theta)<0$ for all $x_\theta\in\mathcal{X}_\theta$.
Since $\phi(x_{\mathcal D})=1$ for every
$x_{\mathcal D}\in\mathcal{X}_{\mathcal D}$ and both sets are finite,
there exists a margin $m>0$ such that
\begin{equation}
    \phi(x_{\mathcal D})\ge m,
    \qquad
    \phi(x_\theta)\le -m.
    \label{eq:kernel_margin}
\end{equation}
Thus, $\phi$ defines a fixed scalar representation that separates the
two empirical sets.

Returning to the discriminator decomposition
$D(x)=g(z(x))$ from \cref{sec:background}, a sufficiently expressive
discriminator can realize such a separator as one component of its
representation $z(x)$ and map it to the scalar discriminator score
through the downstream function $g$. Once this separating representation
has been learned, the discriminator can change $g$ while leaving the
separator itself unchanged. To make this degree of freedom explicit,
consider
\begin{equation}
    D_\alpha(x)
    =
    g_\alpha\!\left(\phi(x)\right),
    \qquad
    g_\alpha(s)
    =
    e^{\alpha m}\tanh(\alpha s),
    \qquad
    \alpha>0.
    \label{eq:scale_degenerate_D}
\end{equation}
Across this family, $\phi(x)$ is fixed: its ordering, level sets, and
separating boundary do not change. Only the downstream mapping
$g_\alpha$ changes. The use of $\tanh$ is only for analytical convenience;
the same saturating behavior can be represented by a piecewise-linear
ReLU network.

Increasing $\alpha$ has four effects at once:
\begin{enumerate}
    \item the empirical real--fake logit difference diverges to infinity;
    \item consequently, the discriminator adversarial loss approaches zero;
    \item the internal activation magnitude diverges;
    \item the empirical $R_1$ and $R_2$ penalties approach zero.
\end{enumerate}
In particular, this construction shows that empirical $R_1$ and $R_2$ do not in
general prevent discriminator magnitude growth: both penalties can
vanish along the same direction in which the internal activation
magnitude diverges. We establish these four properties below.

\paragraph{Diverging logit separation and vanishing adversarial loss.}
For any
$x_{\mathcal D}\in\mathcal{X}_{\mathcal D}$ and
$x_\theta\in\mathcal{X}_\theta$, define the real--fake logit difference
\begin{equation}
    M_\alpha(x_{\mathcal D},x_\theta)
    =
    D_\alpha(x_{\mathcal D})
    -
    D_\alpha(x_\theta).
\end{equation}
Using \cref{eq:kernel_margin} and the monotonicity of $\tanh$,
\begin{align}
    M_\alpha(x_{\mathcal D},x_\theta)
    &\ge
    2e^{\alpha m}\tanh(\alpha m)
    \\
    &\longrightarrow \infty.
    \label{eq:kernel_margin_diverge}
\end{align}
Thus, the empirical discriminator separates the same real and
generated samples by an arbitrarily large score margin even though
$\phi(x)$ itself is unchanged.

Writing the corresponding discriminator adversarial loss in its
minimization form,
\begin{equation}
    \mathcal{L}_{\mathrm{adv}}(\alpha)
    =
    \frac{1}
    {|\mathcal{X}_{\mathcal D}||\mathcal{X}_{\theta}|}
    \sum_{x_{\mathcal D}\in\mathcal{X}_{\mathcal D}}
    \sum_{x_\theta\in\mathcal{X}_{\theta}}
    \operatorname{softplus}
    \!\left(
        -M_\alpha(x_{\mathcal D},x_\theta)
    \right),
\end{equation}
we immediately obtain
\begin{equation}
    \mathcal{L}_{\mathrm{adv}}(\alpha)
    \longrightarrow 0.
\end{equation}
Equivalently, under the maximization convention of the RpGAN objective in
\cref{eq:rpgan}, the discriminator objective approaches its supremum. The
improvement is entirely due to the changing downstream map $g_\alpha$:
the separating representation $\phi$ has not changed.

\paragraph{Diverging internal magnitude.}
The input to the saturating nonlinearity in
\cref{eq:scale_degenerate_D} is
\begin{equation}
    \ell_\alpha(x)=\alpha\phi(x).
\end{equation}
For every empirical real or generated sample,
\cref{eq:kernel_margin} gives
\begin{equation}
    |\ell_\alpha(x)|
    =
    \alpha|\phi(x)|
    \ge
    \alpha m
    \longrightarrow\infty.
\end{equation}
Therefore, the discriminator can develop unbounded internal activation
magnitude while its underlying one-dimensional representation remains
fixed.

\paragraph{Vanishing $R_1$ and $R_2$.}
Because the empirical sets are finite and $\phi$ is differentiable at
their samples, define
\begin{equation}
    B
    =
    \max_{x\in
    \mathcal{X}_{\mathcal D}\cup\mathcal{X}_{\theta}}
    \|\nabla_x\phi(x)\|_2
    <\infty.
\end{equation}
Differentiating \cref{eq:scale_degenerate_D} yields
\begin{equation}
    \nabla_xD_\alpha(x)
    =
    e^{\alpha m}\alpha
    \operatorname{sech}^2\!\left(\alpha\phi(x)\right)
    \nabla_x\phi(x).
\end{equation}
Since $|\phi(x)|\ge m$ on all empirical samples and
$\operatorname{sech}^2(t)\le4e^{-2|t|}$,
\begin{align}
    \|\nabla_xD_\alpha(x)\|_2
    &\le
    4B\alpha
    e^{\alpha m}
    e^{-2\alpha m}
    \\
    &=
    4B\alpha e^{-\alpha m}
    \longrightarrow 0.
    \label{eq:kernel_gradient_vanish}
\end{align}
Consequently, the empirical gradient penalties satisfy
\begin{equation}
    R_1(\alpha)\longrightarrow0,
    \qquad
    R_2(\alpha)\longrightarrow0.
\end{equation}

Taken together, these results exhibit an unbounded scale direction of the regularized empirical discriminator problem. By modifying only $g_\alpha$, the discriminator can simultaneously increase empirical real--fake separation, reduce its adversarial loss, and reduce both gradient penalties, while the internal activation magnitude diverges and the separating representation $z(x)=\phi(x)$ remains fixed. Therefore, empirical $R_1/R_2$ regularization alone does not guarantee bounded discriminator activation magnitude.

\subsection{Amplification of Persistent Discriminative Directions}
\label{app:persistent_amplify}

The decomposition $D(x)=g(z(x))$ in \cref{sec:background} separates what the discriminator represents about an input from how strongly those represented differences affect its score. The construction in \cref{app:scale_degeneracy} gives an exact limiting case in which a fixed discriminative representation is increasingly amplified through $g$. We now test whether amplification of persistent discriminative responses is visible in the ImageNet discriminators from our ablation roadmap, focusing on \config{A} and \config{C}. In a real network, $z(x)$ is high-dimensional and its coordinates can change throughout training; therefore, we seek discriminative response directions that persist functionally across checkpoints. These persistent directions provide an empirical proxy for class-dependent real--fake structure in $z(x)$ over training.

For each ImageNet class and discriminator stage, we compute the difference between the mean feature representation of real and generated images, and remove the mean difference across classes to isolate class-dependent real--fake variation. At a reference checkpoint, we identify the eight directions that explain the largest part of this variation. Since hidden feature coordinates may rotate, rescale, or mix throughout training, we match corresponding directions at later checkpoints through their response patterns across the 1000 ImageNet classes using Procrustes analysis. Subspace discovery and measurement use disjoint image sets.

\paragraph{\bfconfig{A}.}
\Cref{tab:persistent_a} reports the amplitude of the persistent component at each discriminator stage, normalized to the reference checkpoint at approximately 200\,M training images. The amplification is strongly depth-dependent. The $32\times32$ component remains near its reference magnitude, while the $16\times16$ component grows by roughly $8\times$. In the later stages, the growth becomes much more severe: by the end of training, the persistent component grows by a factor of about $1.6\times10^3$ at $8\times8$ and $5.1\times10^3$ at $4\times4$, precisely where the overall activation-magnitude pathology is strongest.

\providecommand{\ampgain}[1]{\num[round-mode=places,round-precision=2]{#1}$\times$}

\begin{table}[t]
    \caption{\textbf{Magnitude preservation stops persistent directions from amplifying.} In \config{A} their amplitude grows with depth, by thousands of times at $4\times4$; in the magnitude-preserving \config{C} it stays at or below its starting level. Amplitude gains across discriminator stages, normalized to the reference checkpoint at approximately 200\,M training images on ImageNet $256\times256$. Rows use the nearest available checkpoints to the indicated training progress. \config{C} has no $4\times4$ residual blocks.}
    \label{tab:persistent}
    \small
    \setlength{\tabcolsep}{4pt}
    \begin{subtable}[t]{0.52\linewidth}
    \centering
    \begin{tabular}{r rrrr}
        \toprule
        Images
        & $32\times32$
        & $16\times16$
        & $8\times8$
        & $4\times4$ \\
        \midrule
        200\,M  & \ampgain{1.0000} & \ampgain{1.0000} & \ampgain{1.0000}    & \ampgain{1.0000} \\
        400\,M  & \ampgain{0.9339} & \ampgain{2.0949} & \ampgain{12.7008}   & \ampgain{69.4395} \\
        600\,M  & \ampgain{0.9194} & \ampgain{4.0441} & \ampgain{241.6668}  & \ampgain{2473.0260} \\
        800\,M  & \ampgain{0.8129} & \ampgain{5.1297} & \ampgain{549.3977}  & \ampgain{7547.8118} \\
        1000\,M & \ampgain{0.8336} & \ampgain{8.0647} & \ampgain{1581.9737} & \ampgain{5144.9064} \\
        \bottomrule
    \end{tabular}
    \caption{\config{A}}
    \label{tab:persistent_a}
    \end{subtable}\hfill
    \begin{subtable}[t]{0.45\linewidth}
    \centering
    \begin{tabular}{r rrrr}
        \toprule
        Images
        & $32\times32$
        & $16\times16$
        & $8\times8$
        & $4\times4$ \\
        \midrule
        200\,M  & \ampgain{1.0000} & \ampgain{1.0000} & \ampgain{1.0000} & -- \\
        400\,M  & \ampgain{0.6730} & \ampgain{0.6741} & \ampgain{0.6698} & -- \\
        600\,M  & \ampgain{0.7963} & \ampgain{0.7113} & \ampgain{0.6911} & -- \\
        800\,M  & \ampgain{0.8669} & \ampgain{0.7217} & \ampgain{0.6805} & -- \\
        1000\,M & \ampgain{0.8652} & \ampgain{0.7258} & \ampgain{0.7040} & -- \\
        \bottomrule
    \end{tabular}
    \caption{\config{C}}
    \label{tab:persistent_c}
    \end{subtable}
\end{table}

Focusing on the $4\times4$ stage, we compare these eight persistent directions against random directions and a control in which class identities are randomly permuted before comparing response patterns. They carry a disproportionately large share of the total squared class-dependent real--fake variation: a median of $17.6\%$, compared with approximately $0.8\%$ for either control, or roughly $22\times$ as much as unrelated subspaces of the same dimension.

\paragraph{\bfconfig{C}.}
We repeat the same analysis for the magnitude-preserving \config{C}. While persistent discriminative directions remain identifiable, as shown in \cref{tab:persistent_c}, the amplification observed in \config{A} disappears. Across all three discriminator stages, their amplitudes remain close to or below the reference magnitude throughout training.

These persistent directions also capture only modestly more variation than the control subspaces. At $32\times32$, they capture a median of $1.46\%$ of the squared class-dependent real--fake variation, against $0.91\%$ for random directions and $0.75\%$ after permuting class identities; at $16\times16$, $1.26\%$ against $0.78\%$ (random) and $0.88\%$ (permuted); at $8\times8$, $1.35\%$ against $0.75\%$ and $0.79\%$.

Together, these results show that magnitude pathology coincides with strong amplification of persistent discriminative directions in \config{A}, while both are absent in \config{C}.

\section{Weight Constraints}
\label{app:mp_constraints}

\Cref{sec:mag_preserv_components} adopts row-wise $\ell_2$ weight normalization as the magnitude-preserving parameterization for linear layers. This choice corresponds to preserving activation variance under the approximately i.i.d.\ input assumption used throughout our magnitude-propagation analysis. Here we contrast this statistical criterion with stronger constraints that make progressively fewer assumptions about the input, and then examine how correlated activations can still produce amplification under row-wise $\ell_2$ normalization.

\subsection{Alternative Weight Constraints}
\label{app:weight_constraints}

\paragraph{$\ell_1$ normalization.}
A stronger row-wise constraint can be obtained by retaining only the assumption that each input coordinate has variance $\sigma_x^2$, while allowing arbitrary correlations between coordinates. Since
$|\operatorname{Cov}(x_j,x_k)|\leq \sigma_x^2$,
\begin{align}
    \operatorname{Var}[\mathbf{w}^\top \mathbf{x}]
    &= \sum_{j,k} w_j w_k \operatorname{Cov}(x_j,x_k) \\
    &\leq \sigma_x^2 \sum_{j,k} |w_j||w_k|
    = \sigma_x^2 \|\mathbf{w}\|_1^2.
\end{align}
Thus, $\|\mathbf{w}\|_1=1$ prevents variance amplification even under worst-case channel correlation. Under approximately independent inputs, however, this constraint is generally variance contractive because $\|\mathbf{w}\|_2\leq\|\mathbf{w}\|_1=1$. Related $\ell_1$ constraints appear, often together with non-negativity, in stochastic matrices and softmax-like mappings~\cite{sinkhorn1967knopp}, and have recently been adopted in hyper-connections~\cite{hyperconnections,mhc}. More generally, row-wise $\ell_p$ normalization with $1<p<2$~may offer an intermediate way to limit spectral sharpening without the stronger contraction of $\ell_1$ normalization; we leave this direction to future work.

\paragraph{Singular-value constraints.}
A different approach is to constrain the worst-case amplification of the full linear transformation rather than each output coordinate separately. Spectral normalization~\cite{spectralnorm} constrains the largest singular value of $\mathbf{W}$, typically to $\sigma_{\max}(\mathbf{W})=1$, which guarantees $\|\mathbf{W}\mathbf{x}\|_2 \leq \|\mathbf{x}\|_2$ for every input $\mathbf{x}$. Its implication for per-coordinate activation magnitude depends on the input and output dimensionalities; for a square weight matrix, spectral normalization is generally variance contractive on average across coordinates. Another related technique is orthonormalization~\cite{boumal2023intro}, which makes the weight matrix (semi-)orthogonal, so all singular values are 1. This is a stronger constraint than spectral normalization, since it fixes all singular values rather than only the largest.

\subsection{Spectral Sharpening Under Row-Wise $\ell_2$ Normalization}
\label{app:spectral_sharpening}

The variance-preservation argument for row-wise $\ell_2$ normalization assumes approximately independent, or more generally isotropic, inputs. However, a normalized linear layer can itself introduce correlations between activation coordinates, which can then be amplified by subsequent normalized layers. Consider
\begin{equation}
    \mathbf{x}
    =
    \begin{bmatrix}
        x_1 \\
        x_2
    \end{bmatrix}
    \sim \mathcal{N}(\mathbf{0},\mathbf{I}_2),
\end{equation}
and two linear layers
\begin{equation}
    \mathbf{y}=\mathbf{W}_1\mathbf{x},
    \qquad
    z=\mathbf{W}_2\mathbf{y},
\end{equation}
with
\begin{equation}
    \mathbf{W}_1=
    \begin{bmatrix}
        1 & 0 \\
        1 & 0
    \end{bmatrix},
    \qquad
    \mathbf{W}_2=
    \begin{bmatrix}
        1/\sqrt{2} & 1/\sqrt{2}
    \end{bmatrix}.
\end{equation}
Every row of $\mathbf{W}_1$ and $\mathbf{W}_2$ has unit $\ell_2$ norm. Thus, the first layer preserves the variance of each individual output coordinate,
\begin{equation}
    \mathbf{y}
    =
    \begin{bmatrix}
        x_1 \\
        x_1
    \end{bmatrix},
    \qquad
    \operatorname{Var}(y_1)
    =
    \operatorname{Var}(y_2)
    =
    1,
\end{equation}
but makes the two coordinates perfectly correlated. The second layer then adds two aligned copies of the same feature:
\begin{equation}
    z
    =
    \frac{1}{\sqrt{2}}x_1
    +
    \frac{1}{\sqrt{2}}x_1
    =
    \sqrt{2}x_1,
    \qquad
    \operatorname{Var}(z)=2.
\end{equation}
Thus, two individually row-wise $\ell_2$-normalized layers can still amplify activation variance through correlations introduced between them.

\paragraph{Singular-value interpretation.}
The same mechanism generalizes to higher dimensions. Let $\mathbf{W}\in\mathbb{R}^{m\times d}$ be a row-wise $\ell_2$-normalized layer, with rows $\mathbf{w}_i$ satisfying $\|\mathbf{w}_i\|_2=1$. Then
\begin{equation}
    \|\mathbf{W}\|_F^2
    =
    \sum_{i=1}^{m}\|\mathbf{w}_i\|_2^2
    =
    m.
\end{equation}
Let $\mathbf{W}=\mathbf{U}\mathbf{\Sigma}\mathbf{V}^\top$ be its singular value decomposition, with singular values $\sigma_1\geq\sigma_2\geq\cdots\geq0$. Thus, row-wise normalization fixes the total squared singular value mass,
\begin{equation}
    \sum_i \sigma_i^2
    =
    \|\mathbf{W}\|_F^2
    =
    m,
\end{equation}
but does not constrain how this mass is distributed across singular directions. Under spectral sharpening, a larger fraction of this fixed mass becomes concentrated in a small number of dominant singular values.

For an isotropic input $\mathbf{x}\sim\mathcal{N}(\mathbf{0},\mathbf{I}_d)$, the output $\mathbf{y}=\mathbf{W}\mathbf{x}$ has covariance
\begin{equation}
    \operatorname{Cov}(\mathbf{y})
    =
    \mathbf{W}\mathbf{W}^\top
    =
    \mathbf{U}\mathbf{\Sigma}\mathbf{\Sigma}^\top\mathbf{U}^\top,
\end{equation}
whose nonzero eigenvalues are $\sigma_i^2$. Therefore, a subsequent row-wise normalized layer can amplify a dominant correlated direction. In particular, if $\mathbf{u}_1$ is the leading left singular vector and the next layer contains the unit-norm row $\mathbf{a}^\top=\mathbf{u}_1^\top$, then
\begin{equation}
    \operatorname{Var}[\mathbf{a}^\top\mathbf{y}]
    =
    \mathbf{u}_1^\top
    \operatorname{Cov}(\mathbf{y})
    \mathbf{u}_1
    =
    \sigma_1^2.
\end{equation}
Thus, even though every row of $\mathbf{W}$ has unit norm, spectral sharpening can create correlated directions whose variance exceeds one and can be amplified by subsequent row-wise normalized layers.

\paragraph{Practical implications.}
Spectral sharpening concentrates a fixed weight-magnitude budget into fewer dominant singular directions, reducing the effective rank of the transformation and potentially carrying a representational cost. In our ordinary row-wise $\ell_2$-normalized runs, this effect does not become severe enough to produce pathological magnitude growth. It becomes more pronounced in diagnostic settings where amplification is strongly favored; the explicit discriminator-gain ablation in \cref{app:d_gain} provides one such example, where spectral sharpening allows amplification to re-emerge inside the discriminator trunk.

\section{Roadmap in Detail}
\label{app:roadmap}

This appendix provides additional implementation details for the architectural changes summarized in \cref{sec:roadmap}. First, we describe the preliminary improvements that define \config{B}, followed by the magnitude-preserving architecture and cumulative component ablations that define \config{C}. Then, we give a detailed specification of the shuffle-based resampling operator introduced in \config{B}.

\subsection{Preliminary Improvements}
\label{app:config_b}

In the main paper, we incorporate a collection of preliminary architectural and optimization changes on top of the baseline.

\paragraph{Architecture and optimization.}
First, we increase the group size of the $3\times3$ convolution inside each residual block from 16 to 32; R3GAN's residual blocks follow ConvNeXt~\cite{convnext} but use grouped rather than depthwise convolutions. This yields a modest FID improvement with negligible impact on parameter count, while improving GPU efficiency. We further make two changes to the baseline architecture and training procedure. Following EDM, which also removes its lowest-resolution layers~\cite{edm}, we remove the $4\times4$ residual blocks (the $4\times4$ bases remain); in our setting, we find they contribute disproportionately to overfitting. In addition, we replace the standard exponential moving average (EMA)~\cite{sg1,sg2,sg3} of generator weights with EDM2's power EMA~\cite{edm2}, which also enables post-hoc tuning~\cite{edm2} of the EMA decay after training.

\paragraph{Bias parameterization.}
We also revisit bias parameterization, which is often treated as an implementation detail. EDM2~\cite{edm2} removes explicit biases and instead appends a constant channel of ones at the network input; in our setting, this modification significantly degrades both stability and sample quality. R3GAN~\cite{r3gan} uses biases only within residual blocks, after the first $1\times1$ convolution and the middle $3\times3$ convolution. We find that removing the post-$3\times3$ bias is safe while retaining the remaining bias term. Moreover, the remaining bias can be absorbed into the preceding $1\times1$ convolution by treating it as an additional constant input channel within each residual block.

\paragraph{Resolution transitions.}
We identify the resolution transition layers as an avoidable source of information loss. In R3GAN~\cite{r3gan}, an upsampling transition from $\mathrm{H}\times \mathrm{W}\times 2\mathrm{C}$ to $2\mathrm{H}\times 2\mathrm{W}\times \mathrm{C}$ is implemented as a channel-reducing $1\times1$ convolution followed by bilinear interpolation~\cite{sg1}: the projection irreversibly compresses the representation before spatial expansion, while interpolation only redistributes the remaining signal. To better preserve information through these transitions, we replace the learned projection-and-interpolation operation with non-parametric phase rearrangement in both $G$ and $D$: pixel shuffle~\cite{pixshuffle} with channel duplication for upsampling, and inverse shuffle with channel averaging for downsampling, as in~\cite{dcae}. We additionally apply a lightweight binomial low-pass filter~\cite{sg1} after upsampling and before downsampling to suppress grid-phase artifacts introduced by the rearrangement. We describe the unified resampling construction and its Nyquist properties in \cref{app:resampling}.

\paragraph{Noise injection.}
Unlike on the smaller and more homogeneous datasets considered in the original R3GAN study, we find that noise injection~\cite{sg1} is beneficial on ImageNet $256\times256$. We reintroduce noise injection by concatenating a standard Gaussian noise channel to the input of each generator residual block. One interpretation uses the generator's neural tangent kernel (NTK)~\cite{ntk}: updates induced by the discriminator are filtered through it~\cite{particle}, and a low effective-rank NTK couples many samples to move in a few shared directions, which on a diverse benchmark such as ImageNet $256\times256$ limits transport and drops modes. Injected noise adds sample-specific degrees of freedom that diversify tangent features, reducing off-diagonal coupling and raising effective rank~\cite{noiseinject}, so samples move more independently and cover more of the data support.

\subsection{Magnitude-Preserving Architecture}
\label{app:config_c}

Starting from \config{B}, we apply the magnitude-preserving parameterization developed in \cref{sec:mag_preserv_components} to both $G$ and $D$. The main paper ablates its application to the two networks (\cref{tab:mp_gd}) and the cumulative effect of its components (\cref{tab:config_c_ablation_main}); here, we describe the full \config{C} architecture, one paragraph per row of \cref{tab:config_c_ablation_main}.

\paragraph{Weight normalization.}
We apply row-wise $\ell_2$ weight normalization (\cref{eq:mpl})~\cite{wn,edm2} to all learnable linear operators, including fully connected layers, convolutions, embeddings, and the learned $4\times4$ bases. We additionally use a learnable gain on the final layer of $G$, as in EDM2~\cite{edm2}, since the target distribution in latent space does not necessarily have unit variance. We do not use a corresponding output gain in $D$; \cref{app:d_gain} examines this parameterization separately. Introducing row-wise $\ell_2$ weight normalization reduces FID from \CfgBFidImg~to 9.82.

\paragraph{Magnitude-preserving LReLU and weight centering.}
Although weight centering (\cref{eq:weight_center})~\cite{nfnetv1} is only required for the linear layer preceding LReLU in the mean-field~\cite{meanfield} analysis, we find it empirically beneficial to also center the linear layer following LReLU, and therefore apply weight centering to all linear layers adjacent to LReLU. For the nonlinearity itself, we rescale LReLU by the inverse of its expected standard-deviation factor~\cite{lrelu} given by \cref{eq:lrelu_var}, making the activation approximately magnitude preserving under the same Gaussian assumption. These changes further reduce FID from 9.82 to 9.71.

\paragraph{Magnitude-preserving residuals.}
Residual connections~\cite{resnet} are handled via the parameterization~\cite{nfnetv1} in \cref{eq:nfnet_res}. We implement $\alpha_i$ as a channel-wise vector initialized to zero, so that each block starts in an exact identity regime consistent with pre-activation ResNet~\cite{resnet2} behavior. While \cref{eq:nfnet_res} permits the limit $\alpha_i\to\infty$, which effectively makes the network non-residual, we do not observe benefits from allowing the residual branch to dominate the skip connection. Therefore, we constrain $\left|\alpha_i\right|\in[0,1)$ through the reparameterization $\alpha_i=\tanh(\alpha_i')$, where $\alpha_i'$ is unconstrained. Although $\beta_i$ stabilizes the variance seen by the residual branch~\cite{nfnetv1}, the variance on the main path still accumulates across blocks as a consequence of preserving the identity mapping. Following prior work~\cite{nfnetv1,nfnet}, we reset the running scale at the end of each resolution stage by applying the final accumulated $\beta$ in the transition layer between stages. Magnitude-preserving residuals further improve FID from 9.71 to 9.29.

\paragraph{Network heads.}
As observed in \configs{A}{$\text{B}^*$}, discriminator magnitude growth is most pronounced in the late blocks immediately preceding the classifier. Therefore, we replace the original linear classifier head~\cite{r3gan} with a small feed-forward network that mirrors a residual-block-style computation: a $1\times1$ convolution, LReLU, a global grouped convolution, LReLU, and a final fully connected projection. We also replace the generator head with a symmetric feed-forward design. With these heads, FID improves from 9.29 to 8.07.

\paragraph{Forced weight normalization and optimization.}
Finally, $\ell_2$ weight normalization induces growth in the unnormalized weights~\cite{wn,edm2}, which can distort the effective learning rate unless explicitly controlled. We adopt forced weight normalization~\cite{edm2} as in EDM2, but modify its implementation to suit GAN training: instead of normalizing raw weights on-the-fly during the forward pass, we materialize the normalization as a post-processing operation after each optimizer update. This avoids modifying the model parameters between the multiple discriminator evaluations performed within a training step. We also adopt the inverse-square-root learning rate schedule~\cite{kingma2014adam,edm2} from EDM2, as constant learning rates no longer facilitate convergent training under forced normalization; \cref{app:training} defines the schedule. Together, forced weight normalization and the new learning-rate schedule reduce FID from 8.07 to \CfgCFidImg.

\subsection{Resampling Architecture}
\label{app:resampling}

The resolution transitions in \config{B} change spatial resolution by a factor of two while the channel ratio between the low- and high-resolution representations can be $1$, $2$, or $4$. We implement all three cases with the same phase-based construction. Let
\begin{equation}
    q = \frac{\mathrm{C}_{\mathrm{low}}}{\mathrm{C}_{\mathrm{high}}}
    \in \{1,2,4\},
\end{equation}
where $\mathrm{C}_{\mathrm{low}}$ is the channel count at the low spatial resolution and $\mathrm{C}_{\mathrm{high}}$ at the high one. A $2\times2$ high-resolution cell contains four spatial phases. For upsampling, each high-resolution output channel has $q$ independent values available in the channel dimension; we duplicate these values to obtain four phases, apply pixel shuffle~\cite{pixshuffle}, and then low-pass filter the resulting spatial lattice. Downsampling applies the matched operations in reverse: low-pass filtering, pixel unshuffle, and averaging the redundant phases. Denoting the spatial filtering operation by $\mathcal{F}$,
\begin{equation}
\begin{aligned}
    \operatorname{Up}_q(x)
    &=
    \mathcal{F}\!\left[
        \operatorname{shuffle}\!\left(
            \operatorname{dup}_{4/q}(x)
        \right)
    \right], \\
    \operatorname{Down}_q(x)
    &=
    \operatorname{avg}_{4/q}\!\left[
        \operatorname{unshuffle}\!\left(
            \mathcal{F}[x]
        \right)
    \right].
\end{aligned}
\label{eq:unified_resample}
\end{equation}
Here $\operatorname{dup}_{4/q}$ expands each group of $q$ independent phase values to four, while $\operatorname{avg}_{4/q}$ performs the corresponding reduction. Therefore, the three channel ratios differ only in how many of the four spatial phases are already represented independently:
\begin{center}
\begin{tabular}{cll}
\toprule
$q$ & Upsampling & Downsampling \\
\midrule
1 & duplicate $1\!\rightarrow\!4$ & average $4\!\rightarrow\!1$ \\
2 & duplicate $2\!\rightarrow\!4$ & average $4\!\rightarrow\!2$ \\
4 & no duplication                 & no averaging \\
\bottomrule
\end{tabular}
\end{center}
Thus, $q=1$ recovers conventional $2\times$ interpolation, $q=4$ reduces to ordinary pixel shuffle/unshuffle with low-pass filtering, and $q=2$ provides an intermediate case with two independently specified phases.

\paragraph{Two-phase case.}
The $q=2$ case is the only one for which the phase arrangement is not unique. Let
\begin{equation}
    \mathbf{P}_c =
    \begin{bmatrix}
        p_{00,c} & p_{01,c} \\
        p_{10,c} & p_{11,c}
    \end{bmatrix}
\end{equation}
denote the four spatial phases of high-resolution channel $c$, where $p_{ij,c}$ is the value at phase $(i,j)$. For upsampling, the two corresponding low-resolution channels $x_{2c}$ and $x_{2c+1}$ are duplicated along one spatial axis. We alternate this direction across output channels:
\begin{equation}
\mathbf{P}_c =
\begin{cases}
\begin{bmatrix}
x_{2c} & x_{2c+1} \\
x_{2c} & x_{2c+1}
\end{bmatrix},
& c \equiv 0 \pmod 2, \\[12pt]
\begin{bmatrix}
x_{2c} & x_{2c} \\
x_{2c+1} & x_{2c+1}
\end{bmatrix},
& c \equiv 1 \pmod 2.
\end{cases}
\label{eq:two_phase_resample}
\end{equation}
Alternating the orientation prevents all channels from sharing the same horizontal or vertical duplication pattern. For downsampling, pixel unshuffle recovers $\mathbf{P}_c$, after which the corresponding phase pairs are averaged:
\begin{equation}
\begin{aligned}
c\equiv0\pmod2:\qquad
&x_{2c}   = \frac{p_{00,c}+p_{10,c}}{2},
&
x_{2c+1} = \frac{p_{01,c}+p_{11,c}}{2},\\
c\equiv1\pmod2:\qquad
&x_{2c}   = \frac{p_{00,c}+p_{01,c}}{2},
&
x_{2c+1} = \frac{p_{10,c}+p_{11,c}}{2}.
\end{aligned}
\label{eq:two_phase_downsample}
\end{equation}
The $q=1$ and $q=4$ cases follow directly from \cref{eq:unified_resample}: the former duplicates one value into all four phases, while the latter already provides all four phases and requires no duplication.

\paragraph{Interpolation as the one-phase case.}
Although the $q=1$ construction is expressed using phase duplication and pixel shuffle, it is equivalent to conventional center-aligned $2\times$ interpolation. In one dimension, duplicating each sample onto the two high-resolution phases can be written as zero insertion followed by a two-tap filter:
\begin{equation}
    \operatorname{dup}_2(x)
    =
    (\uparrow_2 x) * [1,1].
\end{equation}
Thus, applying a post-duplication filter $h$ gives
\begin{equation}
    \operatorname{dup}_2(x) * h
    =
    (\uparrow_2 x) * g,
    \qquad
    g = [1,1]*h.
\label{eq:interp_factorization}
\end{equation}
For a conventional center-aligned interpolation kernel $g$, the even and odd output phases both preserve constants,
\begin{equation}
    \sum_k g[2k]
    =
    \sum_k g[2k+1]
    =
    1,
\end{equation}
and hence its response at Nyquist satisfies
\begin{equation}
    G(\pi)
    =
    \sum_k g[2k]
    -
    \sum_k g[2k+1]
    =
    0.
\end{equation}
For finite-support filters, this Nyquist zero provides the $[1,1]$ factor in \cref{eq:interp_factorization}. Therefore, the one-phase construction can realize the usual family of center-aligned $2\times$ interpolation filters through the choice of $h$, rather than being tied to a particular interpolation rule. The same argument applies separably in two dimensions.

In our models, we use the centered binomial filter
\begin{equation}
    h = \frac{1}{4}[1,2,1].
\label{eq:resample_filter}
\end{equation}
For $q=1$, the corresponding effective interpolation kernel is
\begin{equation}
    g
    =
    [1,1]*h
    =
    \frac{1}{4}[1,3,3,1],
\end{equation}
which recovers center-aligned bilinear interpolation. The same filter is used for the $q=2$ and $q=4$ cases.

\paragraph{Nyquist-null filtering.}
For $q=2$ and $q=4$, neighboring pixels after shuffle may originate from independently specified channel phases, so disagreement between phases can produce alternating grid artifacts. The binomial filter in \cref{eq:resample_filter} removes the corresponding Nyquist modes exactly. Its centered one-dimensional frequency response is
\begin{equation}
    H(\omega)
    =
    \frac{1}{4}
    \left(
        e^{-i\omega}+2+e^{i\omega}
    \right)
    =
    \cos^2(\omega/2),
\end{equation}
and therefore
\begin{equation}
    H(\pi)=0.
\end{equation}
For the separable two-dimensional filter,
\begin{equation}
    H_{\mathrm{2D}}(\omega_x,\omega_y)
    =
    H(\omega_x)H(\omega_y),
\end{equation}
so
\begin{equation}
    H_{\mathrm{2D}}(\pi,0)
    =
    H_{\mathrm{2D}}(0,\pi)
    =
    H_{\mathrm{2D}}(\pi,\pi)
    =
    0.
\end{equation}
Thus, the filter exactly annihilates horizontal and vertical one-pixel alternating modes, as well as the canonical $2\times2$ checkerboard mode $(-1)^{i+j}$. We apply it after phase placement for upsampling and before phase extraction for downsampling in all three channel-ratio cases.

\section{Diagnostics in Detail}
\label{app:diagnostics}

The diagnostic ablations in \cref{sec:diagnostics} examine several alternative ways of controlling discriminator scale and extending the magnitude-preserving design. Each diagnostic modifies \config{D} and is compared against it, trained as described in \cref{sec:roadmap}.

\subsection{Explicit Discriminator Gain}
\label{app:d_gain}

\paragraph{Naive output gain.}
We examine in more detail the learnable discriminator output gain
\begin{equation}
    D_{\psi,\lambda}(x)=\lambda D_\psi(x).
    \label{eq:d_gain}
\end{equation}
Naively introducing $\lambda$ causes the gain to rapidly collapse while intermediate discriminator magnitudes increase sharply. This behavior is consistent with its interaction with the gradient penalties. Substituting $D_{\psi,\lambda}$ into \cref{eq:r1r2} gives
\begin{equation}
\label{eq:r1r2_Dgain}
\begin{aligned}
R_1(\psi,\lambda)
&=
\frac{\gamma}{2}\lambda^2
\mathbb{E}_{x\sim p_{\mathcal{D}}}
\left[
    \left\|\nabla_x D_\psi(x)\right\|^2
\right],\\
R_2(\theta,\psi,\lambda)
&=
\frac{\gamma}{2}\lambda^2
\mathbb{E}_{x\sim p_\theta}
\left[
    \left\|\nabla_x D_\psi(x)\right\|^2
\right].
\end{aligned}
\end{equation}
Thus, both penalties scale quadratically with $\lambda$, creating a direct incentive for the gain to decrease. As the output gain shrinks, the discriminator compensates through spectral sharpening, and the magnitude pathology re-emerges in the trunk.

\paragraph{Detached output gain.}
To remove the direct incentive to shrink $\lambda$, we stop the penalty gradients with respect to the gain while retaining its value in $R_1$ and $R_2$. With this modification, the behavior reverses: $\lambda$ grows steadily throughout training, while intermediate discriminator activations contract about fivefold, mostly within the first few million images (\cref{fig:discriminator_gains}). Thus, an explicit output gain can absorb the increase in discriminator scale without producing magnitude growth in the trunk when it is decoupled from the penalty gradients. However, this does not improve sample quality over \config{D} (\cref{tab:diagnostics_panels}). A plausible explanation is that the effective regularization on $D_\psi$ still scales as $\gamma\lambda^2$; as $\lambda$ grows, the discriminator trunk is increasingly constrained by the gradient penalties.

\subsection{Alternative Weight Constraints}
\label{app:alternative_constraints}
We evaluate the stronger $\ell_1$ and spectral weight constraints discussed in \cref{app:weight_constraints} as alternatives to row-wise $\ell_2$ normalization in the discriminator. Applying either constraint to all learnable layers in $D$ causes immediate training failure, so in the reported experiments we restrict them to the discriminator residual blocks. Both variants also require a $5\times$ lower learning rate to avoid divergence.

Both alternatives perform substantially worse than \config{D}. With row-wise $\ell_1$ normalization, the generator produces primarily low-frequency, blurred color blobs and FID deteriorates severely. Spectral normalization produces recognizable samples but remains far behind \config{D} in fidelity. Consistent with the variance contraction predicted in \cref{app:weight_constraints}, discriminator activation magnitudes decrease throughout training in both cases, accompanied by $r_t$ approaching zero and very small discriminator input gradients (\cref{tab:diagnostics_panels}). These observations suggest that the discriminator becomes too contractive to provide an effective adversarial signal.

\subsection{Self-Attention}
\label{app:attention}

\paragraph{Attention sharpness.}
For the attention experiment in \cref{sec:diagnostics}, we insert a single attention block at the middle of the $16\times16$ stage in both $G$ and $D$, using 4 heads with head dimension 64. To prevent attention sharpness from being controlled through the magnitudes of the query and key vectors, we normalize query and key tokens with row-wise $\ell_2$ normalization, replacing dot-product attention with cosine attention~\cite{edm2} and constraining the unscaled logits to $[-1,1]$. Since this dynamic range is too restrictive at $16\times16$ resolution, even the maximally favored token can receive at most $2.8\%$ probability mass. Therefore, we introduce a per-head learnable sharpness $a$, initialized to 1, to expand the logit range to $[-a,a]$. In our experiments, $a$ stabilizes at approximately 7.38, close to the standard dot-product attention scale in our parameterization, which corresponds to $a=8$.

\paragraph{Magnitude-preserving aggregation.}
Let $\hat{\mathbf{Q}}$ and $\hat{\mathbf{K}}$ denote the row-normalized query and key matrices. The attention matrix is
\begin{equation}
    \mathbf{A}
    =
    \operatorname{softmax}
    \left(
        a\hat{\mathbf{Q}}\hat{\mathbf{K}}^\top
    \right).
\end{equation}
Row-wise softmax performs an $\ell_1$ normalization, and the magnitude of the output $\mathbf{A}\mathbf{V}$ depends on the concentration of each row of $\mathbf{A}$: sharper attention increases the expected magnitude of $\mathbf{A}\mathbf{V}$ even when the value tokens are approximately i.i.d. This provides an implicit degree of freedom to modulate activation magnitude through attention peakiness. We remove this mechanism with AVNorm~\cite{avnorm}, which normalizes each output token by its RMS norm, making the output magnitude invariant to attention peakiness. We also apply row-wise RMS normalization to $\mathbf{V}$~\cite{edm2} so that attention behavior is not confounded by variation in value magnitudes.

\paragraph{Attention sinks.}
Finally, softmax attention cannot represent ``attend to nothing,'' which can manifest as attention sinks~\cite{attnsink} and massive activations~\cite{attnmassive}. A direct remedy is to add a learnable sink that absorbs probability mass; however, pure output attenuation is nullified by AVNorm. Therefore, we instead append a learned, context-independent bias token to $\mathbf{K}$ and $\mathbf{V}$~\cite{kvbias}, which can be attended to when no context token is informative. Under this design, we do not observe unintended attention sinks or massive activations.

\section{Training and Efficient Implementation}
\label{app:implementation}

This appendix provides the training and implementation details for our final models, complementing the architectural specification in \cref{app:roadmap}. First, we describe the optimization schedules, hyperparameters, and augmentation settings used for training. Then, we discuss the main implementation optimizations used to reduce training cost, including an explicit differentiable VJP for discriminator gradient penalties, mixed-precision training, and specialized CUDA implementations for the dominant network operations. Finally, we benchmark the complete training step ($D$ update with $R_1$, and $G$ update, both with the optimizer) across our implementation stages and six GPU models.

\subsection{Training Hyperparameters and Schedules}
\label{app:training}
\paragraph{Optimization and gradient penalty.}
Following R3GAN~\cite{r3gan}, we optimize $G$ and $D$ with Adam using identical settings, with $\beta_1=0$ and $\epsilon=10^{-8}$. We do not use momentum, as it can be detrimental to adversarial game dynamics~\cite{ganmomentum}. The learning rate and $\beta_2$ are scheduled over training as described below. For gradient penalties, $R_1$ and $R_2$ essentially reduce to the same objective in the linearized regime close to equilibrium~\cite{r1}. Their practical distinction is most relevant early in training, where $R_2$ provides an additional safeguard against the gradient explosion on generated samples observed in R3GAN. All roadmap configurations (\configs{a}{d}) use both penalties. For the final, fully trained models, we find this safeguard unnecessary with our magnitude-preserving design and therefore set $\gamma_{R_2}=0$ to reduce computational cost. Empirically, this change does not degrade training or sample quality when $\gamma_{R_1}$ is increased to maintain the overall gradient penalty strength.

\paragraph{Augmentation.}
We enable dataset $x$-flips in all experiments. For ImageNet, we create a mirrored copy of each RGB image before encoding both versions with the FLUX.2 encoder. We also use non-leaking augmentation~\cite{sg2ada}, considering four categories: pixel blitting, geometric, color, and cutout augmentations. We apply all four categories to CIFAR-10 and FFHQ. Although color augmentations can be generalized to the latent space of the FLUX.2 autoencoder (\cref{sec:negative_results}), we observe no benefit from doing so and therefore omit color augmentation for ImageNet. For each real--fake pair in the RpGAN loss (\cref{eq:rpgan}), we apply the same sampled augmentation transformations to both samples. The per-operation probability multipliers are specified for each model in \cref{tab:hyperparam}, while the overall augmentation probability is scheduled over training as described below.

\begin{table}
\centering
\caption{\label{tab:hyperparam}\textbf{Hyperparameters for each experiment.} ImageNet-S is the same as \config{d} in \cref{sec:roadmap} with tuned training parameters.}
\resizebox{\linewidth}{!}{
\begin{tblr}{
  colspec = {l *{5}{c}},
  cell{1}{1} = {r=2}{},
  cell{1}{2} = {r=2}{},
  cell{1}{3} = {r=2}{},
  cell{1}{4} = {c=3}{c},
}
\toprule
Hyperparameter & CIFAR-10 & FFHQ & ImageNet & & \\
\cmidrule[lr]{4-6}
 & & & S & M & L \\
\midrule
Data dimension & $32\times32\times3$ & $256\times256\times3$ & $256\times256\times3$ & $256\times256\times3$ & $256\times256\times3$ \\
Domain dimension & $32\times32\times3$ & $256\times256\times3$ & $32\times32\times32$ & $32\times32\times32$ & $32\times32\times32$ \\
Domain & Pixel & Pixel & FLUX.2 AE & FLUX.2 AE & FLUX.2 AE \\
Class conditional & $\checkmark$ & -- & $\checkmark$ & $\checkmark$ & $\checkmark$ \\
Number of GPUs & 8 & 8 & 4 & 8 & 8 \\
\midrule
Duration (Mimg) & 200 & 80 & 3000 & 2000 & 2000 \\
Warmup $n_\mathrm{w}$ (Mimg) & 1 & 1 & 10 & 10 & 10 \\
Burn-in $n_\mathrm{b}$ (Mimg) & 20 & 20 & 200 & 200 & 200 \\
Minibatch size & 512 & 256 & 4096 & 4096 & 4096 \\
Learning rate: $\eta_{\max}\rightarrow\eta_\mathrm{ref}$ & $0.01\rightarrow0.002$ & $0.01\rightarrow0.0015$ & $0.01\rightarrow0.0038$ & $0.01\rightarrow0.0024$ & $0.01\rightarrow0.0019$ \\
Learning rate: $m_\eta$ & 8 & 8 & 4 & 7 & 8 \\
Learning rate: $\mathrm{N}_\mathrm{ref}$ & 23{,}000 & 20{,}000 & 250{,}000 & 250{,}000 & 250{,}000 \\
$\gamma_{R_1}$: $\gamma_0\rightarrow\gamma_1$ & $0.00325\rightarrow0.013$ & $12.5\rightarrow50$ & $0.5\rightarrow2$ & $0.8\rightarrow3.2$ & $1.5\rightarrow6$ \\
$\gamma_{R_2}$ & 0 & 0 & 0 & 0 & 0 \\
Adam $\beta_2$: $\beta_{2,0}\rightarrow\beta_{2,1}$ & $0.9\rightarrow0.99$ & $0.9\rightarrow0.99$ & $0.9\rightarrow0.99$ & $0.9\rightarrow0.99$ & $0.9\rightarrow0.99$ \\
EMA $\sigma_\mathrm{rel}$ & \EmaOursCIFAR\% & \EmaOursFFHQ\% & \EmaOursS\% & \EmaOursM\% & \EmaOursL\% \\
\midrule
Channels per resolution & 512-512-512 & 192-384-768-768-768-768 & 512-512-512 & 1024-1024-1024 & 1536-1536-1536 \\
ResBlocks per resolution & 4-4-4 & 2-2-2-2-2-2 & 4-4-4 & 4-4-4 & 4-4-4 \\
ResBlock expansion ratio & 2 & 2 & 2 & 2 & 2 \\
$3\times3$ conv group size & 32 & 32 & 32 & 32 & 32 \\
$G$ noise dimension & 64 & 64 & 64 & 64 & 64 \\
$G$ class emb dimension & 64 & -- & 64 & 64 & 64 \\
$D$ class emb dimension & 512 & -- & 512 & 1024 & 1536 \\
$G$ Mparams & \GParamsOursCIFAR & \GParamsOursFFHQ & \GParamsOursS & \GParamsOursM & \GParamsOursL \\
$D$ Mparams & \DParamsOursCIFAR & \DParamsOursFFHQ & \DParamsOursS & \DParamsOursM & \DParamsOursL \\
\midrule
Dataset $x$-flips & $\checkmark$ & $\checkmark$ & $\checkmark$ & $\checkmark$ & $\checkmark$ \\
Augment probability: $p_0\rightarrow p_1$ & $0\rightarrow0.55$ & $0\rightarrow0.25$ & $0\rightarrow0.3$ & $0\rightarrow0.4$ & $0\rightarrow0.4$ \\
Probability multipliers &
{\begin{tabular}[t]{@{}l@{}}
\texttt{xflip}: 1 \\
\texttt{rotate90}: 1 \\
\texttt{xint}: 1 \\
\texttt{scale}: 1 \\
\texttt{rotate}: 1 \\
\texttt{aniso}: 1 \\
\texttt{xfrac}: 1 \\
\texttt{brightness}: 0.5 \\
\texttt{contrast}: 0.5 \\
\texttt{lumaflip}: 0.5 \\
\texttt{hue}: 0.5 \\
\texttt{saturation}: 0.5 \\
\texttt{cutout}: 1
\end{tabular}} &
{\begin{tabular}[t]{@{}l@{}}
\texttt{xflip}: 1 \\
\texttt{rotate90}: 1 \\
\texttt{xint}: 1 \\
\texttt{scale}: 1 \\
\texttt{rotate}: 1 \\
\texttt{aniso}: 1 \\
\texttt{xfrac}: 1 \\
\texttt{brightness}: 0.5 \\
\texttt{contrast}: 0.5 \\
\texttt{lumaflip}: 0.5 \\
\texttt{hue}: 0.5 \\
\texttt{saturation}: 0.5 \\
\texttt{cutout}: 1
\end{tabular}} &
{\begin{tabular}[t]{@{}l@{}}
\texttt{rotate90}: 1 \\
\texttt{xint}: 1 \\
\texttt{scale}: 1 \\
\texttt{rotate}: 1 \\
\texttt{aniso}: 1 \\
\texttt{xfrac}: 1 \\
\texttt{cutout}: 1
\end{tabular}} &
{\begin{tabular}[t]{@{}l@{}}
\texttt{rotate90}: 1 \\
\texttt{xint}: 1 \\
\texttt{scale}: 1 \\
\texttt{rotate}: 1 \\
\texttt{aniso}: 1 \\
\texttt{xfrac}: 1 \\
\texttt{cutout}: 1
\end{tabular}} &
{\begin{tabular}[t]{@{}l@{}}
\texttt{rotate90}: 1 \\
\texttt{xint}: 1 \\
\texttt{scale}: 1 \\
\texttt{rotate}: 1 \\
\texttt{aniso}: 1 \\
\texttt{xfrac}: 1 \\
\texttt{cutout}: 1
\end{tabular}}
\\
\bottomrule
\end{tblr}
}
\end{table}

\paragraph{Hyperparameter schedules.}
We schedule the learning rate $\eta$, the Adam parameter $\beta_2$, the $R_1$ regularization strength $\gamma_{R_1}$, and the augmentation probability $p$ over training. Our schedules build on the burn-in strategy of R3GAN~\cite{r3gan}, replacing its cosine interpolation during burn-in with the schedules defined below. Following EDM2~\cite{edm2}, we additionally introduce linear learning-rate warmup before burn-in and inverse-square-root learning-rate decay afterward. Let $n$ denote the number of training images processed, and let $n_{\mathrm w}$ denote the warmup endpoint and $n_{\mathrm b}$ the burn-in endpoint. The parameters $\beta_2$, $\gamma_{R_1}$, and $p$ remain at their initial values during warmup and at their final values after burn-in. We express their evolution using the normalized progress
\begin{equation}
\label{eq:training_schedule_progress}
u(n)=\operatorname{clip}\left(
\frac{n-n_{\mathrm w}}{n_{\mathrm b}-n_{\mathrm w}},\,0,\,1
\right),
\end{equation}
with subscripts $0$ and $1$ denoting initial and final values.

We interpolate $p$ linearly to change the augmentation probability at a constant absolute rate during burn-in. For $\gamma_{R_1}$, we use log-linear interpolation to change the regularization strength at a constant relative rate:
\begin{equation}
\label{eq:augmentation_regularization_schedules}
p(n)=(1-u(n))p_0+u(n)p_1,
\qquad
\gamma_{R_1}(n)=\gamma_0
\left(\frac{\gamma_1}{\gamma_0}\right)^{u(n)}.
\end{equation}
For Adam, equal increments in $\beta_2$ correspond to increasingly large changes in its averaging horizon as $\beta_2$ approaches one. Therefore, we interpolate the horizon log-linearly, so that the memory length of the second-moment estimate changes at a constant relative rate:
\begin{equation}
\label{eq:adam_beta2_schedule}
\tau_i=-\frac{1}{\log\beta_{2,i}},
\quad i\in\{0,1\},
\qquad
\tau(n)=\tau_0\left(\frac{\tau_1}{\tau_0}\right)^{u(n)},
\qquad
\beta_2(n)=\exp\left(-\frac{1}{\tau(n)}\right).
\end{equation}

For the learning rate, we specify the peak value $\eta_{\max}$ reached at the end of warmup, the reference value $\eta_{\mathrm{ref}}$ reached at the end of burn-in, and an initial decay multiplier $m_{\eta}$. During burn-in, the learning rate decreases from $\eta_{\max}$ to $\eta_{\mathrm{ref}}$, with its initial rate of decrease set to $m_{\eta}$ times the average over this interval. We construct this transition to match both the value and derivative of the subsequent inverse-square-root decay. The complete schedule is
\begin{equation}
\label{eq:learning_rate_schedule}
\eta(n)=
\begin{cases}
\displaystyle
\eta_{\max}\frac{n}{n_{\mathrm w}},
& 0\leq n<n_{\mathrm w}, \\[6pt]
\displaystyle
\eta_{\mathrm{ref}}
+\Delta\eta\,v\left[s+(1-s)v^a\right],
& n_{\mathrm w}\leq n<n_{\mathrm b}, \\[6pt]
\displaystyle
\frac{\eta_{\mathrm{ref}}}
{\sqrt{1+(n-n_{\mathrm b})/n_{\mathrm d}}},
& n\geq n_{\mathrm b},
\end{cases}
\end{equation}
where
\begin{equation}
\label{eq:learning_rate_schedule_coefficients}
\begin{aligned}
\Delta\eta &= \eta_{\max}-\eta_{\mathrm{ref}},
\qquad v=1-u(n), \\
s &= \frac{\eta_{\mathrm{ref}}(n_{\mathrm b}-n_{\mathrm w})}
{2n_{\mathrm d}\Delta\eta},
\qquad
a=\frac{m_{\eta}-1}{1-s}.
\end{aligned}
\end{equation}
Following EDM2~\cite{edm2}, we define the decay scale as $n_{\mathrm d}=\mathrm{B}\mathrm{N}_{\mathrm{ref}}$, where $\mathrm{B}$ is the minibatch size and $\mathrm{N}_{\mathrm{ref}}$ is the reference number of minibatches. All schedule parameters are specified for each dataset and model scale in \cref{tab:hyperparam}.

\paragraph{Generator EMA.}
We use the power-function exponential moving average (EMA) and post-hoc reconstruction method of EDM2~\cite{edm2}. During training, we maintain EMA profiles with relative standard deviations $\sigma_{\mathrm{rel}}\in\{0.050,0.100,0.150,0.200\}$ for ImageNet and $\sigma_{\mathrm{rel}}\in\{0.010,0.050,0.100\}$ for CIFAR-10 and FFHQ. Then, we sweep $\sigma_{\mathrm{rel}}$ through post-hoc reconstruction from the saved EMA snapshots and report the lowest FID value for separate seeds in \cref{tab:hyperparam}.

\paragraph{Compute resources.}
Training the ImageNet S model takes approximately 5 days on 4 NVIDIA B200 GPUs. The M and L models each use 8 B200 GPUs; M takes approximately 4 days and L takes 7 days. The CIFAR-10 and FFHQ models each use 8 NVIDIA RTX PRO 6000 Blackwell GPUs; CIFAR-10 takes approximately 1 day and FFHQ 2 days.

\subsection{Efficient Gradient Penalty Evaluation}
\label{app:explicit_vjp}

\paragraph{Explicit discriminator VJP.}
The $R_1$ and $R_2$ penalties both require the squared discriminator input-gradient norm,
\begin{equation}
    R(\psi)
    =
    \frac{\gamma}{2}
    \mathbb{E}_{x}
    \left[
        \left\|\nabla_x D_\psi(x)\right\|_2^2
    \right],
    \label{eq:generic_grad_penalty}
\end{equation}
where the distribution of $x$ distinguishes the two penalties. In PyTorch, the usual implementation obtains $\nabla_x D_\psi(x)$ through autograd with a retained derivative graph, and then differentiates through this backward computation when optimizing $R$. This requires constructing and differentiating a generic backward graph through the full discriminator, which is substantially less efficient in practice than expressing the same computation directly using ordinary differentiable tensor operations. Therefore, we construct the discriminator input gradient explicitly from module-wise VJPs. Consider a discriminator composed of
\begin{equation}
    \mathbf{h}_i=f_i(\mathbf{h}_{i-1}),
    \qquad
    \mathbf{h}_0\equiv x,
    \qquad
    \mathbf{h}_{\mathrm{L}}=D_\psi(x).
\end{equation}
Starting from the gradient of the scalar final module,
\begin{equation}
    \mathbf{v}_{\mathrm{L}-1}
    =
    \nabla_{\mathbf{h}_{\mathrm{L}-1}}
    f_{\mathrm{L}}(\mathbf{h}_{\mathrm{L}-1}),
\end{equation}
we recursively propagate
\begin{equation}
    \mathbf{v}_{i-1}
    =
    \mathbf{J}_{f_i}(\mathbf{h}_{i-1})^\top
    \mathbf{v}_i,
    \qquad
    i=\mathrm{L}-1,\ldots,1.
    \label{eq:module_vjp_chain}
\end{equation}
By the chain rule,
\begin{equation}
    \nabla_x D_\psi(x)
    =
    \mathbf{J}_{D_\psi}(x)
    =
    \mathbf{v}_0,
\end{equation}
where $\mathbf{J}_{D_\psi}(x)$ denotes the column-form Jacobian of the scalar discriminator output. Thus, the gradient penalty can be evaluated as the ordinary scalar loss
\begin{equation}
    R(\psi)
    =
    \frac{\gamma}{2}
    \mathbb{E}_{x}
    \left[
        \|\mathbf{v}_0\|_2^2
    \right].
\end{equation}
The objective is unchanged; the discriminator backward appearing inside the penalty has simply been lowered into an explicit differentiable computation.

\paragraph{Module-wise VJP implementation.}
Each VJP in \cref{eq:module_vjp_chain} is expressed using ordinary differentiable tensor operations while retaining its dependence on the corresponding module parameters. Therefore, autograd can optimize the resulting gradient penalty using a standard first-order backward pass, recovering the same parameter gradients that would otherwise require generic higher-order autodiff. The discriminator consists of four relevant operations: residual blocks, resolution transitions, the discriminator head, and the input extraction layer.

For a residual block, consider, omitting magnitude-preserving scaling factors for clarity,
\begin{equation}
    F(\mathbf{h})
    =
    \mathbf{h}
    +
    \mathbf{W}_3
    \sigma\!\left(
        \mathbf{W}_2
        \sigma(\mathbf{W}_1\mathbf{h})
    \right),
\end{equation}
where $\mathbf{W}_1$ and $\mathbf{W}_3$ are pointwise convolutions, $\mathbf{W}_2$ is a grouped $3\times3$ convolution, and $\sigma$ is LReLU. Let $\mathbf{S}_1$ and $\mathbf{S}_2$ denote diagonal operators containing the corresponding LReLU derivatives. Given an incoming cotangent $\mathbf{v}$, the block VJP is
\begin{equation}
    \mathbf{J}_F(\mathbf{h})^\top\mathbf{v}
    =
    \mathbf{v}
    +
    \mathbf{W}_1^\top
    \mathbf{S}_1
    \mathbf{W}_2^\top
    \mathbf{S}_2
    \mathbf{W}_3^\top
    \mathbf{v}.
    \label{eq:resblock_vjp}
\end{equation}

For a downsampling transition with channel ratio $q\in\{1,2,4\}$, write the forward operator from \cref{app:resampling} as
\begin{equation}
    \mathcal{R}_q
    =
    \mathcal{A}_q \mathcal{U}\mathcal{F},
\end{equation}
where $\mathcal{F}$ is the low-pass filter, $\mathcal{U}$ is pixel unshuffle, and $\mathcal{A}_q$ is the phase reduction $\operatorname{avg}_{4/q}$ of \cref{app:resampling}. Its VJP is simply the adjoint
\begin{equation}
    \mathcal{R}_q^\top \mathbf{v}
    =
    \mathcal{F}^\top
    \mathcal{U}^\top
    \mathcal{A}_q^\top
    \mathbf{v}.
    \label{eq:resample_vjp}
\end{equation}
For $q=1$, this reduces to ordinary interpolation and is handled by a dedicated fast path, while $q=2$ and $q=4$ use the corresponding polyphase VJPs.

The discriminator head consists of an interpolation step followed by a pointwise convolution, LReLU, the grouped discriminative basis, a second LReLU, and a final linear layer. Denoting their weights by $\mathbf{W}_{h1}$, $\mathbf{W}_{h2}$, and $\mathbf{W}_{h3}$, its VJP is
\begin{equation}
    \mathbf{v}_{\mathrm{head}}
    =
    \mathcal{R}_1^\top
    \mathbf{W}_{h1}^\top
    \mathbf{S}_{h1}
    \mathbf{W}_{h2}^\top
    \mathbf{S}_{h2}
    \mathbf{W}_{h3}^\top
    \mathbf{c}(y),
    \label{eq:head_vjp}
\end{equation}
where $\mathbf{c}(y)$ is the class-projection cotangent, or the scalar output cotangent in the unconditional case. The input extraction layer is a pointwise convolution, so its VJP is simply
\begin{equation}
    \mathbf{v}_x
    =
    \mathbf{W}_{\mathrm{ext}}^\top \mathbf{v}.
    \label{eq:extraction_vjp}
\end{equation}
Composing these module VJPs in reverse network order yields the complete discriminator input gradient $\nabla_x D_\psi(x)$.

\paragraph{Composition with autograd.}
The explicit VJP replaces differentiation through the discriminator itself, while augmentation can remain under ordinary autograd. Let $y=A(x)$ denote an augmented input. After explicitly computing
\begin{equation}
    \mathbf{v}_y
    =
    \nabla_y D_\psi(y),
\end{equation}
autograd propagates this cotangent through the augmentation as
\begin{equation}
    \nabla_x D_\psi(A(x))
    =
    \mathbf{J}_A(x)^\top \mathbf{v}_y.
\end{equation}
PyTorch's VJP interface directly supports this composition by taking $\mathbf{v}_y$ as the cotangent supplied through \texttt{grad\_outputs}, so the multiplication by $\mathbf{J}_A(x)^\top$ is handled by ordinary autograd. Thus, explicit VJPs are required only for the discriminator; arbitrary differentiable augmentations can be composed without deriving their VJPs manually. On a B200, the explicit VJP reduces the $R_1$ time from 1,369.75 to 181.67\,ms, a further $7.5\times$ over mixed precision alone (\cref{tab:throughput_implementations}).

\subsection{Mixed Precision and Numerical Handling}
\label{app:mixed_precision}
\paragraph{Numerical format.}
Our models train successfully with either FP16 or BF16, and we observe no meaningful difference in optimization behavior or sample quality between the two. FP16, however, requires loss scaling to maintain sufficient dynamic range during backpropagation, whereas BF16 can be used directly. Therefore, we use BF16 for all final models for implementation convenience. BF16 is not our default format: we keep FP32 wherever it costs little, and use BF16 only for large activation and cotangent tensors and for tensor-core operands, where lower precision cuts memory traffic or enables fast matrix multiplication and convolution.

\paragraph{Explicit precision control.}
We implement mixed-precision training explicitly rather than relying on framework-level automatic precision selection. In particular, we disable AMP/autocast, TF32, and reduced-precision reductions, and require operations designated as FP32 to use IEEE FP32 arithmetic. Therefore, precision transitions are defined by the individual network modules rather than inferred by the training framework.

Within the main residual trunks of $G$ and $D$, persistent activations and propagated cotangents are stored in BF16, and the large matrix-multiplication and convolution operands are likewise BF16. Their tensor-core products accumulate in FP32, while parameter gradients are produced in FP32. All pointwise operations, including LReLU, residual addition, fixed and learned gains, and generator noise injection, are evaluated in FP32. Retaining FP32 for these operations is inexpensive because they are either fused into the surrounding CUDA kernels or folded into adjacent linear weights; no additional activation-sized FP32 tensors need to be materialized. The explicit discriminator VJPs in \cref{app:explicit_vjp} follow the same precision boundaries as ordinary backpropagation, with BF16 cotangents between trunk modules and the same FP32 local arithmetic.

We keep the network boundaries in FP32 until they enter, or after they leave, the large BF16 trunks. In $G$, the head operates in FP32 and the first residual block performs the FP32-to-BF16 transition; the remaining trunk is BF16, while the final aggregation layer produces the generator output directly in FP32. In $D$, the input remains FP32 until the extraction layer produces the BF16 trunk representation. Symmetrically, the final residual block produces FP32 output for the discriminator head, whose basis and class-projection operations remain in FP32.

Resolution transitions follow the same principle. Their stored inputs and outputs are BF16 when they lie inside the trunk, but channel gains, filtering, and phase aggregation are evaluated in FP32 before a single BF16 output rounding. Master parameters, parameter gradients, optimizer states, and optimizer updates remain in FP32 throughout training. On a B200, mixed precision alone makes the training step $6.7\times$ faster than the FP32 baseline (\cref{tab:throughput_implementations}).

\subsection{Efficient CUDA Implementation}

Our CUDA implementation was developed for NVIDIA SM100 GPUs and subsequently backported to earlier architectures. On a B200, the custom kernels reduce the training-step time from 1,024.96 to 318.38\,ms, providing a further $3.2\times$ speedup relative to the explicit VJP implementation (\cref{tab:throughput_implementations}). We describe the SM100 implementation below.

\paragraph{Weight preparation.}
A single kernel applies the prescribed weight centering and row-wise $\ell_2$ normalization to the three block weights, folds $\beta_i$ into $\mathbf{W}_1$ and $\alpha_i$ into $\mathbf{W}_3$ (\cref{eq:nfnet_res}), and absorbs the magnitude-preserving LReLU gains into $\mathbf{W}_2$ and $\mathbf{W}_3$. These transformations are evaluated in FP32, producing BF16 weights while retaining the bias and noise-scale coefficients in FP32. The $\mathbf{W}_2$ coefficients are initially written in canonical order, then rearranged into the operand layouts required by the grouped-convolution kernels through separate packing operations.

\paragraph{Pointwise convolutions.}
We implement the pointwise convolutions $\mathbf{W}_1$ and $\mathbf{W}_3$ as dense tensor-core GEMMs by flattening the batch and spatial dimensions. For the interior BF16 blocks, the CUTLASS kernels use TMA-based, warp-specialized mainloops. Matrix tiles and epilogue subtiles are selected by fixed rules based on the GEMM variant, flattened row count, and channel dimensions. The fused epilogues perform pointwise operations in FP32 before converting the outputs to BF16: $\mathbf{W}_1$ applies bias, optional noise injection, and LReLU, while $\mathbf{W}_3$ adds the residual. This fusion avoids intermediate feature-map traffic and separate pointwise kernel launches. Noise injection uses one noise value per batch-spatial position, broadcast across channels with per-channel scale coefficients, without materializing an activation-sized noise tensor. For supported shapes, the $\mathbf{W}_1$ epilogue also packs the signs of its BF16 outputs into a mask containing one bit per activation. These sign bits are used during the backward pass to select LReLU slopes without reading the full activation values for that purpose.

At the FP32 boundaries of the residual network, the corresponding $\mathbf{W}_3$ projections instead use cuBLAS GEMMs with BF16 operands and FP32 outputs, allowing the residual addition to be performed in FP32. The matching $\mathbf{W}_1^\top$ operations in the backward pass likewise accumulate the skip-path cotangent in FP32.

\paragraph{Grouped convolution.}
The grouped $3\times3$ convolution $\mathbf{W}_2$ has 32 input channels and 32 output channels per group. In the weight-stationary implementation, each persistent CTA loads the packed weights for a pair of channel groups once from global memory and reuses them across spatial tiles. As the CTA advances through tiles, TMA stages the required input neighborhoods in shared-memory panels. Tap-dependent operand offsets select the activation operands for the nine spatial taps from these panels, avoiding explicit im2col materialization. Separate warps coordinate input loading, MMA issue, and epilogue processing, while a tensor-core collector buffer enables operand reuse across spatial taps. Multiple FP32 accumulator sets in TMEM allow accumulation for one tile to overlap with epilogue processing of the preceding tile. The epilogue reads accumulated values into registers, applies LReLU in FP32, and converts the results to BF16 for storage. Once the epilogue has completed its reads from an accumulator set, that set can be reused without waiting for output writeback to finish. When enabled, the epilogue also emits a packed sign mask for the second LReLU stage. Other supported spatial configurations use specialized kernel variants with different tiling and group assignments.

\paragraph{Backward pass.}
Activation-cotangent propagation follows the residual branch in reverse, with the intervening pointwise operations fused into the three contractions. The $\mathbf{W}_3^\top$ GEMM applies the second LReLU derivative, the grouped $\mathbf{W}_2^\top$ kernel applies the first, and the $\mathbf{W}_1^\top$ GEMM adds the skip-path cotangent. The grouped $\mathbf{W}_2^\top$ contraction reuses the forward grouped-convolution implementation, with each group's channel matrix transposed, its spatial taps reversed, and the epilogue modified to apply the LReLU derivative. The required slopes depend only on the signs of the forward BF16 activations. The $\mathbf{W}_3^\top$ epilogue obtains these signs from the packed mask emitted by $\mathbf{W}_2$, while the grouped $\mathbf{W}_2^\top$ epilogue uses the mask emitted by $\mathbf{W}_1$. Where packed masks are unavailable, the corresponding epilogues instead read the saved BF16 activations.

Separate contraction kernels compute weight gradients by reducing over batch elements and output spatial positions. The $\mathbf{W}_1$ and $\mathbf{W}_3$ gradients use cuBLAS GEMMs with BF16 operands and FP32 outputs. The grouped $\mathbf{W}_2$ gradient instead uses a custom dense tensor-core kernel that follows the forward convolution's approach to shared-memory staging and shifted-window operand selection. Unlike the forward convolution, each CTA processes one channel group over a subset of spatial tiles, staging both activation and cotangent tiles in swizzled shared memory. Tensor-core MMAs accumulate partial weight gradients in FP32 TMEM. These partial results are then combined in a fixed order without floating-point atomics. This reduction writes the result directly in the final $[C,32,3,3]$ parameter layout, avoiding a separate layout conversion. Dedicated FP32 reductions compute bias and, where applicable, noise-scale gradients, reusing vectorized cotangent reads for both quantities. Gradients with respect to the prepared weights are then propagated through the folded gains, weight centering, and row-wise normalization.

The explicit discriminator VJP of \cref{app:explicit_vjp} reuses these kernels for its evaluation and differentiation. During VJP differentiation, the grouped convolution-and-slope operation uses the forward $\mathbf{W}_2$ operand rather than the transposed and spatially reversed operand used for $\mathbf{W}_2^\top$. Ordinary backward and explicit VJP evaluation can reuse the same packed activation-sign masks associated with the two saved LReLU stages.

\paragraph{Network heads.}
The $1\times1$ convolutions in the heads of $G$ and $D$ are evaluated as dense FP32 GEMMs after flattening the batch and spatial dimensions. The discriminator basis admits a similar lowering: its grouped convolution spans the full spatial field without padding, producing a single spatial location for each output channel. Therefore, flattening each group's channels and spatial dimensions gives an independent dense matrix multiplication, which we evaluate using a batched GEMM rather than separate convolution launches for each group. For sufficiently long full-field contractions, the forward computation partitions the reduction into smaller GEMMs and combines their partial results in FP32. The corresponding transposed products implement activation-cotangent propagation and the explicit discriminator VJP, while weight gradients follow the same GEMM formulation.

\paragraph{Resampling.}
Resolution transitions fuse low-pass filtering with the associated spatial and channel rearrangements. For the fixed-channel case ($q=1$), $2\times$ upsampling or downsampling is combined with a $4\times4$ low-pass filter in a single kernel. For channel ratios $q\in\{2,4\}$, specialized polyphase kernels fuse $3\times3$ filtering with pixel shuffle or unshuffle, incorporating the phase duplication or averaging required for $q=2$ without materializing intermediate feature maps. Channel-wise gains are applied within the same kernels. Inputs are loaded in 16-byte channel vectors and staged in shared memory, allowing neighboring output positions to reuse their filter neighborhoods. Filtering and gain application are performed in FP32 before output conversion. Activation-cotangent propagation and the explicit discriminator VJP use adjoint variants of the same resampling operators. Where applicable, channel-gain gradient contributions are accumulated alongside resampling and combined through fixed-order FP32 reductions.

\subsection{Training Throughput}
\label{app:throughput}

\paragraph{Benchmark setup.}
We evaluate compute-only training throughput for our ImageNet S model (the \config{D} architecture, with $R_1$ only, as in all final models) on a single GPU at an effective batch size of 1024. We use fixed synthetic $32\times32\times32$ latent inputs and fixed generator noise, all stored on the GPU. Each step consists of a discriminator update with $R_1$ regularization followed by a generator update, both including Adam and forced post-update weight normalization. For the implementation (\cref{tab:throughput_implementations}) and hardware (\cref{tab:throughput_hardware}) comparisons, each configuration uses its largest fitting power-of-two microbatch and accumulates gradients as needed to maintain the effective batch size; the batch column lists accumulation rounds $\times$ microbatch size. We measure 50 complete steps using CUDA events after 10 warmup steps and report the median duration, excluding data loading, encoding, augmentation, EMA updates, and compilation. Peak memory denotes PyTorch-allocated CUDA memory, and speedups are relative to the naive PyTorch baseline on the same GPU model. All measurements use PyTorch 2.11.0+cu128, CUDA runtime 12.8, cuDNN 9.19.0, and NVIDIA driver 575.57.08, with TF32 disabled.

\begin{table}[tbp]
    \centering
    \small
    \setlength{\tabcolsep}{3pt}
    \caption{\textbf{\boldmath Each optimization compounds: the step becomes $60\times$ faster and $R_1$ $209\times$ cheaper.} Training throughput across implementations. $D$ is the discriminator update without $R_1$, $G$ the generator update, and $R_1$ the additional discriminator time required for $R_1$ regularization. VJP recomputation is disabled.}
    \label{tab:throughput_implementations}
    \resizebox{\linewidth}{!}{%
    \begin{tabular}{@{}lrrrrrrrrr@{}}
        \toprule
        & & Peak mem. & \multicolumn{2}{c}{Total step} & $D$ & $G$ & \multicolumn{3}{c@{}}{$R_1$} \\
        \cmidrule(lr){4-5} \cmidrule(l){8-10}
        Implementation (B200) & Batch & (GiB) & (ms) & Speedup & (ms) & (ms) & (ms) & (\% step) & Speedup \\
        \midrule
        Naive FP32 PyTorch & $2\times512$ & 101.24 & 19,087.89 & $1.00\times$ & 3,421.13 & 2,992.03 & 12,674.27 & 66.40 & $1.00\times$ \\
        $+$ Mixed precision & $1\times1024$ & 111.97 & 2,850.39 & $6.70\times$ & 763.96 & 716.62 & 1,369.75 & 48.05 & $9.25\times$ \\
        $+$ Explicit VJP & $1\times1024$ & 106.50 & 1,024.96 & $18.62\times$ & 457.39 & 386.37 & 181.67 & 17.72 & $69.77\times$ \\
        $+$ CUDA kernels & $1\times1024$ & 86.02 & 318.38 & $59.95\times$ & 138.74 & 119.27 & 60.58 & 19.03 & $209.21\times$ \\
        \bottomrule
    \end{tabular}}
\end{table}

\begin{table}[tbp]
    \centering
    \small
    \setlength{\tabcolsep}{5pt}
    \caption{\textbf{\boldmath Training speedups range from $14\times$ on RTX A6000 to $60\times$ on B200.} Performance across GPU models; speedups are relative to naive PyTorch on the same GPU. B200 uses the updated optimized implementation; other GPUs use the earlier implementation. VJP recomputation is disabled throughout. $R_1$ accounts for approximately 19\% of the step on every GPU.}
    \label{tab:throughput_hardware}
    \begin{tabular}{@{}lrrrrr@{}}
        \toprule
        & & Peak mem. & \multicolumn{2}{c}{Step} & $R_1$ \\
        \cmidrule(lr){4-5} \cmidrule(l){6-6}
        GPU & Batch & (GiB) & (ms) & Speedup & (\% step) \\
        \midrule
        RTX A6000 & $4\times256$ & 23.03 & 2,972.54 & $13.96\times$ & 18.53 \\
        L40S & $4\times256$ & 23.03 & 1,938.24 & $14.15\times$ & 18.97 \\
        RTX PRO 6000 Blackwell & $1\times1024$ & 89.45 & 1,526.50 & $17.12\times$ & 18.38 \\
        A100 80GB & $2\times512$ & 45.18 & 1,717.10 & $24.47\times$ & 18.88 \\
        H100 80GB & $2\times512$ & 45.24 & 592.49 & $30.59\times$ & 19.12 \\
        B200 & $1\times1024$ & 86.02 & 318.38 & $59.95\times$ & 19.03 \\
        \bottomrule
    \end{tabular}
\end{table}

\section{Additional Results}
\label{app:results}

\begin{figure}
    \centering
    \input{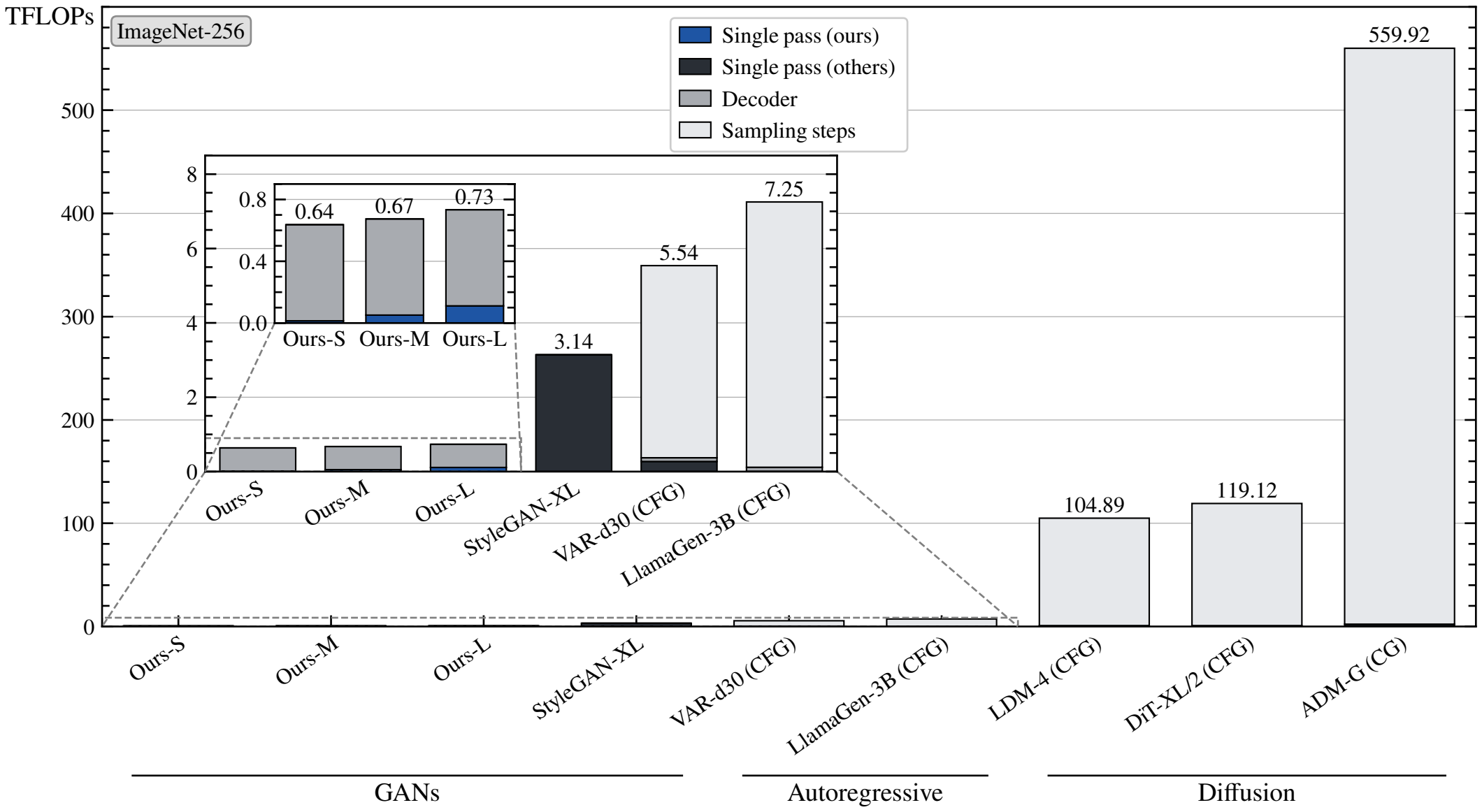}
    \caption{\textbf{Our models are FLOP-efficient versus autoregressive and diffusion models.} Inference TFLOPs per generated ImageNet $256\times256$ image, split into one pass through the trained network, the decoder (VAE, or VQ for the AR models and LDM-4), and the remaining sampling steps; each zoom magnifies the dashed region below it. Costs follow \cref{tab:imagenet256_system_comparison_v2}: CFG counts two forwards per step, and CG counts the generator only. For AR models, every step after the first counts as a sampling step. \Cref{app:throughput} measures training cost.}
    \label{fig:flops_barchart}
\end{figure}

\begin{figure}[htbp]
    \centering
    \includegraphics[width=\linewidth]{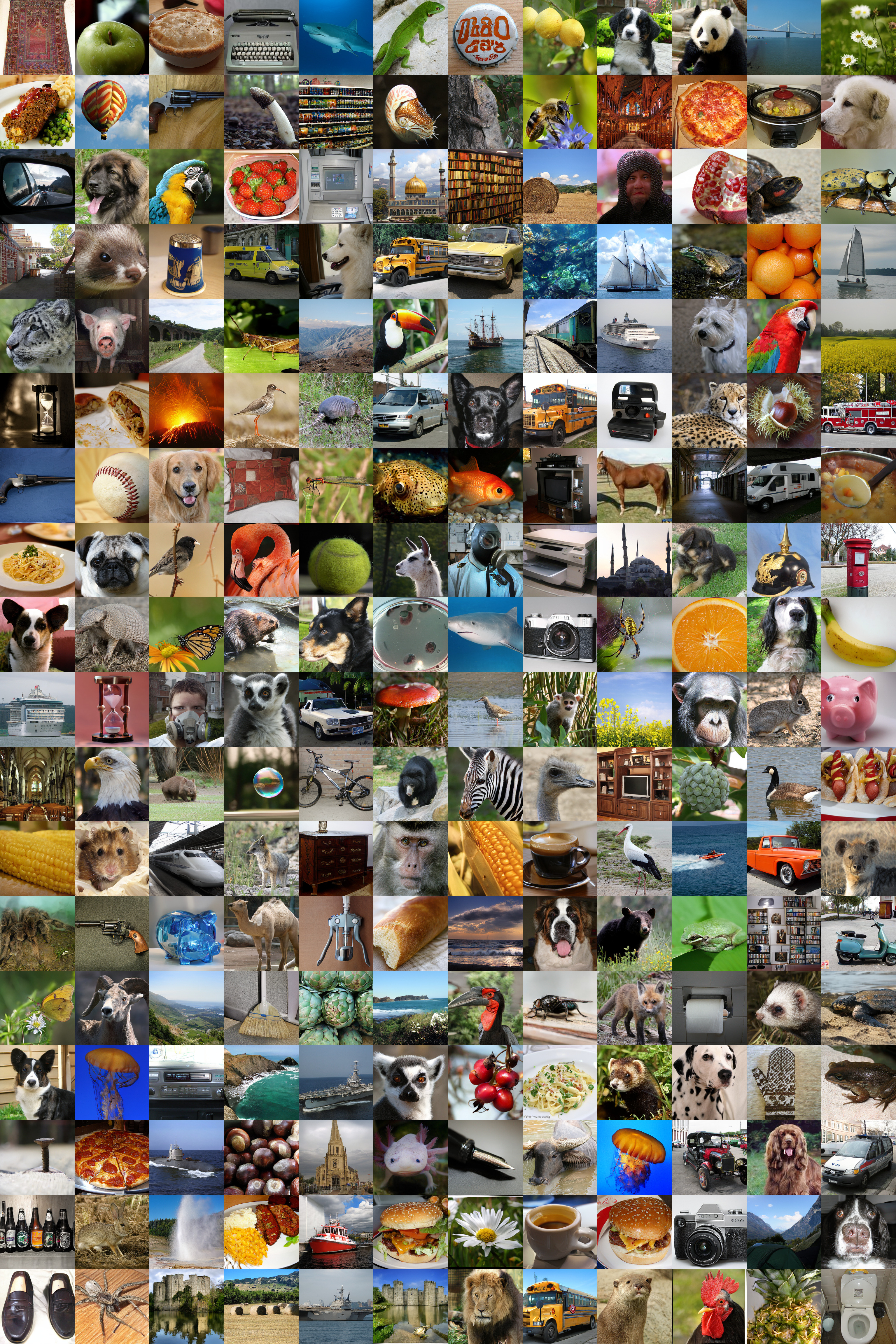}
    \caption{Qualitative ImageNet samples.}
    \label{fig:imagenet_samples}
\end{figure}

\begin{figure}[htbp]
    \centering
    \includegraphics[width=\linewidth,height=0.9\textheight,keepaspectratio]{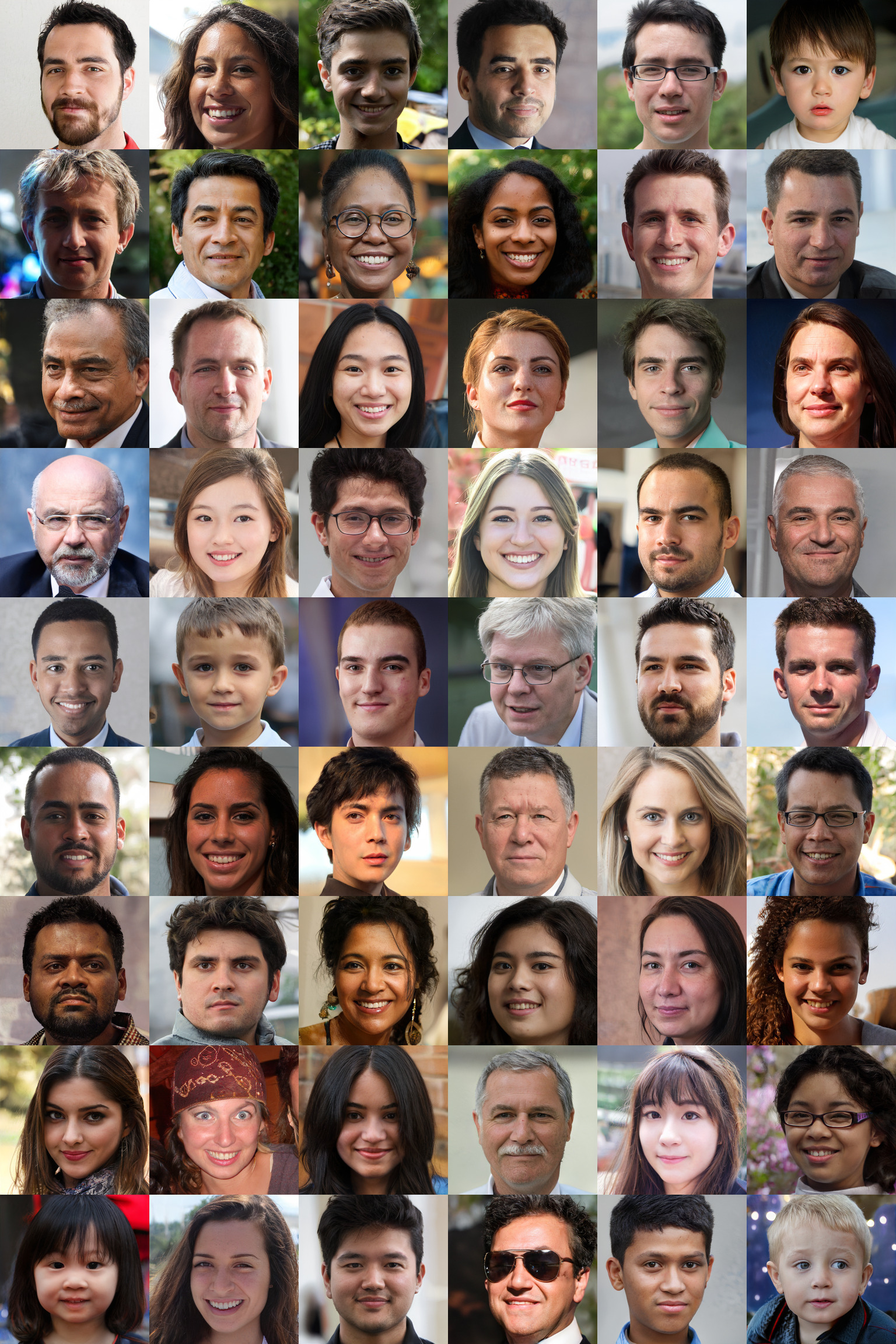}
    \caption{Qualitative FFHQ samples.}
    \label{fig:ffhq_samples}
\end{figure}

\begin{figure}[htbp]
    \centering
    \includegraphics[width=\linewidth]{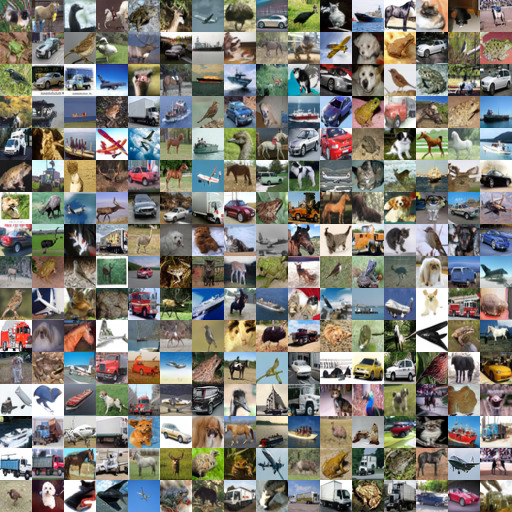} %
    \caption{Qualitative CIFAR-10 samples.}
    \label{fig:cifar10_samples}
\end{figure}

\Cref{tab:imagenet256_system_comparison_v2} extends \cref{tab:imagenet256_system_comparison_short} with the full set of ImageNet $256\times256$ baselines we considered, and \cref{fig:flops_barchart} breaks down where each method's inference FLOPs go. \Cref{tab:cifar10} compares CIFAR-10 results, and \cref{tab:ffhq} FFHQ results. Qualitative samples on ImageNet (\cref{fig:imagenet_samples}), FFHQ (\cref{fig:ffhq_samples}), and CIFAR-10 (\cref{fig:cifar10_samples}), and per-class ImageNet comparisons (\crefrange{fig:class-grid-pot}{fig:class-grid-lion}) close the section. \Cref{tab:additional_metrics} reports further metrics.

\paragraph{Evaluation protocol.}
\label{app:protocol}
Every ImageNet $256\times256$ number we measured, for our models and for each re-evaluated baseline, follows one
protocol. The ablations in \cref{sec:roadmap} are the exception: for speed, they report FID from a single
evaluation during training, which compares configurations with each other but not with the results in
\cref{sec:experiments}. A run generates 50{,}000 images with exactly 50 per class; its class labels and noise are fixed by its seed,
and every model is evaluated with the same five seeds (100--104). We report the mean over the five runs, and the
appendix tables add the sample standard deviation. FID~\cite{fid} uses Inception-v3 features against ADM's reference
statistics~\cite{adm}; FD$_\mathrm{DINOv2}$ uses DINOv2 ViT-L/14 features, computed with dgm-eval~\cite{stein2023exposing},
against its 50{,}000-image ImageNet reference set; precision and recall use ADM's evaluator (Inception features,
$k=3$) against its 10{,}000-image reference batch~\cite{adm,kynkaanniemi2019improved}. Baselines are evaluated from
their released checkpoints with the sampling settings their papers report; values marked $^\dagger$ are published,
under each paper's own protocol. On CIFAR-10, runs use exactly 5{,}000 images per class; FFHQ $256\times256$ is
unconditional. For both, FID is computed against the full training set (50{,}000 and 70{,}000 images), and FFHQ's
FD$_\mathrm{DINOv2}$ against dgm-eval's 50{,}000-image FFHQ reference set. \Cref{app:which_fid} gives the reasons for these choices
and measures how much each moves FID.

\begin{table}[t]
\centering
\newcommand{\capitem}{\par\small\noindent\hangindent=1em\hangafter=1\makebox[1em][l]{\textbullet}}%
\newcommand{\sd}[2][2]{{\scriptsize\,$\pm$\,\num[round-mode=places,round-precision=#1]{#2}}}%
\newcommand{\na}{\multicolumn{1}{c}{--}}%
\caption[Every metric improves from R3GAN2-S to R3GAN2-L.]{\label{tab:additional_metrics}\textbf{Every metric improves from R3GAN2-S to R3GAN2-L.} Further metrics for our models; FD$_\mathrm{DINOv2}$ is in \cref{tab:imagenet256_system_comparison_v2,tab:ffhq} and Inception precision and recall in \cref{tab:imagenet_quality_coverage}.
\capitem 50k samples; mean $\pm$ sd over five seeds; the same seeds and labels as those tables.
\capitem \textbf{FID}, \textbf{KID} ($\times10^3$): Inception features, against the training set; for ImageNet this reference is all training images, not ADM's statistics, so FID differs slightly from \cref{tab:imagenet256_system_comparison_short}. \textbf{CLIP FD}: CLIP ViT-B/32 features; not reported for CIFAR-10, whose $32\times32$ images CLIP sees upsampled to $224\times224$. \textbf{Precision}, \textbf{recall}: VGG16 features~\cite{kynkaanniemi2019improved}.}
\small
\setlength{\tabcolsep}{4pt}
\sisetup{table-align-text-after=false}
\begin{tabular}{@{}l S[table-format=1.2, round-mode=places, round-precision=2, table-space-text-post=\sd{0.00}] S[table-format=1.3, round-mode=places, round-precision=3, table-space-text-post={\sd[3]{0.000}}] S[table-format=1.2, round-mode=places, round-precision=2, table-space-text-post=\sd{0.00}] S[table-format=1.3, round-mode=places, round-precision=3, table-space-text-post={\sd[3]{0.000}}] S[table-format=1.3, round-mode=places, round-precision=3, table-space-text-post={\sd[3]{0.000}}]@{}}
\toprule
Model & {FID (train)$\downarrow$} & {KID$\downarrow$} & {CLIP FD$\downarrow$} & {Prec.$\uparrow$} & {Recall$\uparrow$} \\
\midrule
CIFAR-10     & 1.65310{\sd{0.0123}} & 0.0898256{\sd[3]{0.0121}} & \na & 0.690792{\sd[3]{0.00133}} & 0.568776{\sd[3]{0.00219}} \\
FFHQ-256     & 2.19012{\sd{0.0292}} & 0.473398{\sd[3]{0.0167}} & 2.25244{\sd{0.0082}} & 0.684140{\sd[3]{0.00191}} & 0.526252{\sd[3]{0.000756}} \\
\midrule
\multicolumn{6}{@{}l}{\emph{ImageNet-256}} \\
R3GAN2-S     & 2.06966{\sd{0.0450}} & 0.344702{\sd[3]{0.0223}} & 1.91736{\sd{0.0078}} & 0.684244{\sd[3]{0.00287}} & 0.634704{\sd[3]{0.00197}} \\
R3GAN2-M     & 1.55410{\sd{0.0158}} & 0.210032{\sd[3]{0.00903}} & 1.47808{\sd{0.0065}} & 0.708916{\sd[3]{0.00116}} & 0.650282{\sd[3]{0.00152}} \\
R3GAN2-L     & 1.46816{\sd{0.00371}} & 0.183886{\sd[3]{0.0062}} & 1.43325{\sd{0.0070}} & 0.713788{\sd[3]{0.00173}} & 0.655304{\sd[3]{0.00166}} \\
\bottomrule
\end{tabular}
\end{table}

\begin{table*}[t]
\centering
\newcommand{\capitem}{\par\small\noindent\hangindent=1em\hangafter=1\makebox[1em][l]{\textbullet}}%
\newcommand{\na}{\multicolumn{1}{c}{--}}%
\newcommand{\sd}[2][2]{{\scriptsize\,$\pm$\,\num[round-mode=places,round-precision=#1]{#2}}}%
\caption[R3GAN2 efficiently reaches low FID without guidance (all baselines).]{\textbf{R3GAN2 efficiently reaches low FID without guidance.} Class-conditional ImageNet $256\times256$; \cref{tab:imagenet256_system_comparison_short} is a subset.
\capitem \textbf{FD}: 50k samples; mean $\pm$ sd over five seeds; $^\dagger$\,published under paper's protocol; `--': none or not reported.
\capitem \textbf{Feat.}: additional pretrained features in training, which can flatter that family's FD~\cite{kynkaanniemi2022role}. \textbf{I}: supervised ImageNet classifier, like FID's Inception; \textbf{D}: DINO family, like FD$_\mathrm{DINOv2}$'s. AE training (Domain) may also use them.
\capitem \textbf{Guide}: guidance reshapes the samples' distribution away from the model's learned conditional distribution. \textbf{CFG}: classifier-free guidance; \textbf{AG}: AutoGuidance; \textbf{CG}: classifier guidance from a classifier (rejection or gradient); subscript \textbf{t}: trained in, no sampling cost.
\capitem \textbf{TFLOPs}: per image, including guidance and decoding; a multiply-add counts as 2 FLOPs; `$\approx$': estimated from the architecture (KV-cache AR: $\approx 2\times$params$\times$tokens; CG: generator only).
\capitem \textbf{Notes}: iCT-XL/2 is IMM's re-implementation~\cite{imm}. Simple diffusion's FIDs are on the training split, its 2.44 is the best of a guidance sweep, and its NFE and TFLOPs are estimates.}
\label{tab:imagenet256_system_comparison_v2}
\setlength{\tabcolsep}{4pt}
\renewcommand{\arraystretch}{1.05}
\sisetup{table-align-text-after=false}
\resizebox{\linewidth}{!}{
\renewcommand*{\xspace}{}%
\begin{tabular}{@{}l r l@{}c l@{}r l@{\hspace{0.5pt}}S[table-format=4.2] S[table-format=2.2, round-mode=places, round-precision=2, table-space-text-post=\sd{0.00}]@{\hspace{3pt}}S[table-format=3.1, round-mode=places, round-precision=1, table-space-text-post={\sd[1]{0.0}}] S[table-format=1.2, round-mode=places, round-precision=2, table-space-text-post=\sd{0.00}]@{\hspace{3pt}}S[table-format=3.1, round-mode=places, round-precision=1, table-space-text-post={\sd[1]{0.0}}]@{}}
\toprule
& & & & & & & & \multicolumn{2}{c}{FD$\downarrow$, unguided} & \multicolumn{2}{c}{FD$\downarrow$, guided} \\
\cmidrule(lr){9-10}\cmidrule(l){11-12}
Method                       & Params          & Domain      & Feat. & Guide            & NFE              & \multicolumn{2}{c}{TFLOPs} & {Incept.}        & {DINOv2}         & {Incept.}           & {DINOv2} \\
\midrule
\multicolumn{12}{@{}l}{\textit{Autoregressive}} \\
JetFormer-L~\cite{jetformer}        & 2{,}750\,M      & flow tok.   & --    & CFG              & 256$\times$2     & $\approx$ &    2.20 & \na               & \na              & 6.64{$^\dagger$} & \na \\
MaskGIT~\cite{maskgit}            & 227\,M          & VQ-VAE      & --    & --               & 8                & $\approx$ &    0.98 & 6.18{$^\dagger$} & \na              & \na                 & \na \\
RQ-Transformer~\cite{rqtransformer}     & 3{,}800\,M      & RQ-VAE      & --    & CG               & 256$\times$8     & $\approx$ &    6.00 & 7.55{$^\dagger$} & \na              & 3.80{$^\dagger$} & \na \\
STARFlow~\cite{starflow}           & 1{,}400\,M      & SD-VAE      & --    & CFG              & 1{,}024$\times$2 & $\approx$ &    6.36 & \na               & \na              & 2.40{$^\dagger$} & \na \\
LlamaGen-3B~\cite{llamagen}                 & \ParamsLlamaGen\,M      & VQ-VAE      & --    & CFG              & 576$\times$2     & $\approx$ &  \TflopsLlamaGen & 9.38{$^\dagger$}           & \na              & \FidLlamaGen{$^\dagger$} & \na \\
VAR-d30~\cite{var}                      & \ParamsVAR\,M      & MS-VQ       & --    & CFG              & 10$\times$2      & $\approx$ &  \TflopsVAR & \na               & \na              & 1.9477{\sd{0.0110}} & 78.99{\sd[1]{0.33}} \\
MAR-H~\cite{mar}              & 943\,M          & KL-16       & --    & CFG              & 256$\times$2     & $\approx$ &  189.52 & 2.35{$^\dagger$} & \na              & 1.55{$^\dagger$} & \na \\
RAR-XXL~\cite{rar}                      & 1{,}500\,M      & MaskGIT-VQ  & --    & CFG              & 256$\times$2     & $\approx$ &    1.73 & \na               & \na              & 1.4914{\sd{0.0159}} & 160.904{\sd[1]{0.554}} \\
xAR-H~\cite{xar}              & 1{,}100\,M      & SD-VAE      & --    & CFG              & 200$\times$2     & $\approx$ &   56.94 & \na               & \na              & 1.24{$^\dagger$} & \na \\
\midrule
\multicolumn{12}{@{}l}{\textit{Diffusion}} \\
ADM-G~\cite{adm}              & 554\,M          & Pixel       & --    & CG               & 250              & $\approx$ & \TflopsADMG  & 10.94{$^\dagger$} & \na              & \FidADMG{$^\dagger$} & \na \\
LDM-4~\cite{rombach2022high}              & 400\,M          & LDM-f4 AE   & --    & CFG              & 250$\times$2     & $\approx$ & \TflopsLDM  & 10.56{$^\dagger$} & \na              & 3.60{$^\dagger$} & \na \\
JLT-B/1~\cite{fu2026jlt}                      & 130\,M          & FLUX.2 AE   & --    & CFG              & 99$\times$2      & $\approx$ &    9.75 & 16.121{\sd{0.087}} & 367.33{\sd[1]{1.22}} & 2.9573{\sd{0.0301}} & 160.912{\sd[1]{0.884}} \\
Diffusion (U-ViT 2B)~\cite{simplediffusion} & \ParamsSimpleDiffusion\,M      & Pixel       & --    & CFG              & 1{,}000$\times$2 & $\approx$ & 4000.00 & 2.77{$^\dagger$} & \na              & \FidSimpleDiffusion{$^\dagger$} & \na \\
DiT-XL/2~\cite{dit}           & \ParamsDiT\,M          & SD-VAE      & --    & CFG              & 250$\times$2     & $\approx$ &  \TflopsDiT & 9.62{$^\dagger$} & \na              & \FidDiT{$^\dagger$} & \na \\
SiT-XL/2~\cite{sit}           & 675\,M          & SD-VAE      & --    & CFG              & 250$\times$2     & $\approx$ &  119.12 & 8.26{$^\dagger$} & \na              & 2.06{$^\dagger$} & \na \\
SiT-XL/2{+}REPA~\cite{sit,repa}    & 675\,M          & SD-VAE      & D     & CFG              & 250$\times$2     & $\approx$ &  100.64 & 5.90{$^\dagger$} & \na              & 1.42{$^\dagger$} & \na \\
SiD2~\cite{sid2}               & $\approx$\,230\,M & Pixel     & --    & CFG              & 512$\times$2     & $\approx$ & 1337.00 & \na & \na             & 1.38{$^\dagger$} & \na \\
LightningDiT-XL/1~\cite{lightningdit}  & 675\,M          & VA-VAE      & --    & CFG              & 250$\times$2     & $\approx$ & 119.12 & 2.17{$^\dagger$} & \na            & 1.35{$^\dagger$} & \na \\
DDT-XL/2~\cite{ddt}           & 675\,M          & SD-VAE      & D     & CFG              & 250$\times$2     & $\approx$ & 119.12 & 6.30{$^\dagger$} & \na            & 1.31{$^\dagger$} & \na \\
RAE~\cite{rae}                          & 839\,M          & DINO-B      & --    & AG               & 50$\times$2      & $\approx$ &   18.00 & 1.5134{\sd{0.0212}} & 47.95{\sd[1]{0.14}} & 1.1471{\sd{0.0090}} & 35.93{\sd[1]{0.25}} \\
\midrule
\multicolumn{12}{@{}l}{\textit{Flow map}} \\
iCT-XL/2~\cite{icm,imm}           & 675\,M          & SD-VAE      & --    & --               & 1                & $\approx$ &    0.86 & 34.24{$^\dagger$} & \na              & \na                 & \na \\
Shortcut-XL/2~\cite{shortcut}      & 676\,M          & SD-VAE      & --    & CFG$_\mathrm{t}$ & 1                & $\approx$ &    0.86 & \na               & \na              & 10.60{$^\dagger$} & \na \\
iMF-B/2~\cite{imf}            & 89\,M           & SD-VAE      & --    & CFG$_\mathrm{t}$ & 1                & $\approx$ &    0.67 & \na               & \na              & 3.4941{\sd{0.0267}} & \na \\
MeanFlow-XL/2~\cite{meanflow}      & 676\,M          & SD-VAE      & --    & CFG$_\mathrm{t}$ & 1                & $\approx$ &    0.86 & \na               & \na              & 3.43{$^\dagger$} & \na \\
TiM-XL/2~\cite{tim}                     & 664\,M          & SD-VAE      & D     & --               & 1   & $\approx$ &    0.86 & 6.9515{\sd{0.1051}} & 260.24{\sd[1]{1.18}} & \na                 & \na \\
TiM-XL/2 (MG)~\cite{tim}      & 664\,M          & SD-VAE      & D     & CFG$_\mathrm{t}$ & 1                & $\approx$ &    0.86 & \na               & \na              & 3.26{$^\dagger$} & \na \\
$\alpha$-Flow-XL/2+~\cite{alphaflow}          & 676\,M          & SD-VAE      & --    & CFG$_\mathrm{t}$ & 1                & $\approx$ &    0.86 & \na               & \na              & 2.4639{\sd{0.0134}} & 152.704{\sd[1]{0.597}} \\
iMF-M/2~\cite{imf}            & 174\,M          & SD-VAE      & --    & CFG$_\mathrm{t}$ & 1                & $\approx$ &    0.72 & \na               & \na              & 2.4016{\sd{0.0207}} & \na \\
iMF-L/2~\cite{imf}            & 409\,M          & SD-VAE      & --    & CFG$_\mathrm{t}$ & 1                & $\approx$ &    0.85 & \na               & \na              & 1.9182{\sd{0.0159}} & \na \\
iMF-XL/2~\cite{imf}                     & 610\,M          & SD-VAE      & --    & CFG$_\mathrm{t}$ & 1                & $\approx$ &    0.97 & 10.61020{\sd{0.10194}} & 272.320{\sd[1]{0.922}} & 1.8170{\sd{0.0159}} & 105.38{\sd[1]{0.47}} \\
iCT-XL/2~\cite{icm,imm}           & 675\,M          & SD-VAE      & --    & --               & 2                & $\approx$ &    1.10 & 20.30{$^\dagger$} & \na              & \na                 & \na \\
IMM-XL/2~\cite{imm}                     & 675\,M          & SD-VAE      & --    & CFG              & 1$\times$2       & $\approx$ &    1.10 & \na               & \na              & 7.9277{\sd{0.0897}} & 252.62{\sd[1]{0.95}} \\
MeanFlow-XL/2+~\cite{meanflow}     & 676\,M          & SD-VAE      & --    & CFG$_\mathrm{t}$ & 2                & $\approx$ &    1.10 & \na               & \na              & 2.20{$^\dagger$} & \na \\
$\alpha$-Flow-XL/2+~\cite{alphaflow}          & 676\,M          & SD-VAE      & --    & CFG$_\mathrm{t}$ & 2                & $\approx$ &    1.10 & \na               & \na              & 2.0550{\sd{0.0226}} & 101.01{\sd[1]{0.84}} \\
iMF-XL/2~\cite{imf}                     & 610\,M          & SD-VAE      & --    & CFG$_\mathrm{t}$ & 2                & $\approx$ &    1.32 & \na               & \na              & 1.6140{\sd{0.0186}} & 91.90{\sd[1]{0.35}} \\
\midrule
\multicolumn{12}{@{}l}{\textit{Distilled flow map}} \\
$\pi$-Flow-XL/2 (GM-REPA)~\cite{piflow}            & 675\,M          & SD-VAE      & D     & CFG$_\mathrm{t}$ & 1                & $\approx$ &    0.86 & \na               & \na              & 2.6909{\sd{0.0452}} & 114.82{\sd[1]{0.49}} \\
FACM-XL/2~\cite{facm}                    & 675\,M          & VA-VAE      & --    & CFG$_\mathrm{t}$ & 1                & $\approx$ &    0.86 & \na               & \na              & 1.7240{\sd{0.0111}} & 82.389{\sd[1]{0.323}} \\
$\pi$-Flow-XL/2 (GM-REPA)~\cite{piflow}            & 675\,M          & SD-VAE      & D     & CFG$_\mathrm{t}$ & 2                & $\approx$ &    1.10 & \na               & \na              & 1.8339{\sd{0.0208}} & 86.20{\sd[1]{0.53}} \\
FACM-XL/2~\cite{facm}                    & 675\,M          & VA-VAE      & --    & CFG$_\mathrm{t}$ & 2                & $\approx$ &    1.10 & \na               & \na              & 1.3430{\sd{0.0038}} & 65.371{\sd[1]{0.237}} \\
\midrule
\multicolumn{12}{@{}l}{\textit{GAN}} \\
BigGAN-deep~\cite{biggan}                  & 56\,M           & Pixel       & --    & --               & 1                &           &    0.08 & 6.8921{\sd{0.0398}} & 399.712{\sd[1]{1.212}} & \na                 & \na \\
GigaGAN~\cite{gigagan}            & \ParamsGigaGAN\,M          & Pixel       & --    & --               & 1                & $\approx$ &   10.77 & \FidGigaGAN{$^\dagger$} & \na              & \na                 & \na \\
StyleGAN-XL~\cite{sgxl}                  & \ParamsStyleGANXL\,M          & Pixel       & I     & CG$_\mathrm{t}$  & 1                &           &  \TflopsStyleGANXL & \na               & \na              & 2.3420{\sd{0.0198}} & 214.904{\sd[1]{0.489}} \\
StyleSAN-XL~\cite{san}                  & 166\,M          & Pixel       & I     & CG$_\mathrm{t}$  & 1                &           &    3.14 & \na               & \na              & 2.2699{\sd{0.0096}} & 224.080{\sd[1]{0.949}} \\
GAT-XL/2~\cite{hyun2026gat}             & \ParamsGAT\,M   & SD-VAE      & D     & --               & 1                &           & 0.86 & \FidGATFull{\sd{0.0130}} & \FdDinoGATFull{\sd[1]{0.61}} & \na                 & \na \\
R3GAN2-\makebox[0pt][l]{S}\hphantom{M} (ours) & \ParamsOursS\,M & FLUX.2 AE & --  & --               & 1                &           &    \TflopsOursS & \FidOursSFull{\sd{0.0458}} & \FdDinoOursSFull{\sd[1]{0.95}} & \na                 & \na \\
R3GAN2-\makebox[0pt][l]{M}\hphantom{M} (ours) & \ParamsOursM\,M & FLUX.2 AE & --  & --               & 1                &           &    \TflopsOursM & \FidOursMFull{\sd{0.0149}} & \FdDinoOursMFull{\sd[1]{0.74}} & \na                 & \na \\
R3GAN2-\makebox[0pt][l]{L}\hphantom{M} (ours) & \ParamsOursL\,M & FLUX.2 AE & -- & --               & 1                &           &    \TflopsOursL & \FidOursLFull{\sd{0.0029}} & \FdDinoOursLFull{\sd[1]{0.53}} & \na                 & \na \\
\bottomrule
\end{tabular}
}
\end{table*}

\begin{table}[t]
\centering
\small
\newcommand{\capitem}{\par\small\noindent\hangindent=1em\hangafter=1\makebox[1em][l]{\textbullet}}%
\newcommand{\sd}[2][2]{{\scriptsize\,$\pm$\,\num[round-mode=places,round-precision=#1]{#2}}}%
\caption[R3GAN2 has the lowest CIFAR-10 FID of any model without ImageNet features.]{\label{tab:cifar10}\textbf{R3GAN2 has the lowest FID of any model without ImageNet features.} CIFAR-10, pixel space.
\capitem \textbf{FID}: 50k samples; mean $\pm$ sd over five seeds; $^\dagger$\,published under paper's protocol.
\capitem \textbf{Feat.}: additional pretrained features in training, which can flatter that family's FD~\cite{kynkaanniemi2022role}. \textbf{I}: supervised ImageNet classifier, like FID's Inception. \textbf{Guide}: \textbf{CG}$_\mathrm{t}$: classifier guidance trained in; `--': none.
\capitem \textbf{Notes}: our model is class-conditional; the lower block's methods report only unconditional results. Conditioning improves CIFAR-10 FID only modestly (as published, conditional vs.\ unconditional: EDM 1.79 vs.\ 1.97; StyleGAN2 + ADA 2.42 vs.\ 2.92): a label carries at most $\log_2 10 \approx 3.3$ bits about its image, against $\approx 10$ on ImageNet. StyleGAN3-R + ADA is StudioGAN's re-implementation~\cite{studio}. Params (generator) and GFLOPs (total per sample) are our counts, as in \cref{tab:imagenet256_system_comparison_v2}; `$\approx$': estimated.}
\setlength{\tabcolsep}{4pt}
\sisetup{table-align-text-after=false}
\renewcommand*{\xspace}{}%
\begin{tabular}{@{}l l@{}r c l r l@{\hspace{0.5pt}}S[table-format=5.1, group-separator={,}, group-minimum-digits=4] S[table-format=2.2, round-mode=places, round-precision=2, table-space-text-post=\sd{0.00}]@{}}
\toprule
Method & Type & Params & Feat. & Guide & NFE & \multicolumn{2}{c}{GFLOPs} & {FID$\downarrow$} \\
\midrule
\multicolumn{9}{@{}l}{\emph{Class-conditional}} \\
VE~\cite{sde,edm}                    & Diffusion        & 63\,M  & -- & --              & 35      &           &   770.7 & 3.1475{\sd{0.0355}} \\
VP~\cite{sde,edm}                    & Diffusion        & 62\,M  & -- & --              & 35      &           &   759.3 & 2.5179{\sd{0.0183}} \\
EDM~\cite{edm}                   & Diffusion        & 56\,M  & -- & --              & 35      &           &  1483.4 & 1.8112{\sd{0.0137}} \\
\addlinespace
BigGAN~\cite{biggan}                & GAN              & 9\,M   & -- & --              & 1       & $\approx$ &     7.6 & 14.73{$^\dagger$} \\
StyleGAN3-R + ADA~\cite{sg3,studio}     & GAN              & 24\,M  & -- & --              & 1       &           &   102.7 & 10.83{$^\dagger$} \\
StyleGAN2 + ADA~\cite{sg2ada}       & GAN              & 20\,M  & -- & --              & 1       &           &     8.0 & 2.3973{\sd{0.0165}} \\
R3GAN~\cite{r3gan}                 & GAN              & 21\,M  & -- & --              & 1       &           &    14.1 & 1.9991{\sd{0.0235}} \\
StyleGAN-XL~\cite{sgxl}           & GAN              & 18\,M  & I  & CG$_\mathrm{t}$ & 1       &           &    69.7 & 1.8757{\sd{0.0131}} \\
R3GAN2 (ours)         & GAN              & \ParamsOursCIFAR\,M & -- & -- & 1      &           &    14.5 & \FidOursCIFARFull{\sd{0.0122}} \\
StyleSAN-XL~\cite{san}           & GAN              & 64\,M  & I  & CG$_\mathrm{t}$ & 1       &           &   243.3 & 1.3909{\sd{0.0098}} \\
\midrule
\multicolumn{9}{@{}l}{\emph{Unconditional}} \\
DDIM~\cite{ddim}                  & Diffusion        & 36\,M  & -- & --              & 50      &           &   622.2 & 4.67{$^\dagger$} \\
DDPM~\cite{ddpm}                  & Diffusion        & 36\,M  & -- & --              & 1{,}000 &           & 12443.7 & 3.17{$^\dagger$} \\
\addlinespace
MeanFlow~\cite{meanflow}              & Flow-map         & 56\,M  & -- & --              & 1       &           &    42.4 & 2.92{$^\dagger$} \\
IMM~\cite{imm}                   & Flow-map         & 56\,M  & -- & --              & 2       &           &    84.8 & 2.013{\sd{0.017}} \\
FACM~\cite{facm}                  & Flow-map distill & 56\,M  & -- & --              & 1       & $\approx$ &    42.4 & 2.69{$^\dagger$} \\
FACM~\cite{facm}                  & Flow-map distill & 56\,M  & -- & --              & 2       & $\approx$ &    84.8 & 1.87{$^\dagger$} \\
\addlinespace
TransGAN~\cite{transgan}              & GAN              & 83\,M  & -- & --              & 1       &           &    10.8 & 9.26{$^\dagger$} \\
ViTGAN~\cite{vitgan}                & GAN              & 13\,M  & -- & --              & 1       & $\approx$ &     2.6 & 4.92{$^\dagger$} \\
DDGAN~\cite{ddgan}                 & GAN              & 48\,M  & -- & --              & 4       &           &    56.4 & 3.75{$^\dagger$} \\
Diffusion StyleGAN2~\cite{diffusiongan}   & GAN              & 20\,M  & -- & --              & 1       &           &     8.0 & 3.19{$^\dagger$} \\
\bottomrule
\end{tabular}
\end{table}

\begin{table}[b]
\centering
\small
\newcommand{\capitem}{\par\small\noindent\hangindent=1em\hangafter=1\makebox[1em][l]{\textbullet}}%
\newcommand{\sd}[2][2]{{\scriptsize\,$\pm$\,\num[round-mode=places,round-precision=#1]{#2}}}%
\newcommand{\na}{\multicolumn{1}{c}{--}}%
\caption[Without pretrained features, R3GAN2 matches StyleGAN-XL on FFHQ FID.]{\label{tab:ffhq}\textbf{Without pretrained features, R3GAN2 matches StyleGAN-XL on FID.} FFHQ $256\times256$, unconditional.
\capitem \textbf{FD}: 50k samples; mean $\pm$ sd over five seeds; $^\dagger$\,published under paper's protocol; `--': not reported.
\capitem \textbf{Feat.}: additional pretrained features in training, which can flatter that family's FD~\cite{kynkaanniemi2022role}. \textbf{I}: supervised ImageNet classifier, like FID's Inception. AE training (Domain) may also use them.
\capitem \textbf{Notes}: published FIDs as compiled in R3GAN~\cite{r3gan} (its Tab.~4); ADM and Diffusion Autoencoder are compsampling's measurements~\cite{compsampling}, and its ADM is a model compsampling trained. R3GAN gives no source for the StyleGAN3 values, and StyleGAN3 released only FFHQ-U models at this resolution. Params (sampling networks, excluding a latent model's autoencoder) and TFLOPs (per sample, including decoding) are our counts, as in \cref{tab:imagenet256_system_comparison_v2}.}
\setlength{\tabcolsep}{4pt}
\sisetup{table-align-text-after=false}
\renewcommand*{\xspace}{}%
\begin{tabular}{@{}l l@{}r l@{}c r S[table-format=3.2] S[table-format=1.2, round-mode=places, round-precision=2, table-space-text-post=\sd{0.00}]@{\hspace{3pt}}S[table-format=3.1, round-mode=places, round-precision=1, table-space-text-post={\sd[1]{0.0}}]@{}}
\toprule
& & & & & & & \multicolumn{2}{c}{FD$\downarrow$} \\
\cmidrule(l){8-9}
Method & Type & Params & Domain & Feat. & NFE & {TFLOPs} & {Incept.} & {DINOv2} \\
\midrule
ADM (DDIM)~\cite{adm,compsampling}            & Diffusion & 119\,M & Pixel     & -- & 500 & 248.52 & 8.41{$^\dagger$} & \na \\
ADM (DPM-Solver)~\cite{adm,compsampling}      & Diffusion & 119\,M & Pixel     & -- & 500 & 248.52 & 8.40{$^\dagger$} & \na \\
Diffusion Autoencoder~\cite{diffae,compsampling} & Diffusion & 192\,M & Pixel     & -- & 500 & 277.27 & 5.81{$^\dagger$} & \na \\
LDM~\cite{rombach2022high}                   & Diffusion & 274\,M & LDM-f4 AE & -- & 200 &  41.15 & 4.98{$^\dagger$} & \na \\
\addlinespace
StyleGAN3-T~\cite{sg3}           & GAN       & 23\,M  & Pixel     & -- & 1   &   0.24 & 4.81{$^\dagger$} & \na \\
StyleGAN2~\cite{sg2}             & GAN       & 25\,M  & Pixel     & -- & 1   &   0.03 & 4.0051{\sd{0.0368}} & 421.762{\sd[1]{0.571}} \\
StyleGAN3-R~\cite{sg3}           & GAN       & 16\,M  & Pixel     & -- & 1   &   0.23 & 3.92{$^\dagger$} & \na \\
R3GAN~\cite{r3gan}                 & GAN       & 23\,M  & Pixel     & -- & 1   &   0.06 & 2.7564{\sd{0.0417}} & 443.292{\sd[1]{1.239}} \\
PolyINR~\cite{polyinr}               & GAN       & 13\,M  & Pixel     & I  & 1   &   0.35 & 2.72{$^\dagger$} & \na \\
StyleGAN-XL~\cite{sgxl}           & GAN       & 68\,M  & Pixel     & I  & 1   &   1.28 & 2.1949{\sd{0.0511}} & 239.448{\sd[1]{0.526}} \\
R3GAN2 (ours)         & GAN       & \ParamsOursFFHQ\,M & Pixel & -- & 1 & 0.18 & \FidOursFFHQFull{\sd{0.0290}} & \FdDinoOursFFHQFull{\sd[1]{0.511}} \\
StyleSAN-XL~\cite{san}           & GAN       & 258\,M & Pixel     & I  & 1   &   4.91 & 1.6957{\sd{0.0201}} & 228.188{\sd[1]{0.332}} \\
\bottomrule
\end{tabular}
\end{table}

\begingroup
\newcommand{\ImagenetSamplesRoot}{\dirFigures/imagenet-comparison/grids}

\newcommand{\ImagenetSamplesPanel}[2]{%
  \begin{minipage}[t]{0.48\linewidth}
    \centering
    {\small\mdseries\strut #1\par}
    \vspace{3pt}
    \includegraphics[width=\linewidth]{\ImagenetSamplesRoot/#2}%
  \end{minipage}%
}

\newcommand{\ImagenetSamplesClass}[3]{%
  \begin{figure*}[p]
    \centering
    \ImagenetSamplesPanel{Real images}{#2/real.jpg}%
    \hfill
    \ImagenetSamplesPanel{GAT-XL/2~\cite{hyun2026gat}}{#2/GAT.jpg}%
    \par\vspace{8pt}
    \ImagenetSamplesPanel{iMF-XL/2~\cite{imf}}{#2/IMF.jpg}%
    \hfill
    \ImagenetSamplesPanel{R3GAN2-L}{#2/R3GAN2.jpg}%
    \caption{Qualitative comparison on the ImageNet \textit{#1} class.}
    \label{fig:class-grid-#3}
  \end{figure*}%
}

\ImagenetSamplesClass{pot}{01_738_pot}{pot}
\ImagenetSamplesClass{lakeside}{02_975_lakeside}{lakeside}
\ImagenetSamplesClass{beacon}{03_437_beacon}{beacon}
\ImagenetSamplesClass{palace}{07_698_palace}{palace}
\ImagenetSamplesClass{lion}{09_291_lion}{lion}
\endgroup

\clearpage

\section{Which FID?}
\label{app:which_fid}

The computation of FID~\cite{fid} leaves many choices open, and varying them can change the reported number by more than the difference between methods. The community has analyzed these choices: Scores change with the implementation of the Inception network and its image resizing~\cite{parmar2022aliased}, with the reference data~\cite{studio}, with the number of generated images~\cite{chong2020effectively} and their compression~\cite{parmar2022aliased}, and with the mix of ImageNet classes in the generated images~\cite{kynkaanniemi2022role}. Papers also differ in whether they report one run, the best of several, or their mean~\cite{lucic2018gans}. Thus, a published FID reflects an evaluation protocol as well as its model, and any reader must be careful to recognize the variance possible across protocols to equate comparable FIDs.

\Cref{tab:fid_variation} measures how far these choices move the FID of our own models. A single protocol choice moves our FID by up to 0.13, and several move it by as much as the gaps between neighboring methods. Combined, the best of ten runs under the most favorable choices and the worst under the least favorable differ by up to 0.29. 

From the community's analysis efforts, we tried to pick a fair and comparable protocol for computing FID: we use ADM's image preprocessing and precomputed statistics of the ImageNet training set, we use exactly 50 images per class, we report the mean of five runs at seeds 100--104, and we draw noise from the CPU not GPU. In our main paper and here in this supplement, we tried to re-evaluate as many baselines as we could under this protocol from those that have a released checkpoint and are close comparative methods.

\paragraph{Preprocessing.} Preprocessing enters FID twice: 1) in how the training images were cropped and resized, which shapes both the model and any reference statistics computed from them, and 2) in how generated images reach the Inception network. We train on ImageNet with ADM's center crop~\cite{adm}. 16 of the 32 baselines in \cref{tab:imagenet256_system_comparison_v2} also do this; two more use ten crops; 11 resize with other filters or crop at random, and three do not say. This choice is for consistency with baselines rather than to follow signal-processing practice: the crop halves each image with a box filter, rounding to 8 bits each time, until it is within twice the target size, and only then resizes with an antialiased bicubic filter. A box filter suppresses aliasing less than the antialiased bicubic, Lanczos, and bilinear filters do~\cite{parmar2022aliased}, but changing it would set our training images apart from those of most baselines. 

FID implementations also differ in how they resize images to the Inception network's input~\cite{parmar2022aliased}: 13 baselines use the original TensorFlow network, six pytorch-fid's PyTorch port, five NVIDIA's port, three a JAX port, one uses StudioGAN's, and four do not say. We use NVIDIA's port of the original TensorFlow network~\cite{fid}, which keeps its resize to $299\times299$, and pass generated images to it as 8-bit arrays without compression, as JPEG compression changes FID~\cite{parmar2022aliased}. This choice reproduces the FIDs that ADM reports for its released ImageNet $256\times256$ samples to the two decimals published: 10.94 for ADM and 4.59 for ADM-G~\cite{adm}.

\paragraph{Reference.} FID is sensitive to the reference~\cite{studio}. We compare against the statistics of the ImageNet training set that ADM precomputed with its own preprocessing and evaluator~\cite{adm}. 

Of the 32 baselines in \cref{tab:imagenet256_system_comparison_v2}, 18 compare against these statistics, such as DiT and RAE~\cite{dit,rae}, and 10 against statistics that they computed from the training set themselves, such as StyleGAN-XL and iMF~\cite{sgxl,imf}. In replication attempts, we could not reproduce ADM's statistics. The script that made them was not released, and our best-effort recomputation from the training set, cropped with ADM's released code, differs in FID by 0.10. The 10,000 images stored with ADM's statistics show the same photographs with the same framing as our copy, but none matches it pixel for pixel, so we assume that ADM prepared its reference images differently.

As an experiment to express the variance from a different approach, suppose we used our own recomputed Inception statistics of the same training set, computed from our copy of the dataset, rather than those precomputed and published with ADM. This would lower our model's FID by about 0.05 (\cref{tab:fid_variation}). On the same samples, the switch moves other methods by between $-0.19$ and $+0.31$: it lowers the FID of VAR by 0.19, IMM by 0.18, StyleGAN-XL by 0.14 and RAE by 0.13, barely moves TiM's, and raises RAR-XXL's by 0.08 and that of the samples released with ADM by 0.27 to 0.31. The shift differs even between methods trained on identically cropped images, and between one- and two-step sampling of one model.

\paragraph{Labels.} FID is sensitive to the distribution of ImageNet classes that the Inception network predicts~\cite{kynkaanniemi2022role}, and so to the class labels. We generate exactly 50 images per class for every model, as RAE~\cite{rae} does; Stein~\etal~\cite{stein2023exposing} likewise generate an equal number per class. Zheng~\etal~\cite{rae} report FID about 0.1 lower with 50 images per class than with random class labels. For our models, random class labels raise FID by 0.12 to 0.13 and give every seed a different class histogram, while exact counts in the training set's class proportions change it by at most 0.02 (\cref{tab:fid_variation}). Thus, the shift is similar across methods, and it distorts a comparison only when the methods are scored under different label rules.

\paragraph{Generator noise.} We draw the generator's noise on the CPU. On the GPU, PyTorch gives each thread its own random stream and deals the elements of a tensor across them, and the number of threads depends on the GPU's multiprocessor count. Thus, one seed can produce different images on different GPU models. Noise drawn on the GPU changes our FID by at most 0.005 on average (\cref{tab:fid_variation}), but the samples can no longer be reproduced on other hardware.

\paragraph{Runs.} We report the mean of five runs, with standard deviation reported in the tables in these appendices. Reporting the best run instead invites optimizing the random seed~\cite{lucic2018gans}. Over ten runs of R3GAN2-S, choosing the best of three lowers FID by 0.04, the best of five by 0.06, and the best of ten by 0.07, against a standard deviation of 0.04 for one run (\cref{tab:fid_variation}). Our mean of five runs is within 0.01 of the mean of ten for all three models.

\paragraph{Seeds.} The five runs use seeds 100--104, separate from the seed on which we chose each EMA length, so that the choice cannot favor the reported FID. One run on that seed scores within two standard deviations of the ten-run mean for all three models (\cref{tab:fid_variation}).

Beyond FID itself, we report FD$_\mathrm{DINOv2}$ beside FID, as replacing Inception features with DINOv2 features largely resolves FID's disagreement with human judgment~\cite{stein2023exposing}. Further, the Feat.\ column of \cref{tab:imagenet256_system_comparison_v2} lists the pretrained features that each method trains with, as ImageNet-pretrained features in training can lower FID without improving images~\cite{kynkaanniemi2022role}. Finally, our $\pm$ is the spread over evaluation seeds of one trained model, not over training runs, which are too expensive to repeat at this scale; the randomness of training also changes results~\cite{lucic2018gans}.

\paragraph{FFHQ and CIFAR-10.} Most of these choices matter only on ImageNet as its processing and evaluation options vary more. For FFHQ at $256\times256$, we downsampled with StyleGAN's dataset tool (a Lanczos filter) from NVIDIA's aligned $1024\times1024$ faces~\cite{sg2}. For CIFAR-10, we use the 50{,}000 training images at their native $32\times32$. Neither dataset has a precomputed reference like ADM's, so, following convention~\cite{sg2,edm,r3gan}, we compute the reference from every training image with the same Inception network as for ImageNet. FFHQ is unconditional, so labels do not enter. CIFAR-10's classes are equally frequent, so we generate exactly 5{,}000 images of each; drawing labels at random, as is common~\cite{sg2,edm}, raises our FID by only 0.002. As on ImageNet, we draw noise on the CPU and report the mean of five runs at seeds 100--104.

\begin{table}[t]
\centering
\newcommand{\capitem}{\par\small\noindent\hangindent=1em\hangafter=1\makebox[1em][l]{\textbullet}}%
\caption[Protocol choices can move FID by as much as the gaps between methods.]{\textbf{Protocol choices can move FID by as much as the gaps between methods.} Change in FID for R3GAN2-S, M, and L when one choice is replaced by the alternative in the first column; each block opens with the FID it is measured from.
\capitem \textbf{Our protocol}: ADM's precomputed statistics of the training set, exactly 50 images per class, the mean of five runs at seeds 100--104, noise drawn on the CPU.
\capitem \textbf{Recomputed reference statistics}: Same training set, from our copy of the dataset with StyleGAN3's FID codeM
\capitem \textbf{Noise drawn on the GPUs}: Mean paired difference over seeds 100--104 on an RTX A6000; single pairs differ by up to 0.015.
\capitem \textbf{Ten runs}: Seeds 100--109. Best of three is the minimum of three of the ten runs, averaged over every choice of three; best of five likewise. The $\pm$ of their mean is over the ten runs, so it differs from the five-run $\pm$ of \cref{tab:imagenet256_system_comparison_v2}.
}
\label{tab:fid_variation}
\small
\newcommand{\sd}[2][3]{{\scriptsize\,$\pm$\,\num[round-mode=places,round-precision=#1]{#2}}}%
\sisetup{round-mode=places,round-precision=3,retain-explicit-plus,table-align-text-after=false}
\begin{tabular}{@{}l*{3}{S[table-format=+1.3,table-space-text-post=\sd{0.000}]}@{}}
\toprule
Alternative & {S} & {M} & {L} \\
\midrule
Our protocol (FID)                            & 2.11880{\sd{0.04579}}  & 1.59988{\sd{0.01492}}  & 1.51612{\sd{0.00294}}  \\
\multicolumn{4}{@{}l}{\emph{Relative to our protocol}} \\
Different reference statistics                & -0.04913{\sd{0.00153}} & -0.04580{\sd{0.00170}} & -0.04797{\sd{0.00316}} \\
Random class labels                           & +0.11617{\sd{0.04507}} & +0.13461{\sd{0.03011}} & +0.12247{\sd{0.02428}} \\
Training-set class proportions                & -0.01670{\sd{0.03835}} & -0.00484{\sd{0.02750}} & -0.01448{\sd{0.01709}} \\
Noise drawn on the GPU                        & -0.00007{\sd{0.00892}} & +0.00381{\sd{0.00874}} & -0.00454{\sd{0.00640}} \\
\midrule
Mean of ten runs, seeds 100--109 (FID)        & 2.12001{\sd{0.04247}}  & 1.60460{\sd{0.01911}}  & 1.50826{\sd{0.01195}}  \\
\multicolumn{4}{@{}l}{\emph{Relative to the mean of ten runs}} \\
Mean of five runs, seeds 100--104 (ours)      & -0.00121     & -0.00471     & +0.00786     \\
Best of three runs                            & -0.03977     & -0.01604     & -0.01100     \\
Best of five runs                             & -0.05654     & -0.01982     & -0.01505     \\
Best of ten runs                              & -0.07116     & -0.02200     & -0.01677     \\
One run on the EMA-selection seed (0)         & +0.03225     & -0.02754     & -0.00390     \\
\bottomrule
\end{tabular}
\end{table}

\clearpage

\section{Questions from NeurIPS 2026 Poster Presentation}
\label{app:questions}

We collect and answer common and insightful questions from the NeurIPS 2026 poster session and other presentations. We thank Dr.~Tim Marks, Prof.~Tom Goldstein, Prof.~Jeong Joon Park, and the other visitors to our poster for their questions.

\paragraph{Why work on GANs when diffusion models work?}
GANs offer an elegant, if challenging, training formulation: a generator and a discriminator play an adversarial game, and the discriminator acts as a learned loss rather than a fixed reconstruction objective. As generators, GANs have practical advantages. They generate images in one network evaluation, so are fast at inference without distillation or a sampling schedule (\cref{sec:imagenet_results}). Their latent spaces are compact and continuous, which supports interpolation and editing~\cite{sg2}. And because the discriminator only compares distributions in the space it observes, the generator can learn a signal that is seen only through a differentiable measurement, such as a 3D scene through 2D renderings~\cite{pigan,eg3d} or a clean image through a corruption~\cite{ambientgan}; diffusion training typically needs samples of the target signal itself. Adversarial losses are also in wide practical use in hybrid approaches and for downstream tasks: for example, the autoencoders behind popular latent diffusion models are trained with one~\cite{vqgan,rombach2022high}, and adversarial terms are common in distilling diffusion models to few sampling steps~\cite{add,dmd2}. This provides context for our magnitude-preserving discriminator, which may be useful beyond pure GANs.

Beyond these uses, GANs are worth academic study as a simple setting for optimizing against a learned objective: the generator's loss is itself being trained, as are the objectives of models trained against learned rewards, adversaries, or themselves in self-play. Studying GANs is therefore studying optimization toward an equilibrium rather than a minimum without ever evaluating a density. This can cleanly expose how network design interacts with optimization, and motivates the principle behind why we do not use any tricks such as pre-trained features or networks to improve our metric performance. Our work suggests that an important source of this fragility lies in the architecture rather than the game.

\paragraph{Does it scale?}
Within the range we tested, yes: from \ParamsOursS\,M to \ParamsOursM\,M and \ParamsOursL\,M generator parameters, FID improves from \FidOursS{} to \FidOursM{} and \FidOursL{}, and FD$_\mathrm{DINOv2}$ from \FdDinoOursS{} to \FdDinoOursM{} and \FdDinoOursL{} (\cref{tab:imagenet256_system_comparison_v2}). Higher resolutions, models above 500\,M parameters, broader data, and variants like text conditioning models remain untested (\cref{sec:discussion}).

\paragraph{What is the backbone?}
Both networks are convolutional residual networks with grouped convolutions, following R3GAN~\cite{r3gan}, with every layer made magnitude-preserving (\cref{sec:mag_preserv_components}). On ImageNet, they operate on FLUX.2 autoencoder latents; on CIFAR-10 and FFHQ, on pixels. 

\paragraph{Can it use attention or a ViT?}
We tested magnitude-preserving self-attention in the discriminator: it trains stably but slightly underperforms the purely convolutional \config{D} (\cref{sec:diagnostics,app:attention}), and two further attention variants did not help (\cref{sec:negative_results}). We have not tried a ViT backbone; attention-based layers may need a larger and more diverse training distribution than ImageNet~\cite{vit}. We also did not try a ViT generator nor any asymmetrical architecture.

\paragraph{How does this relate to normalization in earlier GANs?}
Normalization has been part of GANs from the start. DCGAN made deep convolutional GANs trainable by adding batch normalization to both networks~\cite{dcgan}. However, batch normalization makes each sample's output depend on the rest of the batch. This interacts poorly with per-sample gradient penalties~\cite{wgan-gp,r1}. ProGAN replaced it in the generator with a normalization of each pixel's feature vector~\cite{pggan}. Spectral normalization replaced it in the discriminator by limiting how much each layer can stretch its input~\cite{spectralnorm}. BigGAN used spectral normalization in both networks and kept batch normalization only in its generator~\cite{biggan}. StyleGAN normalized each feature map before applying its style~\cite{sg1}. StyleGAN2 found that this normalization caused droplet-shaped artifacts, and moved it into the weights~\cite{sg2}. Building upon NFNet that showed that classification does not need normalization~\cite{nfnet,nfnetv1}, R3GAN showed that a modern ConvNet GAN also needs no normalization given a well-behaved loss~\cite{r3gan}.

R3GAN2 doesn't normalize activations either. Instead, like EDM2~\cite{edm2}, we constrain the weights so that activations retain their magnitudes statistically through the network. Every weight row has unit $\ell_2$ norm. Each activation function is scaled to keep its output at unit variance. Each residual block scales its branch and leaves the skip path alone (\cref{sec:mag_preserv_components}). Two alternatives that we tried---spectral normalization and row-wise $\ell_1$ normalization---did worse (\cref{tab:diagnostics_panels}). Normalizing activations per sample can hurt image quality, as others have found (in generators like StyleGAN2 and EDM2~\cite{sg2,edm2}; for variational autoencoders~\cite{litevae}; for superresolution~\cite{esrgan}). So, where earlier GANs normalized activations or capped their discriminator, R3GAN2 keeps magnitudes stable through the weights alone.

In a different direction, StyleGAN-XL stabilized its discriminator by building it on frozen pretrained networks, training only small heads on their features~\cite{sauer2021projected,sgxl}. This makes training robust, but ties the discriminator, and so the generator, to ImageNet-pretrained features. 

\paragraph{Is the discriminator a good classifier?}
Not directly. If we score a validation image under every class label and take the highest, accuracy is close to chance (\cref{tab:questions_discriminator}). This is expected, because training never shows the discriminator a real image with the wrong label. Its features do carry class information, though. A linear probe on the discriminator's middle-stage features ($16\times16$ on ImageNet's $32\times32$ latents), averaged over positions and trained on 100 images per class, reaches 44--47\% top-1 accuracy. That is well above an untrained discriminator (24\%) and the FLUX.2 latents it reads (25\%), but well below supervised ResNet-50 and DINOv2 features (74--76\%; \cref{tab:questions_discriminator}).

\paragraph{Does R3GAN2 memorize its training set?}
The discriminator's score separates training images from validation images~\cite{shokri2017membership,logan}. Its AUROC rises from 0.66 for S to 0.85 for L (\cref{tab:questions_discriminator}), and for S most of the separation appears after the first 500,M training images. So, there is evidence that the discriminator's memorization of the training set increases with model scale and training length, as one might expect.

To test whether the generators copy training images, we compared each sample with its most similar training image. We used SSCD features~\cite{sscd}, which are designed for detecting copies, and measured similarity as the cosine between two images' features, where 1 means identical. We did this for 50{,}000 samples, searching all 1.28,M training images for each one.

To establish a baseline, we did the same for 50{,}000 validation images. These are real photographs that were never trained on, so they show how close an image can be to the training set without being generated. Some validation images are near-identical to a training image: 1.7\% have a similarity above 0.9, and these turn out to be the same photograph appearing in both sets.

No generated sample comes close to that. The highest similarity of any generated sample is 0.72. Somepalli~\etal~\cite{somepalli2023diffusion} find that diffusion samples with a similarity above 0.5 are often partial copies. Fewer than 1\% of our generated samples exceed 0.5. The closest generated samples of L are close-ups of textured subjects, such as corn, oranges, and owl faces, and their nearest training images show the same kind of subject in a different photograph. With DINOv3 features~\cite{dinov3}, which measure similarity of content rather than copying, generated samples are also farther from the training set than validation images are. So the generators show little evidence of copying their training set.

\begin{table}[t]
\centering
\caption[ImageNet classification and memorization.]{ImageNet classification and memorization. Released models on ImageNet $256\times256$, measured on 50{,}000 validation images and 50{,}000 samples. Linear probes are trained on 100 training images per class, on features averaged over positions (FLUX.2 latents: over $8\times8$ blocks, keeping a $4\times4$ grid). Similarity is the cosine between SSCD copy-detection features~\cite{sscd} of an image and of its nearest training image.}
\label{tab:questions_discriminator}
\small
\begin{tabular}{@{}lrrrl@{}}
\toprule
                                                        & S    & M    & L    & For comparison \\
\midrule
\multicolumn{5}{@{}l}{\emph{Is the discriminator a good classifier? Top-1 accuracy (\%)}} \\
Label with the highest score              & 0.37 & 0.19 & 0.16 & chance 0.10 \\
Linear probe, middle stage ($16\times16$) & 44.1 & 45.9 & 47.1 & \\
\quad untrained discriminator (head)        &      &      &      & 24.4 \\
\quad FLUX.2 latents                         &      &      &      & 25.1 \\
\quad ResNet-50, supervised                  &      &      &      & 73.8 \\
\quad DINOv2 ViT-S/14                        &      &      &      & 76.2 \\
\midrule
\multicolumn{5}{@{}l}{\emph{Does the discriminator memorize? AUROC, training vs.\ validation images}} \\
Discriminator score                       & 0.66 & 0.76 & 0.85 & no separation 0.50 \\
\midrule
\multicolumn{5}{@{}l}{\emph{Does the generator copy? Similarity to the nearest training image}} \\
Highest                                   & 0.67 & 0.66 & 0.72 & validation images 1.00 \\
Median                                    & 0.30 & 0.30 & 0.30 & validation images 0.30 \\
Above 0.5 (\% of images)                  & 0.54 & 0.75 & 0.85 & validation images 6.1 \\
\bottomrule
\end{tabular}
\end{table}

\begin{table}[t]
\centering
\caption[Tiny perturbations defeat the discriminator.]{\textbf{Tiny perturbations defeat the discriminator.} Accuracy of the released R3GAN2-S discriminator at telling 256 ImageNet validation images from 256 of its model's samples (chance: 50\%). Perturbations change each pixel by at most the given amount; 0.5/255 is equivalent to half of one 8-bit intensity step. The attack is projected gradient descent through the FLUX.2 encoder.}
\label{tab:questions_attack}
\small
\begin{tabular}{@{}lr@{}}
\toprule
Perturbation per pixel             & Real--fake accuracy (\%) \\
\midrule
None                               & 53.3 \\
Random, 0.5/255                    & 53.8 \\
Attack, 0.5/255                    & 5.7  \\
Attack, 1/255                      & 0.4  \\
Attack, 2/255                      & 0.0  \\
\bottomrule
\end{tabular}
\end{table}

\paragraph{Do magnitude-preserving layers make the discriminator robust to adversarial attacks?}
Not by themselves. Adversarial robustness depends on how fast the output can change with the input, its Lipschitz constant, not on activation magnitude. Weight normalization fixes each layer's Frobenius norm, not its spectral norm, which gives an impractically large global Lipschitz bound. In our ablation, spectral norm made the discriminator too contractive to train its generator (CIFAR-10 FID 31.12 against 1.81, \cref{tab:diagnostics_panels}). Our training constrains the discriminator only locally through the gradient penalty on real data (\cref{app:training}). Accordingly, the released discriminators are not robust (\cref{tab:questions_attack}): an attack that changes each pixel by at most 0.5/255, equivalent to half of one 8-bit intensity step, drops the real--fake accuracy of R3GAN2-S from 53\% to 6\%, and 2/255 drops it to zero, while random perturbations of the same size leave it unchanged. The M and L discriminators fall just as far under the same attacks. The attack passes through the FLUX.2 encoder, so it does not separate the encoder's sensitivity from the discriminator's. A GAN's discriminator need not be robust: the generator only needs its gradients to point toward the data.

\paragraph{What does magnitude preservation do to the training dynamics, e.g., equilibria or the NTK?}
Good question, but we did not study this. In principle, the convergence properties come from R3GAN's loss and regularization~\cite{r3gan}.

\paragraph{Would other losses work?}
Another good question, but we again did not study this. We used R3GAN's loss throughout and did not test others. Magnitude preservation addresses the architecture's stability and the loss addresses convergence. One might expect the layers to transfer to other losses, but we have no evidence or theory to back this up.

\section{Negative Results and Future Directions}
\label{sec:negative_results}

Following R3GAN~\cite{r3gan}, we report additional design choices explored during development that did not enter our final models. Most are preliminary; we include them to record what did not work and to point to open questions.

\paragraph{Multiplicative conditioning.}
Feature-wise modulation, where a conditioning signal predicts per-channel scales, is widely used in generative models, including StyleGAN2~\cite{sg2}, EDM2~\cite{edm2}, and adaLN in DiT~\cite{dit}. We experimented with similar modulation using the noise vector in $G$ and the class embedding in both $G$ and $D$. Applying it only to $G$ improved our early FFHQ and CIFAR-10 experiments, but additionally modulating $D$ substantially increased discriminator overfitting on CIFAR-10 and ultimately worsened FID. On ImageNet, even $G$-only modulation consistently collapsed training.

Such multiplicative conditioning is awkward under a magnitude-preserving design: an unconstrained, sample-dependent channel scale can directly change activation magnitudes and thereby circumvent the control provided by surrounding magnitude-preserving layers. EDM2 demonstrates that such modulation can nevertheless coexist successfully with magnitude-preserving components in diffusion models, but the modulation itself is not magnitude preserving. A cleaner solution may be to avoid multiplicative conditioning altogether. For example, Improved MeanFlow~\cite{imf} replaces adaLN-style conditioning with in-context conditioning through additional tokens and reports improved performance. Developing similarly effective conditioning mechanisms that preserve signal magnitude remains an interesting direction for GANs.

\paragraph{Multiplicative FFNs.}
We also experimented with GLU-style feed-forward blocks~\cite{glu}, where two learned branches are multiplied elementwise. Used naively, these blocks consistently destabilized and collapsed training. This is unsurprising from a magnitude-preservation perspective: for a ReLU-gated block
\[
    y=(Ux)\odot\operatorname{ReLU}(Vx),
\]
rescaling the input by $s$ approximately rescales the output by $s^2$, so its amplification intrinsically depends on the incoming activation magnitude. Adding an explicit normalization immediately after the multiplication restored stable training, but substantially increased discriminator overfitting and eventually produced worse FID.

The advantage of such multiplicative interactions may also not require an explicit learned gate. Primer~\cite{primer} finds that the considerably simpler squared-ReLU FFN outperforms ReGLU and SwiGLU in their Transformer language-modeling experiments, and argues that squared ReLU may capture much of their benefit without the additional gating branch. Squared ReLU, however, has the same degree-two magnitude dependence, so it is similarly unattractive for our architecture. For future work, we are more interested in increasing FFN depth while retaining magnitude-compatible, approximately degree-one nonlinearities. Compositions of piecewise-linear layers can increase representational complexity rapidly with depth~\cite{montufar2014}; this may provide a cleaner way to increase the number of feature-space partitions and directional transformations without introducing strongly magnitude-dependent operations.

\paragraph{Stronger anti-aliasing filters.}
We also experimented with substantially more aggressive low-pass filters in the resolution-transition layers, including Lanczos and Kaiser-windowed variants inspired by alias-free resampling~\cite{sg3}. These filters produced a modest improvement on CIFAR-10 but consistently degraded FFHQ performance, so we retain the lightweight binomial filter used in our final models.

One possible explanation is that the role of resampling differs across these settings. On CIFAR-10, every resolution stage has the same channel width, so each shuffle-based resampling layer reduces to ordinary interpolation. In our FFHQ model, channel width decreases toward higher resolutions, and the transitions instead convert excess low-resolution channel capacity into finer spatial-phase information before subsequent high-resolution processing. More aggressive low-pass filtering may suppress part of this newly exposed high-frequency evidence. We regard this explanation as tentative, but the experiments suggest that stronger anti-aliasing is not uniformly beneficial.

\paragraph{Removing high-resolution stages.}
We also explored whether expensive high-resolution stages could be removed entirely by keeping the network at low spatial resolution and exposing the final pixels only through an $8\times$ pixel shuffle. This performed disastrously on both FFHQ and ImageNet. Increasing the low-resolution model to roughly $16\times$ the parameter count still failed to match the substantially smaller model with native high-resolution stages. We further replaced the pixel shuffle representation with three levels of recursive Haar-wavelet decomposition/synthesis, providing an explicit multiscale representation of low- and high-frequency components; this performed even worse.

These results suggest that the limitation is not merely an inconvenient choice of packed low-resolution representation. Although low-resolution channels can carry information that is converted to and from fine spatial structure, learned processing at the corresponding spatial resolutions appears difficult to eliminate. Recent pixel-space diffusion models have reached a similar architectural compromise: PixelDiT~\cite{pit} combines coarse patch-level processing with a separate pixel-level pathway for texture refinement, while DeCo~\cite{deco} retains a lightweight pixel decoder for high-frequency detail. Therefore, rather than removing high-resolution computation entirely, a more promising direction may be to make the high-resolution stages substantially cheaper.

\paragraph{Augmentation-conditioned discriminator.}
Following augmentation-conditioned generative models such as DistAug~\cite{disaug} and EDM~\cite{edm}, we passed the parameters of each sampled augmentation directly to the discriminator as an additional condition. This did not improve final FID in our experiments. In generator-only models, the augmentation label is needed to distinguish the different transformed distributions encountered during training. GANs admit a different solution: StyleGAN2-ADA~\cite{sg2ada} shows that augmentation need not leak into the learned distribution as long as the stochastic augmentation operator remains invertible at the distribution level. Therefore, in this setting, explicitly revealing the sampled transformation to $D$ is not required.

\paragraph{Generalized color augmentation.}
We also generalized the color augmentations used by StyleGAN2-ADA~\cite{sg2ada} from RGB images to higher-dimensional autoencoder latents. We define the first principal component across latent channels as a luma-like axis, which gives natural extensions of brightness, contrast, saturation, and luma/chroma flips to arbitrary channel dimension; hue does not admit a unique analogue when the orthogonal subspace has dimension greater than two. These latent-space color augmentations did not improve FID in our ImageNet experiments, suggesting that mathematically natural channel-space transformations may not correspond to useful nuisance variations in a learned latent representation.

\paragraph{Domain-agnostic corruption.}
We also tried replacing hand-designed image augmentations with more generic corruption processes. Following Diffusion-GAN~\cite{diffusiongan}, we added Gaussian noise to both real and generated samples using diffusion-style schedules, and also experimented with the noise distribution used by EDM2~\cite{edm2}. In our experiments, weak corruption left the discriminator free to overfit, while sufficiently strong corruption quickly removed too much real--fake information for meaningful discriminator learning. We were unable to find a noise schedule that provided a useful intermediate regime. Randomly masking spatial elements, motivated by masked/discrete diffusion models, exhibited essentially the same behavior: small masking ratios did little to reduce overfitting, whereas larger ratios crippled discriminator learning.

Diffusion-GAN is also not a clean counterexample to this observation. Its forward corruption attenuates the clean signal while independently controlling the injected noise scale, and later work in Scale-GAN~\cite{scalegan} isolates these effects and finds that data scaling itself accounts for a substantial part of the stabilization, with noise providing a much smaller additional benefit. Therefore, our experiments suggest that purely information-destroying corruption may have a particularly narrow useful operating range as a replacement for conventional GAN augmentation.

\paragraph{Reconstruction GAN.}
We also explored a reconstruction-oriented GAN by factorizing generation as $z\!\to\!r\!\to\!x$, where $r$ is an image representation. In preliminary CIFAR-10 experiments, we used CLIP image embeddings as $r$ and focused only on the $r\!\to\!x$ stage, supplying the representation of each real image directly. Therefore, each generated sample is paired with a specific real sample, so the generator is trained toward reconstructing an exact target rather than only toward the data distribution.

We tested two ways of using this pairing. First, we conditioned $D$ directly on $r$. This caused severe discriminator overfitting: because the representations were effectively unique to individual training images, $D(x,r)$ could increasingly behave like a lookup table over the training set. Second, we left $D$ unconditional but added reconstruction losses in its intermediate feature spaces, similar to discriminator feature matching~\cite{pix2pixhd}, so that each generated sample was explicitly transported toward its corresponding real sample without revealing $r$ to $D$. This avoided the lookup-table failure mode, but, for reasons that remain unclear, still did not improve FID over a conventional GAN. Thus, in our experiments, turning GAN training into a more reconstruction-like problem did not provide an advantage over ordinary distribution matching. Whether a different representation, more careful weighting of reconstruction terms, or softer form of pairing can make a reconstruction GAN effective remains open.

\paragraph{Attention regularization.}
As discussed in \cref{sec:diagnostics}, adding self-attention improves FID faster early in training but plateaus sooner, with signs of discriminator overfitting. Therefore, we tried to regularize attention more aggressively using the Lipschitz normalization of Dasoulas~\etal~\cite{lipschitzattn}, which rescales attention logits according to feature norms and sequence length. In our setting this normalization was too strong: the attention matrix became nearly uniform and the attention block contributed little beyond global averaging. Weakening the normalization enough to recover meaningful attention selectivity did not solve the original problem, and the discriminator still overfit later in training. We did not find an intermediate regime where attention remained useful while avoiding this failure mode.

This result suggests that simply constraining softmax sharpness may not be sufficient to make attention beneficial in the discriminator. Drifting Models~\cite{drift} likewise drive generator updates with a fully convolutional feature model, a role related to that of a GAN discriminator. Together, these results suggest that a convolutional critic may suffice, and that attention may help more in the generator or under different discriminator regularization.

\paragraph{Positional encoding in attention.}
We also tested adding rotary position embedding (RoPE)~\cite{rope} to the self-attention blocks, but observed no additional benefit. This is consistent with prior work on convolution--attention hybrids: CvT~\cite{cvt} finds that explicit positional embeddings can be removed without degrading performance once convolutional operators are integrated into the architecture. Our attention blocks are embedded inside an otherwise convolutional hierarchy, so local spatial structure is already encoded by the surrounding network and may make an additional positional mechanism unnecessary.

A related observation has recently appeared in language models. Kimi Linear~\cite{kimilinear} applies no positional encoding to its global full-attention layers, instead relying on the interleaved position-aware KDA layers to provide positional information. This suggests a more general design pattern in which global attention need not carry its own positional encoding when another operator in the architecture already provides local or positional structure.

\paragraph{Dataflow accelerators.}
\label{sec:discussion_hardware}
A single-step convolutional generator may suit dataflow accelerators such as Cerebras's wafer-scale engines~\cite{lie2023cerebras} and Groq's tensor streaming processor~\cite{abts2020think}, which tile many processing elements over large on-chip memory. Convolutions have regular memory access and no data-dependent control flow, so they can be tiled across such a fabric efficiently. Multi-step samplers are harder to pipeline because each step depends on the previous one, and attention adds irregular, resolution-dependent memory traffic. Our generator is a single forward pass without attention, so whole resolution stages could in principle be fused into one schedule that keeps activations on chip. On ImageNet, however, the frozen FLUX.2 decoder dominates inference cost (622 of 637--734\,GFLOPs across our three scales; \cref{fig:flops_barchart}); it is also a single forward pass, so the same argument may apply to it. We expect the efficiency advantage of one-step convolutional generation over iterative models to be larger on such hardware than on GPUs, but we have not tested this.

\clearpage

\newpage

\end{document}